\documentclass[10pt,twocolumn,letterpaper]{article}
\usepackage[pagenumbers]{paperstyle}   %
\usepackage{natbib}
\usepackage[utf8]{inputenc}
\usepackage[T1]{fontenc}
\usepackage[breaklinks,colorlinks,allcolors=black]{hyperref}
\usepackage{url}
\usepackage{booktabs}
\usepackage{array}
\usepackage{amsfonts,amsmath,amssymb,amsthm,mathtools}
\usepackage{nicefrac}
\usepackage{microtype}
\usepackage{graphicx}
\usepackage{xcolor}
\usepackage{enumitem}

\theoremstyle{plain}
\newtheorem{theorem}{Theorem}[section]
\newtheorem{assumption}{Assumption}[section]

\usepackage{placeins}
\usepackage{float}
\usepackage{needspace}
\usepackage{algorithm}
\usepackage{algorithmic}
\algsetup{linenodelimiter=.}

\newcommand{\cM}{\mathcal{M}}
\newcommand{\cB}{\mathcal{B}}
\newcommand{\cQ}{\mathcal{Q}}
\newcommand{\cF}{\mathcal{F}}
\newcommand{\cC}{\mathcal{C}}
\newcommand{\PiPol}{\Pi}

\newcommand{\rhoD}{\rho_{\Pi}}
\newcommand{\GammaStar}{\Gamma^{\star}_{\varepsilon}}
\newcommand{\GammaA}[1]{\Gamma^{\star}_{\varepsilon,#1}}
\newcommand{\Cbox}{\mathcal H^{\Box}_{\varepsilon}}
\newcommand{\kl}{\operatorname{kl}}
\newcommand{\cc}{\ensuremath{\phi_{\Delta}}}
\newcommand{\argmin}{\operatorname*{arg\,min}}
\newcommand{\argmax}{\operatorname*{arg\,max}}

\newcommand{\papertitle}{Ranking Is Not Deciding:\\ Anytime Regret Guarantees for Robot Policy Deployment}
\title{\papertitle}

\author{\begin{tabular}[t]{@{}c@{\hspace{1.4em}}c@{\hspace{1.4em}}c@{\hspace{1.4em}}c@{}}
Hamed Khosravi$^{1}$ & Ville Kuosmanen$^{2}$ & Felix Widmaier$^{3}$ & Xiaoming Huo$^{1}$\\[-0.1em]
{\small hkhosravi7@gatech.edu} & {\small ville@saferobotics.co} & {\small felix.widmaier@tuebingen.mpg.de} & {\small huo@gatech.edu}\\[0.45em]
\end{tabular}\\
{\normalsize $^{1}$Georgia Institute of Technology \quad $^{2}$Armnet \quad $^{3}$Max Planck Institute for Intelligent Systems, T\"ubingen}}

\begin{document}
\maketitle

\begin{abstract}
A robotics team may have several trained policies for the same task but needs to
choose one to deploy. Each policy controls the robot's actions, and choosing a
poor one can lead to repeated failures. To compare them, the team can run each
policy on a real robot, but these trials require robot and operator time. With
limited trials, one policy may appear best even when another performs better.
This raises a practical question: is there enough evidence to deploy the current
choice, or should we spend more time testing? Simulation-based evaluation offers inexpensive policy estimates, but real-robot deployment still requires accounting for performance uncertainty.
Sequential methods guide testing and stopping, but their estimates of the risk
of a poor choice can be loose or unavailable before stopping. We seek to
determine when there is enough evidence to confidently deploy a policy close to
the best with minimal robot time. We introduce DRIVE (Deployment Regret
Inference via Experiments), which gives a high-confidence bound
on how much worse the chosen policy could perform than the best after every
trial. The bound remains valid even if testing stops early. DRIVE can asymptotically minimize testing cost for a chosen performance gap. It
also allows teams to start with a less strict performance requirement and tighten
it as testing continues, with theoretical guarantees for both. Across all 12 ArmnetBench tasks,
DRIVE selects the highest-ranked policy, yet the recorded trials certify a
10-percentage-point deployment guarantee on only one. DRIVE reduces testing time
in replays of recorded trials and in simulated vision-language-action evaluations. In live SO-101 and TriFinger
experiments, DRIVE adaptively selects robot trials and requires the fewest
trials to certify deployment.
\end{abstract}

\section{Introduction}
\label{sec:intro}

\begin{figure*}[t]
\centering
\includegraphics[width=\textwidth]{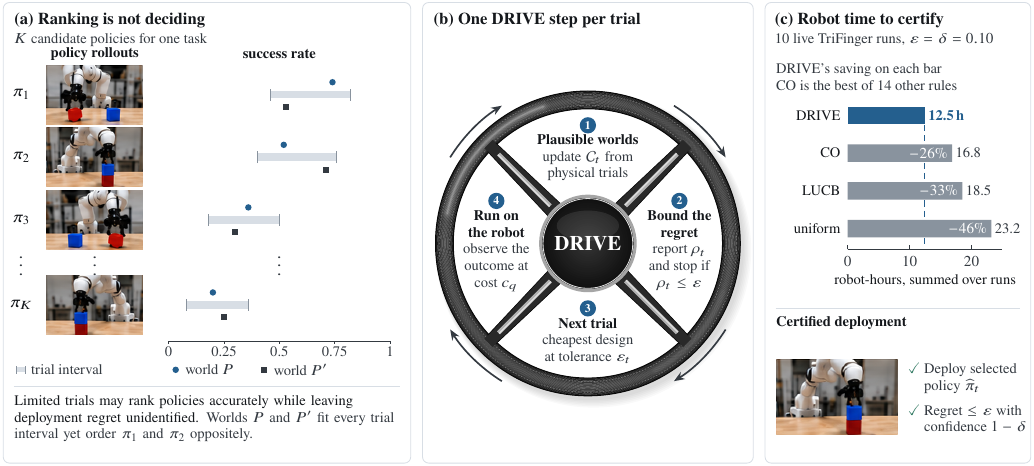}
\caption{\textbf{Ranking is not deciding.} (a) Illustrative worlds $P$ and $P'$ fit the same trials but favor different policies. (b) DRIVE updates the plausible worlds $\mathcal C_t$, bounds the regret of its choice $\widehat\pi_t$ by $\rho_t$ and selects a test of cost $c_q$ at working tolerance $\varepsilon_t$. It stops at $\rho_t\le\varepsilon$. (c) Robot-hours each rule needs to certify, summed over 10 live TriFinger runs.}
\label{fig:overview}
\end{figure*}

A robotics company may have $K\ge2$ candidate policies trained for the same task
and must choose one to deploy.
A policy uses camera images and sensor readings to choose robot actions.
Choosing poorly can cause failures. We call the difference between the
best and chosen policies' true success rates \emph{regret}.

Choosing a reliable policy requires physical testing. A policy is
\emph{reliable} when its success rate is within a set tolerance of the best. Testing takes robot and operator time (cost). Each trial runs one policy and records its outcome, and the robot must then be reset. Many trials
are costly, but a few trials leave performance uncertain
\citep{suresim,scape,activeeval,step,nscore}.

The policy that performs best in the observed trials may still be a poor
deployment choice. Suppose policy A succeeds in eight of ten trials and B in
seven. A appears better, but their true success rates remain uncertain.

Score-based and simulation-assisted evaluation estimates policy performance cheaply \citep{simpler,worldgym,worldeval,veorobotics,wmbench,scalableeval}. Deployment still needs to account for uncertain real-robot outcomes.

Best-arm identification methods \citep{gk2016,russo2016} guide testing and stopping, but their
regret bounds can be loose or unavailable before stopping. These methods call each policy an \emph{arm}.
Lower--upper confidence-bound sampling (LUCB) and its anytime version AT-LUCB
use separate confidence intervals \citep{lucb,jun2016}. The top-two rule
EB-TC$\varepsilon$, the Chernoff-overlap rule (CO) and the Cost-Aware Pairwise
Exploration Task (CAET) use pairwise evidence, some accounting for trial costs \citep{ebtc,cabai,caet}. Recent anytime methods primarily report a partial ranking \citep{anyrank} or a selected arm \citep{hwang2026,komiyama2026}.

We formulate robot deployment as choosing a reliable policy while
minimizing physical testing time \citep{manski2000,stoye2012}. After each trial, the team can test
another policy or stop \citep{chernoff1959}. We seek a policy whose
success rate is within $\varepsilon$ of the best with probability at
least $1-\delta$. Here $\varepsilon$ is the allowed gap and $\delta$
the error probability.
Testing may also end early, so we want a bound on the chosen policy's regret
after every trial. We call these bounds \emph{valid} if all of them hold together
with probability at least $1-\delta$.

We propose DRIVE (Deployment Regret Inference via Experiments) to certify
deployment choices and guide physical testing. DRIVE tracks every set of true success rates
consistent with the trials. After every trial, it reports a numerical bound on
how much worse the chosen policy could be than the best. If the bound exceeds
the allowed gap, DRIVE picks the next test by uncertainty and cost. Otherwise it
stops. When several tolerances matter, DRIVE steers testing to certify looser
ones earlier.
Figure~\ref{fig:overview} gives an overview of this work, and
Table~\ref{tab:position} compares related methods.

\begin{table}[t]
\centering
\caption{\textbf{Robot-policy evaluation methods.}}
\label{tab:position}
\scriptsize
\setlength{\tabcolsep}{2pt}
\renewcommand{\arraystretch}{1.05}
\begin{tabular}{@{}
>{\raggedright\arraybackslash}p{0.48\columnwidth}
>{\raggedright\arraybackslash}p{0.24\columnwidth}
>{\raggedright\arraybackslash}p{0.21\columnwidth}@{}}
\toprule
\textbf{Approach} & \textbf{Reported output} & \textbf{Testing goal} \\
\midrule
AT-LUCB / LUCB \citep{lucb,jun2016}
& Per-policy uncertainty
& Near-best policy \\

EB-TC$\varepsilon$ / CO / CAET \citep{ebtc,cabai,caet}
& Pairwise stopping evidence
& Choice at a target gap \\

AnyRank / STEP / N-SCORE \citep{step,nscore,anyrank}
& Pairwise evidence or ranking
& Compare policies \\

Anytime best-arm \citep{hwang2026,komiyama2026}
& Selection guarantee
& Choice at any stopping time \\

Score-based evaluation \citep{worldeval,suresim,activeeval}
& Estimated score or rank
& Evaluate candidate policies \\

\textbf{DRIVE (ours)}
& \textbf{Numerical regret bound after each trial}
& \textbf{Certified deployment at one or several tolerances} \\
\bottomrule
\end{tabular}
\end{table}

Our contributions are as follows.
\begin{itemize}[leftmargin=*,itemsep=2pt,topsep=3pt]
\item \textbf{Problem formulation (Section~\ref{sec:theory}).}
We define the decision radius, the smallest worst-case regret the data allow.
\item \textbf{DRIVE method (Section~\ref{sec:drive}).}
We give an anytime regret bound from pairwise policy comparisons. Tests adapt to uncertainty and robot time for one tolerance or several.
\item \textbf{Theoretical guarantees (Section~\ref{sec:guarantees}).}
We prove that the bound holds after every trial with probability at least
$1-\delta$. We give a testing-cost lower bound and show asymptotic cost
optimality under stated conditions. We also study steering and, in the appendix,
changing robot conditions.
\item \textbf{Robot evaluation (Section~\ref{sec:exp}).}
We evaluate DRIVE on robot benchmarks, simulated manipulation, and over 90
robot-hours of live experiments. In every live comparison, it requires the fewest
trials.
\end{itemize}

\section{Problem formulation}
\label{sec:theory}

\subsection{Policy choice and physical evidence}
\paragraph{Policies.}
A team must deploy one policy from a finite menu
$\PiPol=\{\pi_1,\ldots,\pi_K\}$ of $K\ge2$ robot
policies, indexed by $i=1,\ldots,K$. We call $\pi_i$ policy $i$. Choosing a poor
policy causes more task failures, while testing consumes
robot time. A policy maps observations, such as camera images,
to actions. Let $\cM$ contain the possible physical worlds,
meaning robot and task conditions that affect outcomes.
The actual world is $P^\star\in\cM$, and $P$ is any world in $\cM$.

\paragraph{Physical trials.}
The team learns through repeatable physical tests, called
\emph{probes}. A \emph{trial} is one execution of a probe.
The set $\cQ$ contains available probes,
and $\cB\subseteq\cQ$ those tested so far. One trial of
probe $q\in\cQ$ produces an outcome $Y_q$ with distribution
$P^q$ in world $P$ and costs $c_q>0$ seconds of robot
time, including resetting and scoring the task.

\paragraph{Regret.}
Let $J_P(\pi)$ be the expected loss of policy $\pi$
in world $P$, with smaller loss better. Its \emph{regret}
is the additional loss relative to the best available
policy, $r_P(\pi)=J_P(\pi)-\min_{\pi'\in\PiPol}J_P(\pi')$.
Here $\pi'$ ranges over the candidate policies.
A policy is \emph{$\varepsilon$-optimal} when
$r_P(\pi)\le\varepsilon$, where $\varepsilon\ge0$ is the
allowed performance gap. For binary success or failure,
let $\theta_i$ be policy $\pi_i$'s success probability.
With $J_P(\pi_i)=-\theta_i$, regret is the success-rate
gap to the best policy. Some tasks instead score a trial in $[0,1]$, such as
the fraction of a task completed \citep{nscore}. Then $\theta_i$ is the mean score,
and regret is the gap in mean scores.

\paragraph{Example.}
A packing robot stacks boxes of pens for shipment. Each
policy $\pi_i$ chooses actions for this task, and a
probe $q_i$ runs it once. The observed outcome $Y_{q_i}$
is $1$ for a completed stack and $0$ for a failure.
The actual setup is $P^\star$, the trial takes
$c_{q_i}$ seconds, and its success probability is $\theta_i$.
A regret of $0.10$ means ten additional failed stacks
per 100 attempts on average compared with the best policy.

\subsection{Objective and sufficient evidence}
\paragraph{Testing rules.}
A testing rule
selects probes using past outcomes and decides when to stop. Let $\tau$ be
the number of trials it runs. Let $\widehat\pi_\tau\in\PiPol$ be the policy
it returns after those trials. We call it the \emph{deployment decision}. It is
reliable when $r_{P^\star}(\widehat\pi_\tau)\le\varepsilon$. The rule's total robot
time is $C(\tau)=\sum_{k=1}^\tau c_{q_k}$, where $q_k$
is the probe run on trial $k$.

\paragraph{Objective.}
We seek a policy within $\varepsilon$ of the best
with confidence at least $1-\delta$, while minimizing
physical testing time. The error probability
$\delta\in(0,1)$ is fixed in advance. Writing $\mathbb E_{P^\star}$
for expectation under the actual world and $\Pr_P$ for
probability under world $P$, the objective is to minimize $\mathbb E_{P^\star}[C(\tau)]$ subject to
$\Pr_P(r_P(\widehat\pi_\tau)\le\varepsilon)\ge1-\delta$ for every $P\in\cM$.
This is \emph{$\delta$-correctness}, a reliable choice with probability at least
$1-\delta$ in every allowed world. For example,
$\varepsilon=\delta=0.10$ requires a policy
within ten percentage points of the best with at least $90\%$ probability.

\paragraph{Stopping early.}
If robot time runs out, the team needs a bound on its current choice's regret. We
therefore want a valid bound after every trial.

\paragraph{Ranking.}
A policy can rank first among those tested and still
have large regret. Suppose $\pi_1$ and $\pi_2$ have
success probabilities $0.80$ and $0.75$, while $\pi_3$
is untested. Its rate could be $0.60$ or $0.95$.
Both possibilities agree on the tested policies, but
in the second, deploying $\pi_1$ loses fifteen
percentage points. More tests of only $\pi_1$ and
$\pi_2$ cannot resolve that uncertainty. These tests thus cannot certify $\pi_1$ at $\varepsilon=0.10$.

\paragraph{Sufficient evidence.}
Let $\cF\subseteq\cM$ be a set of worlds compatible with
the available evidence, meaning worlds that the evidence cannot rule out. The \emph{decision radius}
$\rhoD(\cF)$ is the smallest worst-case
regret of one policy across those worlds,
\begin{equation}
\rhoD(\cF)=\min_{\pi\in\PiPol}\sup_{P\in\cF}r_P(\pi).
\label{eq:radius}
\end{equation}
If $\rhoD(\cF)\le\varepsilon$, one policy is
$\varepsilon$-optimal in every compatible world. Otherwise each policy has
regret above $\varepsilon$ in some compatible world.

\section{DRIVE}
\label{sec:drive}

Figure~\ref{fig:overview}(b) summarizes DRIVE. It updates the
plausible-world set, bounds deployment regret and chooses the next test.
It repeats until the bound meets the tolerance.

\subsection{Plausible success rates}
\label{sec:alg}
\paragraph{Trial data.}
Each world $P$ determines success rates
$\theta(P)=(\theta_1(P),\ldots,\theta_K(P))\in[0,1]^K$, written $\theta$ when the
world is clear. After $t$ trials, policy $i$ has $n_i(t)$ trials and $s_i(t)$
successes, so its observed success rate is $\widehat\theta_i(t)=s_i(t)/n_i(t)$. One
trial of policy $i$ uses probe $q_i$ and costs $c_i=c_{q_i}$ seconds. The total
robot time is $C(t)=\sum_i c_i n_i(t)$. A warm-up runs each policy the same small number of times, written $n_{\mathrm{init}}\ge1$, so every policy has an observed success rate before the first bound.

\paragraph{Pair checks.}
Deployment depends on differences between policies, so DRIVE checks candidate
success rates two policies at a time. Let $\kl(x,y)$ be the Bernoulli
Kullback--Leibler (KL) divergence between success probabilities $x$ and $y$. For
distinct $i,j\in\{1,\ldots,K\}$, a candidate pair $(u,v)$ of their success rates
stays plausible after $t$ trials while the evidence against it stays below a
threshold $\beta_{ij}(t)=\beta_{ji}(t)$,
\begin{equation}
 n_i(t)\kl\!\big(\widehat\theta_i(t),u\big)
 +n_j(t)\kl\!\big(\widehat\theta_j(t),v\big)
 \le\beta_{ij}(t).
\label{eq:pairset}
\end{equation}
For binary outcomes, the left side is the log-likelihood ratio of the observed outcomes
under the observed rates against $(u,v)$. The threshold adds a Jeffreys-mixture penalty for
each policy, so the true pair passes at every trial with probability at
least $1-\delta/(K-1)$ \citep{gk2016,kk2021}.

\paragraph{Plausible worlds.}
Let $S_{ij,t}$ contain the plausible
pairs. The \emph{plausible-world set} $\cC_t\subseteq\cM$ keeps every world $P$ in
which some best policy $b$ of $P$ passes its $K-1$ pair checks, that is
$(\theta_b(P),\theta_j(P))\in S_{bj,t}$ for every $j\ne b$.

\subsection{Regret bound and stopping rule}
\label{sec:certificate}
DRIVE bounds the regret of a candidate policy $i$ by the largest advantage $v-u$
that a rival $j$ could have over $i$ among the plausible pairs
$(u,v)\in S_{ij,t}$. DRIVE considers two candidates, the empirical leader
$a_t=\argmax_i\widehat\theta_i(t)$ and the policy with the smallest worst-case regret
over separate confidence intervals $[L_i(t),U_i(t)]$, each at error level $\delta/K$. We call the product of these intervals the \emph{box}.
With $A_t$ the indices of the two candidates, the computed bound is
\begin{equation}
\bar\rho_t=\min_{i\in A_t}\max\left\{0,
\max_{j\ne i}\sup_{(u,v)\in S_{ij,t}}(v-u)\right\}.
\label{eq:computed-radius}
\end{equation}
DRIVE chooses the minimizing candidate $\widehat\pi_t$. It reports
$\rho_t\ge\bar\rho_t$, computed with every threshold rounded up so that numerical
error cannot shrink the bound. Every world in $\cC_t$ passes the pair check between
one of its best policies and $\widehat\pi_t$, so $\rho_t\ge\sup_{P\in\cC_t}r_P(\widehat\pi_t)$.
Thus $\rho_t$ also bounds the decision radius $\rhoD(\cC_t)$. It \emph{certifies} $\widehat\pi_t$ and stops
when $\rho_t\le\varepsilon$.

\begin{algorithm}[t]
\caption{DRIVE}
\label{alg:drive}
\begin{algorithmic}[1]
\REQUIRE Policies $\PiPol$, tolerance $\varepsilon\in(0,1)$, error level $\delta$, costs $c_i$, warm-up $n_{\mathrm{init}}$, setting (fixed target or steering), and for steering a step $h>0$ and cap $\bar\varepsilon\in[\varepsilon,1)$
\STATE Run each policy $n_{\mathrm{init}}$ times and set $t\gets Kn_{\mathrm{init}}$
\WHILE{true}
  \STATE Update $n_i(t)$, $C(t)$, $\widehat\theta_i(t)$, $S_{ij,t}$ and $[L_i(t),U_i(t)]$
  \STATE Compute $\widehat\pi_t$ by Eq.~\eqref{eq:computed-radius} and its rounded-up bound $\rho_t$
  \IF{$\rho_t\le\varepsilon$}
    \STATE \textbf{return} $(\widehat\pi_t,\rho_t)$
  \ENDIF
  \STATE $\varepsilon_t\gets\varepsilon$, or $\min\{\bar\varepsilon,\max(\varepsilon,\rho_t-h)\}$ when steering
  \STATE Solve Eq.~\eqref{eq:mindesign} at $\varepsilon_t$ for $n^\star$
  \STATE $w_i^\star\gets c_i n_i^\star/\sum_j c_j n_j^\star$
  \IF{$\min_i n_i(t)<t^{2/3}/K$}
    \STATE $i_{t+1}\gets\argmin_i n_i(t)$
  \ELSIF{$\varepsilon_t>\varepsilon$}
    \STATE $i_{t+1}\gets\argmax_i\{n_i^\star-n_i(t)\}$
  \ELSE
    \STATE $i_{t+1}\gets\argmax_i\{w_i^\star-c_i n_i(t)/C(t)\}$
  \ENDIF
  \STATE Run $\pi_{i_{t+1}}$, record its outcome, and set $t\gets t+1$
\ENDWHILE
\end{algorithmic}
\end{algorithm}

\subsection{Adaptive trial selection}
\label{sec:trialdesign}
A team may need a guarantee at one prescribed tolerance $\varepsilon$. It may also
accept a looser guarantee earlier while testing continues toward $\varepsilon$. Both
settings use the same regret bound and stopping rule. Both plan trials with a
\emph{working tolerance} $\varepsilon_t$, which equals $\varepsilon$ for a fixed target.

If $\rho_t>\varepsilon$, DRIVE plans the cheapest trials that would rule out every
rival able to beat the empirical leader $a_t$ by more than $\varepsilon$. Let
$m=(m_1,\ldots,m_K)\ge0$ be real-valued planned trial counts and let
$\bar\beta_t=(K-1)^{-1}\sum_{j\ne a_t}\beta_{a_tj}(t)$ be the average pairwise
threshold. Let $x\in[0,1-\varepsilon]$ stand for a possible success rate of the leader,
so a rival at rate $x+\varepsilon$ beats it by exactly $\varepsilon$. The target counts
$n^\star=(n_1^\star,\ldots,n_K^\star)$, called the \emph{design}, solve
\begin{equation}
\begin{gathered}
 n^\star\in\argmin_{m\ge0}\sum_{i=1}^{K}c_i m_i
 \quad\text{subject to, for all }j\ne a_t,\\[-2pt]
 \min_{x\in[0,1-\varepsilon]}
 \left[m_{a_t}\kl(\widehat\theta_{a_t}(t),x)
 +m_j\kl(\widehat\theta_j(t),x+\varepsilon)\right]
 \ge\bar\beta_t.
\end{gathered}
\label{eq:mindesign}
\end{equation}
The constraints require enough evidence to rule out each such rival. The
objective minimizes robot time. DRIVE solves Eq.~\eqref{eq:mindesign} at the working tolerance $\varepsilon_t$ in
place of $\varepsilon$.

\paragraph{Fixed-target allocation.}
The design gives policy $i$ the share $w_i^\star=c_in_i^\star/\sum_jc_jn_j^\star$ of
the planned robot time. DRIVE tests the policy whose actual share
$c_in_i(t)/C(t)$ lies furthest below $w_i^\star$. We call this rule
\emph{share tracking}.

\paragraph{Steering across tolerances.}
When several tolerances matter, the working tolerance follows the current bound.
DRIVE fixes a step $h>0$ and a cap $\bar\varepsilon\ge\varepsilon$. It sets
$\varepsilon_t=\min\{\bar\varepsilon,\max(\varepsilon,\rho_t-h)\}$, a target a step $h$
below $\rho_t$ that never falls below $\varepsilon$ or rises above $\bar\varepsilon$.
While $\varepsilon_t>\varepsilon$, DRIVE tests the policy with the largest shortfall
$n_i^\star-n_i(t)$ from its target count. Once $\rho_t$ comes within $h$ of
$\varepsilon$, it returns to share tracking.

In both settings, a policy with fewer than $t^{2/3}/K$ trials is tested first. This
forced exploration keeps every estimate improving so the design approaches the
true one. Algorithm~\ref{alg:drive} states the full loop. Appendices~\ref{app:sets} and~\ref{app:algo} give its details.

\section{What DRIVE guarantees}
\label{sec:guarantees}

Section~\ref{sec:validity} asks whether a team
can trust DRIVE's choice if testing stops after any trial.
Section~\ref{sec:costopt} asks how much robot time certification needs.
Appendix~\ref{app:proofs} gives the proofs.

\subsection{The regret bound holds after every trial}
\label{sec:validity}

\begin{assumption}[Trial outcomes]
\label{ass:trials}
Trial outcomes are independent across trials and policies. The outcomes of policy
$\pi_i$ are identically distributed scores in $[0,1]$ with fixed mean $\theta_i$. Success or failure is
the binary case, with success probability $\theta_i$. For scores, $s_i(t)$ is
the sum of policy $i$'s observed scores. The next policy is chosen using only
previously observed results.
\end{assumption}

\noindent Let $a^\star$ index a best policy in world $P^\star$.
Combining its $K-1$ pairwise anytime comparisons, each with error
level $\delta/(K-1)$, gives
$\Pr_{P^\star}(P^\star\in\cC_t\ \forall t)\ge1-\delta$.
This coverage yields the following guarantee.

\Needspace{3\baselineskip}
\begin{theorem}[Anytime deployment guarantee]
\label{thm:anytime}
Let $\cC_t\subseteq\cM$ be sets of worlds built from the observations through
trial $t$, and let $\widehat\pi_t\in\PiPol$ be a possibly data-dependent policy with
$\rho_t\ge\sup_{P\in\cC_t}r_P(\widehat\pi_t)$. Suppose
$\Pr_{P^\star}(P^\star\in\cC_t\ \forall t)\ge1-\delta$. Then, with
probability at least $1-\delta$, $r_{P^\star}(\widehat\pi_t)\le\rho_t$ for every
trial $t$, whatever probes were chosen. Hence stopping at the first $t$ with
$\rho_t\le\varepsilon$ returns an $\varepsilon$-optimal policy with probability
at least $1-\delta$.
\end{theorem}

\paragraph{Interpretation.}
After each trial, $\rho_t$ bounds how much worse the chosen policy could be than
the best. When $\rho_t\leq\varepsilon$, the team can stop and deploy with confidence
at least $1-\delta$. Existing methods \citep{gk2016,gk2021,ebtc,molitor2026}
return a policy but do not report a bound on its regret after every trial. DRIVE turns a pairwise stopping
test into a bound on the deployed policy's regret. A team can stop at any trial
and still know its guarantee.

\subsection{Testing cost can be asymptotically optimal}
\label{sec:costopt}

For candidate $\pi_a$, let
$\operatorname{Alt}^a_\varepsilon=
\{Q\in\cM\mid r_Q(\pi_a)>\varepsilon\}$ be the worlds
where that policy would fail the required tolerance.
Let $w_q\ge0$ be the share of robot time spent on probe
$q\in\cQ$, with $\sum_{q\in\cQ}w_q=1$. The KL divergence
$D_{\mathrm{KL}}(P^q\Vert Q^q)$ between the outcome distributions of probe $q$ in
worlds $P$ and $Q$ measures how much one trial helps tell them apart. The largest
worst-case information gained per robot-second is the
\emph{decision-information rate},
\begin{equation}
\GammaA{a}(P)=\sup_{w\ge0,\ \sum_qw_q=1}
\inf_{Q\in\operatorname{Alt}^a_\varepsilon}
\sum_{q\in\cQ}\frac{w_q}{c_q}
D_{\mathrm{KL}}\!\left(P^q\Vert Q^q\right).
\label{eq:gamma}
\end{equation}
The allocation $w$ is chosen against the hardest alternative world.
For $\delta<1/2$, a change-of-measure argument \citep{kcg2016} shows that any
$\delta$-correct testing rule that returns a particular $\varepsilon$-optimal
policy $\pi_a$ with probability at least $1-\delta$ under world $P$ must satisfy
$\mathbb E_P[C(\tau)]\ge\kl(1-\delta,\delta)/\GammaA{a}(P)$.

\begin{theorem}[Asymptotic physical-cost optimality]
\label{thm:opt}
Suppose the trials come from world $P$, and let $a^\star$ be its unique
best-policy index.
Let $\tau_\delta$ be the stopping trial of DRIVE with fixed-target allocation at error
level $\delta$, and let $C(\tau_\delta)$ be its total robot time.
Assume the following.

\textbf{(i) Trials.}
Assumption~\ref{ass:trials} holds with binary outcomes. Each probe runs one
policy and costs $c_q$ seconds, where
$0<c_{\min}\le c_q\le c_{\max}<\infty$.

\textbf{(ii) Stable design.} The population version of
Eq.~\eqref{eq:mindesign}, using true success rates, leader
$a^\star$, and threshold $1$ in place of $\bar\beta_t$,
has a unique solution continuous in $P$.

\textbf{(iii) Cheapest $\varepsilon$-optimal policy.}
The best policy is cheapest to certify among
$\varepsilon$-optimal policies, meaning
$\GammaA{a^\star}(P)\ge\GammaA{a}(P)$ for every
$a\in\{1,\ldots,K\}$ with $r_P(\pi_a)\le\varepsilon$.

Then, as $\delta\to0$, $C(\tau_\delta)/\log(1/\delta)$ converges almost surely
to $1/\GammaA{a^\star}(P)$. The limit holds in expectation if the normalized costs are uniformly integrable.
In that case, no $\delta$-correct testing rule returning one fixed
policy with probability at least $1-\delta$ is asymptotically
cheaper. If $\pi_{a^\star}$ is the only $\varepsilon$-optimal
policy, this covers all $\delta$-correct testing rules.
\end{theorem}

Theorem~\ref{thm:opt} fixes one tolerance. A team may want $0.20$ early and
$0.10$ later from one campaign.

\begin{theorem}[Optimal certification across tolerances]
\label{thm:tol}
Let $\tau_{\varepsilon'}$ be the first trial with $\rho_t\le\varepsilon'$, for
$\varepsilon'\in[\varepsilon,\bar\varepsilon]$. Suppose the conditions of
Theorem~\ref{thm:opt} hold at every such tolerance with a uniquely cheapest best
policy. Suppose also that the design counts are continuous and never fall as the
tolerance tightens. If the steering step $h_\delta$ tends to $0$ as $\delta\to0$
and $\rho_t$ is computed to within $h_\delta$, then steered DRIVE has
$C(\tau_{\varepsilon'})/\log(1/\delta)\to1/\Gamma^\star_{\varepsilon',a^\star}(P)$
almost surely for every $\varepsilon'$ at once. With a fixed step $h$, the limit superior is at
most $1/\Gamma^\star_{\max(\varepsilon,\varepsilon'-h),a^\star}(P)$. Here
$\Gamma^\star_{\varepsilon',a^\star}(P)$ is the rate of Eq.~\eqref{eq:gamma} at
tolerance $\varepsilon'$. No rule that stops on the same regret bound with
diverging trial counts is asymptotically cheaper.
\end{theorem}

\paragraph{Interpretation.}
Steering lets a team reach a looser deployment guarantee sooner while continuing
toward a stricter one, using the least robot time in the long run under the
stated conditions. Existing cost-aware rules \citep{cabai,harding2025} optimize one
fixed objective and report no bound during testing. With steering, DRIVE reaches the
cost limit at every tolerance at once. A fixed allocation cannot do this when
tolerances need different trial mixes.

\section{Experiments}
\label{sec:exp}

We evaluate DRIVE on robot benchmarks, live physical robots, and simulated
vision-language-action (VLA) policies. We ask whether benchmark rankings justify
deployment, how much testing time DRIVE saves, and whether its bound holds during testing.

Our live experiments ran for over 90 robot-hours on an SO-101 arm cell of the
ArmnetBench arm farm~\citep{armnetbench,lerobot} and on TriFinger
robots~\citep{rrc2021,trifinger}. Each episode below is one trial. All
experiments use $\delta=0.1$.

\subsection{Are benchmark rankings enough to deploy?}
\label{sec:q1}
Robot benchmarks store trials that were already run. We call them
\emph{recorded trials}. Benchmarks rank policies using these trials, but a correct
ranking may not provide enough evidence for deployment. We examine whether the available
trials can certify a policy without additional testing.

\begin{figure}[t]
\centering
\includegraphics[width=0.94\columnwidth]{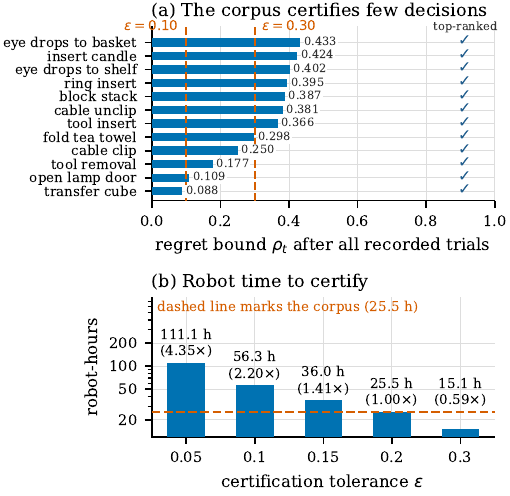}
\caption{\textbf{What ArmnetBench trials certify.} (a) DRIVE regret bound $\rho_t$ after each task's recorded trials ($\delta=0.1$). A check marks a task where DRIVE's choice has the highest recorded success rate. (b) Predicted robot-hours to certify versus the 25.5 recorded hours.}
\label{fig:corpus}
\end{figure}

\textbf{Recorded rankings can identify the apparent best policy while leaving
deployment uncertain.} ArmnetBench~\citep{armnetbench} records 2,518 trials of
seven policies on 12 SO-101 arm tasks. On every task DRIVE selects a policy with
the highest recorded success rate. Figure~\ref{fig:corpus}(a) marks this for each
task. However, the same panel shows that these trials certify only one decision at $\varepsilon=0.10$ and five at
$\varepsilon=0.30$. On one task, cable clip, every recorded trial fails. We call the
other 11 tasks \emph{nondegenerate}.

\textbf{Certification needs more robot time than the benchmark recorded.} We
predict DRIVE's robot time as the cost of the design of Eq.~\eqref{eq:mindesign} at the
recorded success rates and trial durations. Its threshold is the average pairwise
threshold at 40 trials per policy. On nondegenerate tasks this cost is the
threshold divided by the rate of Eq.~\eqref{eq:gamma}. Figure~\ref{fig:corpus}(b) shows that certifying all 12
decisions at a 10-point gap would take about 56 robot-hours. That is more than
twice the 25.5 hours ArmnetBench recorded. A 5-point gap would take about 111
hours.

\subsection{Does DRIVE reduce robot time to certification?}
\label{sec:cost}
The recorded trials leave most deployment decisions unresolved, so more testing is needed. We compare DRIVE with existing methods to determine how
efficiently they certify a policy. We repeat each replay 100 times with outcomes drawn at random from the recorded
trials. Every method uses the same 100 random seeds. Costs are mean trial times, and robot-hours sum the recorded times. We
first compare complete testing rules, which choose both the trials and when to
stop. We then give every method DRIVE's stopping rule, so
only trial selection differs. Each comparison has one target, so DRIVE uses fixed-target allocation.

\begin{table}[t]
\centering
\caption{\textbf{ArmnetBench certification time.} Robot-hours summed over tasks, mean of 100 replays ($\delta=0.1$). $\geq$ marks lower bounds from replays stopped at the robot-time cap. (a) 12 tasks. LUCB, Top-Two Thompson and Uniform use box stopping. Others use their own tests. (b) 11 nondegenerate tasks.}
\label{tab:replay}
\footnotesize\setlength{\tabcolsep}{3pt}
\begin{tabular*}{\columnwidth}{@{\extracolsep{\fill}}lrr@{}}
\toprule
Method & $\varepsilon=0.10$ & $\varepsilon=0.20$ \\
\midrule
\multicolumn{3}{@{}l}{\emph{(a) Complete testing rules.}} \\
Uniform & $\geq237$ & $88$ \\
LUCB \citep{lucb} & $90$ & $37$ \\
Top-Two Thompson \citep{russo2016} & $90$ & $38$ \\
EB-TC$\varepsilon$ \citep{ebtc} & $\geq186$ & $87$ \\
CO \citep{cabai} & $89$ & $38$ \\
CAET \citep{caet} & $115$ & $55$ \\
\textbf{DRIVE} & $\mathbf{64}$ & $\mathbf{25}$ \\
\midrule
\multicolumn{3}{@{}l}{\emph{(b) Shared stopping rule: only trial selection differs.}} \\
Uniform & $154.2$ & $52.9$ \\
LUCB \citep{lucb} & $\geq238.7$ & $24.6$ \\
Top-Two Thompson \citep{russo2016} & $74.0$ & $25.3$ \\
EB-TC$\varepsilon$ \citep{ebtc} & $57.5$ & $22.2$ \\
TTUCB \citep{ttucb} & $60.1$ & $23.5$ \\
CO \citep{cabai} & $62.6$ & $24.9$ \\
CAET \citep{caet} & $65.2$ & $25.4$ \\
\textbf{DRIVE} & $\mathbf{56.5}$ & $\mathbf{21.7}$ \\
\bottomrule
\end{tabular*}
\end{table}

\textbf{DRIVE certifies decisions with substantially less robot time than
the baseline testing rules.} Table~\ref{tab:replay}(a) shows that at
$\varepsilon=0.10$, DRIVE uses 64 robot-hours across 12 tasks, compared with
89--90 hours for the strongest baselines. At $\varepsilon=0.20$, DRIVE uses 25 hours against 37--38.

\textbf{Under the same stopping rule, DRIVE's trial selection needs the least
robot time.} Table~\ref{tab:replay}(b) shows that at $\varepsilon=0.10$, DRIVE uses
56.5 robot-hours, compared with 57.5 for EB-TC$\varepsilon$, the closest method, and
60.1--65.2 for TTUCB, CO and CAET. At $\varepsilon=0.20$, DRIVE again has the lowest
total, at 21.7 hours. When several tolerances matter, steering lowers DRIVE's cost
further.

\subsection{Can DRIVE certify at several tolerances?}
\label{sec:tol}
Teams may need to deploy a policy before reaching their strictest tolerance. We examine whether one sequence of tests can efficiently certify
decisions at different tolerances. We run one testing campaign toward
$\varepsilon=0.10$ and record when the regret bound first meets each looser
tolerance. DRIVE uses steering in this setting. Fixed-target DRIVE,
EB-TC$\varepsilon$ and TTUCB run the same campaign without steering.

\begin{table}[t]
\centering
\caption{\textbf{Robot-hours to certify at five tolerances.} Sums over 11 nondegenerate ArmnetBench tasks, averaged over 100 replays with DRIVE stopping ($\delta=0.1$). Fixed-target DRIVE, EB-TC$\varepsilon$ and TTUCB keep one target throughout.}
\label{tab:tol}
\footnotesize\setlength{\tabcolsep}{3.5pt}
\begin{tabular}{@{}lrrrrr@{}}
\toprule
Testing rule & $0.30$ & $0.25$ & $0.20$ & $0.15$ & $0.10$ \\
\midrule
EB-TC$\varepsilon$ \citep{ebtc} & 14.8 & 19.6 & 25.9 & 35.4 & 57.5 \\
TTUCB \citep{ttucb} & 12.4 & 16.6 & 23.5 & 35.2 & 60.1 \\
DRIVE, fixed target & 16.2 & 21.4 & 29.0 & 38.6 & 56.5 \\
\textbf{DRIVE, steered} & \textbf{11.3} & \textbf{14.9} & \textbf{21.2} & \textbf{32.0} & \textbf{55.1} \\
\bottomrule
\end{tabular}
\end{table}

\begin{table*}[t]
\centering
\footnotesize
\caption{\textbf{Live TriFinger certification} ($\varepsilon=\delta=0.10$). The graded score in (b) is the fraction of time at goal. Eps.\ is episodes, Robot-h total hours, Med.\ median minutes per run, Saved hours DRIVE saves and Lower runs where DRIVE uses fewer episodes. $p_{\text{Holm}}$ is the one-sided sign-test $p$-value adjusted over all rules. Stop is the stopping test, ours (DRIVE), own (the rule's), box (per-policy intervals) or Gaussian (EB-TC$\varepsilon$'s). $\geq$ denotes unfinished certification. Bold and underline mark best and second best among rules certifying every run.}
\label{tab:tfbin}
\setlength{\tabcolsep}{5pt}
\begin{tabular*}{\textwidth}{@{\extracolsep{\fill}}llrrrrrrrrrrrr@{}}
\toprule
 & & \multicolumn{6}{c}{(a) Binary success, 10 runs} & \multicolumn{6}{c}{(b) Graded score, 6 runs} \\
\cmidrule(lr){3-8}\cmidrule(l){9-14}
Method & Stop & Eps. & Robot-h & Med. & Saved & Lower & $p_{\text{Holm}}$ & Eps. & Robot-h & Med. & Saved & Lower & $p_{\text{Holm}}$ \\
\midrule
DRIVE (ours) & ours & \textbf{742} & \textbf{12.5} & \textbf{72.2} & -- & -- & -- & \textbf{735} & \textbf{12.5} & \textbf{116.5} & -- & -- & -- \\
\midrule
\multicolumn{14}{@{}l}{\emph{Target: within $\varepsilon$ of the best}} \\
LUCB~\citep{lucb} & box & 1139 & 18.5 & 115.1 & 6.0 & 10/10 & .014 & $\geq$987 & $\geq$16.5 & $\geq$155.6 & $\geq$4.0 & 6/6 & .219 \\
CO~\citep{cabai} & own & \underline{1037} & \underline{16.8} & \underline{96.8} & 4.4 & 10/10 & .014 & $\geq$1020 & $\geq$17.0 & $\geq$175.7 & $\geq$4.5 & 6/6 & .219 \\
CAET~\citep{caet} & own & 1209 & 19.4 & 120.2 & 6.9 & 10/10 & .014 & $\geq$1064 & $\geq$17.6 & $\geq$184.8 & $\geq$5.1 & 6/6 & .219 \\
EB-TC$\varepsilon$~\citep{ebtc} & Gaussian & $\geq$1486 & $\geq$23.5 & $\geq$148.9 & $\geq$11.1 & 10/10 & .014 & $\geq$1242 & $\geq$20.3 & $\geq$207.5 & $\geq$7.8 & 6/6 & .219 \\
TTTS~\citep{russo2016} & box & 1129 & 18.5 & 116.9 & 6.1 & 10/10 & .014 & $\geq$1030 & $\geq$17.5 & $\geq$175.9 & $\geq$4.9 & 6/6 & .219 \\
VarDE~\citep{luong2026} & box & $\geq$1566 & $\geq$24.8 & $\geq$148.2 & $\geq$12.3 & 10/10 & .014 & $\geq$1080 & $\geq$17.7 & $\geq$187.7 & $\geq$5.2 & 6/6 & .219 \\
Almost Track.~\citep{komiyama2026} & box & 1374 & 22.0 & 122.2 & 9.5 & 10/10 & .014 & $\geq$1119 & $\geq$18.4 & $\geq$184.8 & $\geq$5.9 & 6/6 & .219 \\
Simple Track.~\citep{komiyama2026} & box & 1394 & 22.4 & 122.7 & 9.9 & 10/10 & .014 & $\geq$1114 & $\geq$18.3 & $\geq$184.8 & $\geq$5.8 & 6/6 & .219 \\
BoxThird~\citep{hwang2026} & box & 1411 & 22.9 & 133.7 & 10.4 & 10/10 & .014 & $\geq$1067 & $\geq$17.6 & $\geq$180.2 & $\geq$5.1 & 6/6 & .219 \\
Active eval.~\citep{activeeval} & box & 1404 & 22.3 & 126.3 & 9.8 & 10/10 & .014 & $\geq$1119 & $\geq$18.4 & $\geq$184.8 & $\geq$5.9 & 6/6 & .219 \\
\midrule
\multicolumn{14}{@{}l}{\emph{Target: strictly best policy}} \\
CTAS~\citep{cabai} & own & 1247 & 20.1 & 124.4 & 7.7 & 10/10 & .014 & $\geq$1124 & $\geq$18.6 & $\geq$189.3 & $\geq$6.1 & 6/6 & .219 \\
N-SCORE~\citep{nscore} & own & 1315 & 21.1 & 115.7 & 8.7 & 10/10 & .014 & $\geq$1015 & $\geq$16.9 & $\geq$165.2 & $\geq$4.4 & 6/6 & .219 \\
AnyRank~\citep{anyrank} & own & 1370 & 21.8 & 119.2 & 9.3 & 10/10 & .014 & $\geq$966 & $\geq$16.3 & $\geq$164.9 & $\geq$3.8 & 6/6 & .219 \\
\midrule
Uniform & box & 1457 & 23.2 & 130.7 & 10.7 & 10/10 & .014 & $\geq$1175 & $\geq$19.5 & $\geq$193.7 & $\geq$7.0 & 6/6 & .219 \\
\bottomrule
\end{tabular*}
\end{table*}

\textbf{Steering certifies looser tolerances earlier without increasing final
testing time.} Table~\ref{tab:tol} shows that
DRIVE with steering requires the least robot time at all five tolerances. At
$\varepsilon=0.30$, it saves 30\% compared with fixed-target DRIVE (11.3 versus 16.2
hours). At $\varepsilon=0.20$, it saves 27\%. Their final costs at
$\varepsilon=0.10$ are similar (55.1 versus 56.5 hours).

\textbf{DRIVE with steering also outperforms EB-TC$\varepsilon$ across all five
tolerances.} Table~\ref{tab:tol} shows savings of 18--24\% at
tolerances 0.20--0.30, 10\% at 0.15 and 4\% at 0.10. Against TTUCB it saves 8--10\% at all
tolerances. All methods use the same stopping rule, so the improvements come
from trial selection.

\subsection{Does DRIVE need the fewest trials on real robots?}
\label{sec:live}
\begin{figure}[H]
\centering
\includegraphics[width=\columnwidth]{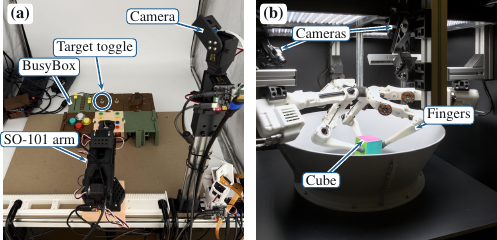}
\caption{\textbf{Live robot cells.} (a) SO-101 arm cell with a BusyBox. (b) TriFinger robot with the cube.}
\label{fig:robots}
\end{figure}

Replay uses previously recorded outcomes and cannot fully reproduce adaptive
physical testing. We therefore evaluate DRIVE on two robot platforms, where each trial is chosen from earlier outcomes. Figure~\ref{fig:robots}
shows the two robot cells.
\vspace{-16pt}%

\begin{figure*}[t]
\centering
\includegraphics[width=\textwidth]{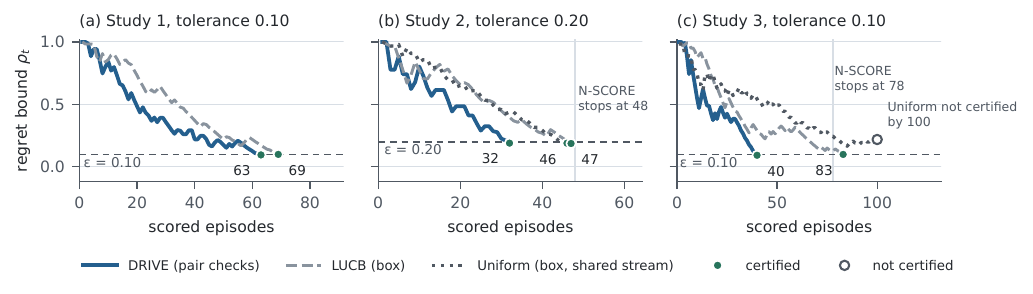}
\caption{\textbf{Live SO-101 studies.} Regret bound $\rho_t$ after each scored episode ($\delta=0.1$, one run per rule). Uniform and N-SCORE share an outcome stream. N-SCORE's stop is marked by a vertical line because it reports no regret bound.}
\label{fig:armlive}
\end{figure*}

\subsubsection{SO-101 arm cell}
\label{sec:live:so101}
Three policies attempt to flip a toggle switch upward. We conduct three live
studies. DRIVE and LUCB choose each next policy after the previous episode is
scored and run their own live episodes. Uniform and N-SCORE read
one shared stream that tests the policies in turn.

\textbf{DRIVE certifies first in all three live studies.} Figure~\ref{fig:armlive}
shows that DRIVE certifies a policy after 63 episodes in Study 1, compared with
69 for LUCB. In Study 2, at tolerance 0.20, DRIVE needs 32 episodes, while the
other methods need
46--48. In Study 3, DRIVE stops after 40 episodes, compared with 78 for N-SCORE
and 83 for LUCB. Uniform testing does not certify within 100 episodes.

\subsubsection{TriFinger robots}
\label{sec:live:trifinger}
We evaluate five pretrained policies~\citep{guertler2023} on two TriFinger
robots~\citep{rrc2021,trifinger} performing the push task of the Real Robot
Challenge 2022~\citep{rrc2022}. The robots run and reset autonomously, with
three cameras tracking the cube. Each rule adaptively requests live trials, and
all rules share the same outcomes for each policy, ensuring paired comparisons.

\textbf{DRIVE requires the fewest trials in all ten binary-success runs.}
Table~\ref{tab:tfbin}(a) shows that DRIVE uses 742 episodes and 12.5 robot-hours,
compared with 1,037 episodes and 16.8 robot-hours for the closest competitor, CO. It saves 33\% against LUCB and 46\% against
uniform testing. Each comparison has
Holm-adjusted sign-test $p=0.014$.

\textbf{DRIVE also performs best when policies receive graded scores instead of
binary success.} We score the fraction of time the cube remains at the goal.
Table~\ref{tab:tfbin}(b) shows that DRIVE certifies first in all six runs, using
735 episodes and 12.5 robot-hours. No competing method certifies in all six
runs. The Holm-adjusted sign test reaches $p=0.219$, the best possible for six runs and 14 rules.

\subsection{Does DRIVE generalize to VLA policies?}
\label{sec:vla}
VLA policies use visual observations and language instructions to control robot
actions. We evaluate DRIVE on eight LIBERO-10 and seven LIBERO-Goal
tasks~\citep{libero} using $\pi_0$, $\pi_0$-FAST and $\pi_{0.5}$~\citep{pi0,pi05,pi0fast}.

\begin{table}[t]
\centering
\caption{\textbf{Simulated robot-hours for VLA evaluation.} Replay totals across eight LIBERO-10 or seven LIBERO-Goal tasks, averaged over 100 replays ($\delta=0.1$). Box ablation uses per-policy intervals instead of pair checks. The on-request row averages five LIBERO-10 runs that simulate each trial only when requested.}
\label{tab:vla}
\footnotesize\setlength{\tabcolsep}{3pt}
\begin{tabular}{@{}lrrrrr@{}}
\toprule
Suite & $\varepsilon$ & Uniform & LUCB & Box ablation & DRIVE \\
\midrule
LIBERO-10   & 0.10 & 20.04 & 14.35 & 13.22 & \textbf{10.04} \\
            & 0.15 & 12.12 & 8.64  & 7.63  & \textbf{5.92} \\
            & 0.20 & 8.06  & 5.79  & 4.88  & \textbf{3.98} \\
\midrule
LIBERO-Goal & 0.10 & 18.29 & 13.65 & 11.79 & \textbf{9.33} \\
            & 0.15 & 9.41  & 6.89  & 5.72  & \textbf{4.82} \\
            & 0.20 & 5.71  & 4.16  & 3.31  & \textbf{2.95} \\
\midrule
LIBERO-10, on request & 0.10 & 19.69 & 16.13 & -- & \textbf{10.26} \\
\bottomrule
\end{tabular}
\end{table}

\textbf{DRIVE requires the least simulated robot time across both task suites
and all three tolerances.} Table~\ref{tab:vla} shows that at $\varepsilon=0.10$,
DRIVE uses 10.04 hours on LIBERO-10, compared with 14.35 for LUCB and 20.04 for
uniform testing. On LIBERO-Goal, it uses 9.33 hours, compared with 13.65 and
18.29, respectively. Across all six settings, DRIVE saves 29--32\% against LUCB
and 11--24\% against its per-policy interval ablation.

\textbf{The advantage persists when simulated trials are generated only when
requested.} The on-request row of Table~\ref{tab:vla} shows five sequential runs on
eight LIBERO-10 tasks at $\varepsilon=0.10$. DRIVE needs 10.26 robot-hours on average, against 16.13 for LUCB and 19.69 for uniform
testing. This is a 36\% saving against LUCB.

\subsection{Does the regret bound hold during testing?}
\label{sec:cov}
DRIVE reports its bound after every trial, and a team may stop at any trial. A valid bound must therefore hold after every trial. We check this under
adaptive testing, including configurations with nearly equal policy success
rates.

\begin{table}[t]
\centering
\caption{\textbf{Empirical validity of DRIVE's regret bound} ($\delta=0.1$). Counts are sequences. A violation is a true regret above the bound.}
\label{tab:cov}
\footnotesize\setlength{\tabcolsep}{3pt}
\begin{tabular*}{\columnwidth}{@{\extracolsep{\fill}}lrr@{}}
\toprule
Validation & Violations & Rate \\
\midrule
At any trial & 12 / 4,920 & 0.24\% \\
At $\varepsilon=0.10$ stopping & 2 / 4,082 & 0.05\% \\
\bottomrule
\end{tabular*}
\end{table}

We run 4,920 testing sequences of 4,000 trials each. Policy success rates
come from 12 ArmnetBench tasks and six synthetic configurations. DRIVE, uniform testing,
LUCB, Top-Two Thompson or CO chooses the trials, so the check also covers other
sampling rules. After every trial we compare the selected policy's true regret
with the reported bound.

\textbf{The regret bound rarely fails under repeated checks.}
Table~\ref{tab:cov} shows violations in 12 of 4,920 sequences when the bound is
checked after every trial. Only 2 of the 4,082 sequences that certify at
$\varepsilon=0.10$ stop with a violated bound. These rates are 0.24\% and
0.05\%. Theorem~\ref{thm:anytime} caps the first rate at 10\% at
$\delta=0.1$.

\section{Discussion}
\label{sec:disc}
Deploying a robot policy requires confidence in its reliability, but testing policies on physical robots is costly. We propose DRIVE to
guide testing and certify how much worse the selected policy could perform than
the best. We prove that its regret bound holds after every trial and
establish asymptotic testing-cost guarantees under stated conditions.
Experiments on recorded benchmarks, live robots and simulated VLA policies show that DRIVE cuts testing time.

\paragraph{Scope.} The regret bound assumes independent trials whose success rates stay fixed during testing. The appendix gives a variant of the bound for sessions whose success rates drift. Outcomes can be binary or graded scores in $[0,1]$. Our live studies compare three to five policies on one task each.

\paragraph{Appendix.}
The appendix gives all assumptions and proofs. It adds theory on
identification, testing cost, steering and session drift. It details the
datasets, protocols and related work. Further experiments report per-run results, a study on a third TriFinger robot,
more baselines and confidence sets, robustness checks and a test of world-model
video as evidence.

\paragraph{Reproducibility.} An implementation of DRIVE and the experimental evaluation scripts are available at \url{https://github.com/HamedKhosravi99/drive-code}.
\paragraph{Acknowledgments.} We thank Thomas Steinbrenner and Vincent Berenz from the Max Planck Institute for Intelligent Systems, who both help maintain the TriFinger cluster. We thank Praveen Selvaraj from Armnet for training policies. We also thank Praveen Selvaraj, Salvina Zahir and James Baghurst from Armnet for support with robot hardware and systems.
\label{sec:bodyend}

\FloatBarrier
{\small %
\bibliographystyle{plainnat}
\phantomsection\label{bib:start}
\setlength{\bibsep}{0pt plus 1pt}%

}

\onecolumn
\raggedbottom
\clearpage
\appendix
\begingroup
\setcounter{section}{0}
\renewcommand{\thesection}{\Alph{section}}

\theoremstyle{plain}
\newtheorem{proposition}[theorem]{Proposition}
\newtheorem{lemma}[theorem]{Lemma}
\newtheorem{corollary}[theorem]{Corollary}
\newtheorem{remark}[theorem]{Remark}
\newtheorem{mainthm}{Theorem}
\renewcommand{\theHmainthm}{main.\arabic{mainthm}}
\newcommand{\mainthmnumber}[1]{\renewcommand{\themainthm}{#1}}
\newcommand{\why}[1]{\text{[#1]}}
\allowdisplaybreaks[2]

\section*{Appendix}

This appendix restates the setup and notation and proves every result of the main text. It also
gives two further propositions and describes the procedures, data and related work. It then
reports further experiments and tests whether a world model can supply the evidence. The code
is available at \url{https://github.com/HamedKhosravi99/drive-code}.

\makeatletter
\let\S@acl\addcontentsline
\def\S@tocname{toc}
\renewcommand\addcontentsline[3]{\S@acl{#1}{#2}{#3}%
  \def\S@ext{#1}\ifx\S@ext\S@tocname\S@acl{stoc}{#2}{#3}\fi}
\renewcommand\@pnumwidth{2.2em}
\renewcommand*\l@section[2]{\addpenalty{\@secpenalty}\addvspace{0.1em}%
  \begingroup\setlength\@tempdima{1.5em}\parindent\z@\rightskip\@pnumwidth\parfillskip-\@pnumwidth
  \leavevmode\bfseries\advance\leftskip\@tempdima\hskip-\leftskip
  #1\nobreak\hfil\nobreak\hb@xt@\@pnumwidth{\hss#2}\par\endgroup}
\setcounter{tocdepth}{2}
\subsection*{Contents}
\begingroup
\def\numberline#1\hskip#2.~{\hb@xt@\@tempdima{#1.\hfil}}
\renewcommand*\l@subsection{\@dottedtocline{2}{1.5em}{2.8em}}
\@starttoc{stoc}
\endgroup
\makeatother

\setlength{\intextsep}{8pt plus 2pt minus 2pt}
\setlength{\floatsep}{8pt plus 2pt minus 2pt}
\setlength{\textfloatsep}{10pt plus 2pt minus 2pt}
\makeatletter
\newcommand\Sfloatbreak{\par}
\makeatother

\section{Setup, notation and assumptions}
\label{app:setup}

\paragraph{Notation.}
\begin{itemize}[leftmargin=6mm,itemsep=1pt,topsep=2pt]
\item Worlds $P\in\cM$, policies $\PiPol$ with $|\PiPol|=K\ge2$, identified with their indices $1,\dots,K$, and loss $J_P(\pi)$, lower
is better. The best loss is $J_P^\star=\min_\pi J_P(\pi)$ and the regret is $r_P(\pi)=J_P(\pi)-J_P^\star\ge0$.
\item Probes $q\in\cQ$ with cost $c_q>0$ (robot-seconds) and outcome law $P^q$.
The set $\cB$ contains the probes that were run, $\mathcal O_{\cB}$ their outcomes, and $\mathrm{Law}_P(\mathcal O_{\cB})$
is the distribution of those outcomes in world $P$.
\item Fiber $\cF_{\cB}(P^\star)=\{Q\in\cM\mid Q^q=(P^\star)^q\ \forall q\in\cB\}$ and
\emph{decision radius} $\rhoD(\cF)=\min_{\pi}\sup_{P\in\cF}r_P(\pi)$, the smallest
worst-case regret of one policy over the worlds in $\cF$.
\item A \emph{certificate} is a sequence of world sets $\cC_t$, such as the
plausible-world sets of the main text. With probability at least $1-\delta$ the
sets hold the true world at every trial at once. The certificate comes with a
\emph{radius} $\rho_t\ge\sup_{P\in\cC_t}r_P(\widehat\pi_t)$ for the chosen policy
$\widehat\pi_t$.
The radius is the regret bound of the main text. The certificate certifies
$\widehat\pi_t$ at tolerance $\varepsilon$ once $\rho_t\le\varepsilon$.
\item A \emph{decision rule} $g$ maps outcomes to one policy, and its worst-case realized regret is
\begin{equation}
\mathcal R_{\cF}(g)=\sup_{P\in\cF}\ \operatorname*{ess\,sup}_{o}\ r_P\big(g(o)\big)
\label{eq:risk}
\end{equation}
over realizations $o$ of the outcomes. The essential supremum ignores events of
probability zero.
\item In the Bernoulli instantiation $\theta\in[0,1]^K$, a probe runs one policy and
returns $\mathrm{Bernoulli}(\theta_\pi)$, $J_\theta(\pi)=-\theta_\pi$ and
$r_\theta(\pi)=\max_b\theta_b-\theta_\pi$. Here $s_\pi,n_\pi$ are successes and trials,
$\widehat\theta_\pi=s_\pi/n_\pi$, and $\kl(x,y)$ is the Bernoulli divergence.
\end{itemize}

\paragraph{Assumptions.}
\begin{itemize}[leftmargin=6mm,itemsep=1pt,topsep=2pt]
\item[(A1)] $\PiPol$ is finite.
\item[(A2)] Decision rules deploy one policy and are judged by \eqref{eq:risk}.
\item[(A3)] $\cQ$ is finite and nonempty, and $0<c_{\min}\le c_q\le c_{\max}<\infty$.
\item[(A4)] Repeated trials of a probe are independent draws from its law, and trials of
different probes are independent. Assumption~\ref{ass:trials} gives this when each probe runs one policy. For
every alternative $Q$ in a lower bound, $P^q\ll Q^q$ (every event of
$Q^q$-probability zero has $P^q$-probability zero) and
$D_{\mathrm{KL}}(P^q\Vert Q^q)<\infty$. Estimates are strongly consistent on
probes run infinitely often.
\item[(A5)] (Theorem~\ref{thm:opt} only.) The best policy $a^\star$ is unique. The minimum-cost design of the
certificate in use is unique at the true $\theta$, continuous near it, and
certifies the best policy $a^\star$. For pooled pairs, the allocation attaining
$\GammaA{a^\star}$ (Eq.~\eqref{eq:gamma}) is unique and continuous and
$\GammaA{a^\star}\ge\GammaA{a}$ for every $\varepsilon$-optimal $a$. For the box,
the minimizer $(a^\star,z^\star)$ of
$c_a/\kl(\theta_a,z)+\sum_{b\neq a}c_b/\kl(\theta_b,z+\varepsilon)$ over
$\varepsilon$-optimal $a$ and targets $z\ge0$ in $(\max_{b\neq a}\theta_b-\varepsilon,\min(\theta_a,1-\varepsilon)]$ for $a$'s lower end is unique, with $z^\star$ strictly inside
$(\max_{b\neq a^\star}\theta_b-\varepsilon,\theta_{a^\star})$.
\item[(A6)] (Theorem~\ref{thm:steer} only.) (A5) holds for pooled pairs at
every tolerance $r$ in a set $R\subseteq[\varepsilon,\bar\varepsilon]$, with
$\Gamma^\star_{r,a^\star}>\Gamma^\star_{r,a}$ for every other $r$-optimal $a$. Theorem~\ref{thm:tol} writes $r$ as $\varepsilon'$.
The design $n^\circ(r,\vartheta)$ of Eq.~\eqref{eq:mindesign} at rates
$\vartheta$, tolerance $r$ and threshold one is jointly continuous on
$[\varepsilon,\bar\varepsilon]\times U$ for a neighborhood $U$ of $\theta$. For (a), $R=[\varepsilon,\bar\varepsilon]$ and the design path
is \emph{monotone}, $n^\circ(r',\theta)\ge n^\circ(r,\theta)$ componentwise
whenever $\varepsilon\le r'\le r\le\bar\varepsilon$.
\end{itemize}
On ArmnetBench the uniqueness of the best policy in (A5) fails only on the cable-clip task.
Every recorded trial on it fails, so every policy's recorded rate is $0$. The asymptotic
statements exclude it. Alternatives at infinite
divergence ($\kl(p,0)=\infty$ for $p>0$) constrain no allocation that runs every
probe. They are left out of lower bounds, which only weakens them.

\section{Theorems and proofs}
\label{app:proofs}

\subsection{The identification boundary (Theorem~\ref{thm:1})}
\label{app:t1}

Suppose the outcome law of every probe in $\cB$ were known. The worlds $Q$ that
these probes can never separate from the real one form the
\emph{observational fiber}
$\cF_{\cB}(P^\star)=\{Q\in\cM\mid Q^q=(P^\star)^q\ \forall q\in\cB\}$. We call
the deployment decision \emph{$\varepsilon$-identifiable}, or \emph{resolved},
from $\cB$ if some rule that maps the outcomes observed on $\cB$ to a single
policy has regret at most $\varepsilon$ in every world of the fiber. The rule
must deploy one policy, not a randomized mixture of policies, and the bound
must hold on every realization of the evidence, not merely on average over
repeated runs of the evaluation.
\begin{theorem}[Decision-identification boundary]
\label{thm:1}
Suppose the menu $\PiPol$ is finite and decision rules deploy a single policy.
Then the deployment decision is $\varepsilon$-identifiable from $\cB$ if and
only if $\rhoD(\cF_{\cB}(P^\star))\le\varepsilon$. Moreover,
$\rhoD(\cF_{\cB}(P^\star))$ is the smallest worst-case realized regret any
rule guarantees.
\end{theorem}
Every world in the fiber induces the same law on the outcomes observed on
$\cB$, so a rule's output has the same distribution in each. Identifying the
decision is weaker than identifying the world, as $P^\star$ may stay ambiguous
while the radius is $0$.

\Needspace{3\baselineskip}
\begin{lemma}[Common $\varepsilon$-optimal policy and monotonicity]
\label{lem:common}
Let $\cF\subseteq\cF'\subseteq\cM$ be nonempty and $\varepsilon\ge0$.
(i) $\rhoD(\cF)\le\varepsilon$ if and only if some $\pi$ has
$r_P(\pi)\le\varepsilon$ for all $P\in\cF$. (ii) $\rhoD(\cF)\le\rhoD(\cF')$.
\end{lemma}

\begin{proof}
Let $\pi^\dagger\in\argmin_\pi\sup_{P\in\cF}r_P(\pi)$, which exists by (A1).
\begin{align*}
\text{(i, $\Rightarrow$)}\quad \sup_{P\in\cF}r_P(\pi^\dagger)&=\rhoD(\cF)\le\varepsilon
&&\why{definition of $\pi^\dagger$}\\
\text{(i, $\Leftarrow$)}\quad \rhoD(\cF)&\le\sup_{P\in\cF}r_P(\pi)\le\varepsilon
&&\why{$\rhoD$ is a minimum over $\pi$}\\
\text{(ii)}\quad \sup_{P\in\cF}r_P(\pi)&\le\sup_{P\in\cF'}r_P(\pi)\ \ \forall\pi
\ \Rightarrow\ \rhoD(\cF)\le\rhoD(\cF')
&&\why{$\cF\subseteq\cF'$, take $\min\nolimits_\pi$}
\end{align*}
\end{proof}

\begin{proof}[Proof of Theorem~\ref{thm:1}]
Let $\cF=\cF_{\cB}(P^\star)$ and let $g$ be a rule measurable in $\mathcal O_{\cB}$.
\begin{align*}
\mathrm{Law}_Q(\mathcal O_{\cB})&=\mathrm{Law}_{P^\star}(\mathcal O_{\cB})\quad\forall Q\in\cF
&&\why{$Q^q=(P^\star)^q$ for every $q\in\cB$, (A4)}\\
\exists\pi_g\ \text{with}\ p_g=\Pr_Q\big(g(\mathcal O_{\cB})=\pi_g\big)&>0\quad\forall Q\in\cF
&&\why{$\PiPol$ finite, the law does not depend on $Q$}\\
\operatorname*{ess\,sup}_o r_Q(g(o))&\ge r_Q(\pi_g)\quad\forall Q\in\cF
&&\why{$g=\pi_g$ on an event of probability $p_g>0$}\\
\mathcal R_{\cF}(g)&\ge\sup_{Q\in\cF}r_Q(\pi_g)\ge\min_\pi\sup_{Q\in\cF}r_Q(\pi)=\rhoD(\cF)
&&\why{\eqref{eq:risk}, take $\sup\nolimits_Q$}\\
\mathcal R_{\cF}(g^\dagger)&=\sup_{Q\in\cF}r_Q(\pi^\dagger)=\rhoD(\cF)
&&\why{$g^\dagger\equiv\pi^\dagger$, the minimizer}\\
\inf_g\mathcal R_{\cF}(g)&=\rhoD(\cF)
&&\why{the two lines above}
\end{align*}
Hence a rule with $\mathcal R_{\cF}(g)\le\varepsilon$ exists if and only if
$\rhoD(\cF)\le\varepsilon$, which by Lemma~\ref{lem:common}(i) holds if and only if
one policy is $\varepsilon$-optimal in every world of $\cF$.
\end{proof}

\subsection{The cost lower bound of Section~\ref{sec:guarantees}}
\label{app:lower}

An algorithm is \emph{$\delta$-correct} if for every $P$ it stops
almost surely and outputs an $\varepsilon$-optimal policy with probability at
least $1-\delta$, the main text's notion with almost-sure stopping added. Let $\PiPol^{\varepsilon}(P)$ be the $\varepsilon$-optimal
policies, $m(P)=|\PiPol^{\varepsilon}(P)|$,
$\operatorname{Alt}^{a}_{\varepsilon}=\{Q\mid a\notin\PiPol^{\varepsilon}(Q)\}$,
$N_q$ the trials of $q$ before stopping, $C(\tau)=\sum_qc_qN_q$,
$\Delta(\cQ)$ the cost-share simplex, and
\[
\GammaA{a}(P)=\sup_{w\in\Delta(\cQ)}\ \inf_{Q\in\operatorname{Alt}^{a}_{\varepsilon}}\ \sum_q\frac{w_q}{c_q}D_{\mathrm{KL}}(P^q\Vert Q^q),
\qquad
\GammaStar(P)=\max_{a\in\PiPol^{\varepsilon}(P)}\GammaA{a}(P),
\]
the best rate over the $\varepsilon$-optimal policies. Rates lie in $[0,\infty]$,
and dividing by a rate uses $c/0=+\infty$ for $c>0$, $0/0=0$ and $c/\infty=0$.

\Needspace{5\baselineskip}
\begin{proposition}[Cost lower bound]
\label{prop:lb}
Assume (A3)--(A4), a $\delta$-correct algorithm with
$\delta<\nicefrac12$, and $p_a=\Pr_P(\text{output}=a)$, the probability that it returns $a$
in $P$.
(i) If $p_a\ge\delta$, then $\mathbb E_P[C(\tau)]\ge\kl(p_a,\delta)/\GammaA{a}(P)$. If
$p_a\ge1-\delta$, then $\mathbb E_P[C(\tau)]\ge\kl(1-\delta,\delta)/\GammaA{a}(P)$.
(ii) If $\delta\le1/(m(P)+1)$,
$\mathbb E_P[C(\tau)]\ge\kl\big((1-\delta)/m(P),\delta\big)/\GammaStar(P)$.
\end{proposition}

\begin{proof}\predisplaypenalty=0\allowdisplaybreaks[4]
(i) The bound is trivial if $\mathbb E_P[C(\tau)]=\infty$, or if
$\operatorname{Alt}^{a}_{\varepsilon}=\emptyset$ and so $\GammaA{a}(P)=\infty$.
Fix $Q\in\operatorname{Alt}^{a}_{\varepsilon}$ and let $D_q=D_{\mathrm{KL}}(P^q\Vert Q^q)$.
If $\mathbb E_P[C(\tau)]=0$ then every $\mathbb E_P[N_q]=0$ as $c_q>0$. The first three
lines below then give $\kl(p_a,\delta)=0$, and the bound holds. Otherwise let
$w_q=c_q\,\mathbb E_P[N_q]/\mathbb E_P[C(\tau)]\in\Delta(\cQ)$.
\begin{align*}
\Pr_Q(\text{output}=a)&\le\delta\le p_a
&&\why{$a$ not $\varepsilon$-optimal in $Q$}\\
\textstyle\sum_q\mathbb E_P[N_q]\,D_q&\ge\kl\big(p_a,\Pr_Q(\text{output}=a)\big)
&&\why{change of measure \citep{kcg2016}}\\
&\ge\kl(p_a,\delta)
&&\why{$\kl(x,\cdot)\downarrow$ on $[0,x]$}\\
\mathbb E_P[C(\tau)]\textstyle\sum_q\frac{w_q}{c_q}D_q&\ge\kl(p_a,\delta)
&&\why{$\mathbb E_P[N_q]=\mathbb E_P[C(\tau)]w_q/c_q$}\\
\mathbb E_P[C(\tau)]\,\inf_{Q\in\operatorname{Alt}^a_\varepsilon}\textstyle\sum_q\frac{w_q}{c_q}D_q&\ge\kl(p_a,\delta)
&&\why{every $Q$}\\
\mathbb E_P[C(\tau)]\,\GammaA{a}(P)&\ge\kl(p_a,\delta)
&&\why{$\GammaA{a}=\sup\nolimits_w$}
\end{align*}
For $p_a\ge1-\delta$, $\kl(p_a,\delta)\ge\kl(1-\delta,\delta)$ because
$\kl(\cdot,\delta)$ is non-decreasing on $[\delta,1]$. The change of measure needs only
$P^q\ll Q^q$, since it follows from the divergence decomposition and data processing.
(ii)
\begin{align*}
\textstyle\sum_{a\in\PiPol^\varepsilon(P)}p_a&\ge1-\delta
&&\why{correctness}\\
p_{a^\dagger}&\ge(1-\delta)/m(P)\ge\delta\ \ \text{for some }a^\dagger
&&\why{pigeonhole, $\delta\le1/(m+1)$}\\
\mathbb E_P[C(\tau)]&\ge\kl\big((1-\delta)/m,\delta\big)/\GammaA{a^\dagger}
&&\why{(i), $\kl(\cdot,\delta)\uparrow$ on $[\delta,1]$}\\
&\ge\kl\big((1-\delta)/m,\delta\big)/\GammaStar
&&\why{$\GammaA{a^\dagger}\le\GammaStar$ as $a^\dagger\in\PiPol^\varepsilon(P)$}
\end{align*}
\end{proof}

Since $\kl(x,\delta)=x\log(1/\delta)+O(1)$ uniformly in $x\in[0,1]$, certifying
a fixed policy costs at least $(1-o(1))\log(1/\delta)/\GammaA{a}$, and any correct
algorithm at least $(1/m-o(1))\log(1/\delta)/\GammaStar$. For unit costs
\citet[Thm.~1]{dk2019} remove the factor $1/m$. Our optimality statements
concern certifying a fixed policy, or $m=1$.

\subsection{Certificates from confidence sequences (Theorem~\ref{thm:anytime})}
\label{app:cert}

\Needspace{5\baselineskip}
\mainthmnumber{\ref*{thm:anytime}}\begin{mainthm}[Anytime deployment guarantee]
\label{prop:ville}
Let $\cC_t\subseteq\cM$ be computed from the outcomes up to trial $t$, with
$\Pr(P^\star\in\cC_t\ \forall t)\ge1-\delta$, let $\widehat\pi_t$ be any policy chosen
from the same outcomes, and let $\rho_t\ge\sup_{P\in\cC_t}r_P(\widehat\pi_t)$. Then
$\Pr\big(r_{P^\star}(\widehat\pi_t)\le\rho_t\ \forall t\big)\ge1-\delta$. With probability at least $1-\delta$, the policy returned
at $\tau=\inf\{t\mid\rho_t\le\varepsilon\}$ is also $\varepsilon$-optimal whenever
$\tau<\infty$. If $\widehat\pi_t$ attains $\rhoD(\cC_t)$, then $\rho_t$ can be $\rhoD(\cC_t)$.
\end{mainthm}

\begin{proof}
Let $E=\{P^\star\in\cC_t\ \forall t\}$, so $\Pr(E)\ge1-\delta$. On $E$, for every $t$,
\begin{align*}
r_{P^\star}(\widehat\pi_t)&\le\sup_{P\in\cC_t}r_P(\widehat\pi_t)
&&\why{$P^\star\in\cC_t$}\\
&\le\rho_t
&&\why{choice of $\rho_t$}\\
r_{P^\star}(\widehat\pi_\tau)&\le\rho_\tau\le\varepsilon\ \ \text{if }\tau<\infty
&&\why{the bound holds at every $t$, so at $\tau$}
\end{align*}
\end{proof}
Nothing is assumed about how probes are chosen.

\subsection{The confidence sets and the $K-1$ union (Theorem~\ref{thm:kminus1})}
\label{app:sets}

\begin{theorem}[$K-1$ pairs suffice]
\label{thm:kminus1}
Let $a^\star$ be a best policy of $P^\star$. Suppose that, for each
$j\neq a^\star$, the success probabilities $(\theta_{a^\star},\theta_j)$ of
$P^\star$ satisfy Eq.~\eqref{eq:pairset} at every trial with probability at least
$1-\delta/(K-1)$. Then $\Pr_{P^\star}(P^\star\in\cC_t\ \forall t)\ge1-\delta$
and DRIVE's $\rho_t\ge\sup_{P\in\cC_t}r_P(\widehat\pi_t)$, so
Theorem~\ref{thm:anytime} applies.
\end{theorem}
A union bound over the $K-1$ pairs that contain the world's best policy replaces
the union over all $\binom K2$ pairs. The world fixes its best policy before any
trial, so these pairs do not depend on the data. It lowers
every pair threshold by $\log(K/2)$ ($1.25$ when $K=7$), as in the
Garivier--Kaufmann stopping threshold \citep{gk2016}.

\paragraph{Outcome model.} The policies' outcome sequences are independent of each
other. Each is an i.i.d.\ $\mathrm{Bernoulli}(\theta_\pi)$ sequence fixed in advance, and the $k$-th trial of
$\pi$ reveals its $k$-th outcome. Choosing which policy to run from past
outcomes does not change the joint law of the outcome sequences.

\Needspace{5\baselineskip}
\begin{lemma}[Jeffreys-mixture interval]
\label{lem:mixture}
For $s$ successes in $n$ trials, with $\widehat\theta=s/n$, let
$\mathfrak h(s,n)=\log\frac{B(\frac12,\frac12)}{B(s+\frac12,\,n-s+\frac12)}+s\log\widehat\theta+(n-s)\log(1-\widehat\theta)$,
the penalty the Jeffreys mixture adds to the threshold ($B$ the beta function and $0\log0=0$). For a
policy with success probability $\theta$, any error level $\alpha\in(0,1)$ and any
sampling rule, with $s_n$ successes and rate $\widehat\theta_n=s_n/n$ after $n$ trials,
$\Pr\big(n\,\kl(\widehat\theta_n,\theta)>\log\frac1\alpha+\mathfrak h(s_n,n)\text{ for some }n\big)\le\alpha$,
and $0\le \mathfrak h(s,n)\le\tfrac12\log n+\log2$.
\end{lemma}

\begin{proof}\predisplaypenalty=0
If $\theta\in\{0,1\}$, every outcome equals $\theta$ almost surely. Then
$n\,\kl(\widehat\theta_n,\theta)=0$ and the event never occurs, since its right side is
positive. Let $\theta\in(0,1)$.
Let $x_\ell$, $\ell=1,2,\dots$, be the policy's outcomes in order and $\pi_J$ the
$\mathrm{Beta}(\nicefrac12,\nicefrac12)$ density.
\begin{align*}
M_n&=\int_0^1\prod_{\ell\le n}\frac{p^{x_\ell}(1-p)^{1-x_\ell}}{\theta^{x_\ell}(1-\theta)^{1-x_\ell}}\,\pi_J(p)\,\mathrm dp
&&\why{definition}\\
\mathbb E_\theta[M_n\mid x_1,\dots,x_{n-1}]&=M_{n-1},\quad M_0=1
&&\why{each factor has mean $1$ under $\theta$, Fubini}\\
\Pr_\theta(M_n\ge1/\alpha\text{ for some }n)&\le\alpha
&&\why{Ville's inequality}\\
M_n&=\frac{B(s_n+\frac12,\,n-s_n+\frac12)}{B(\frac12,\frac12)\,\theta^{s_n}(1-\theta)^{n-s_n}}
&&\why{Beta integral}\\
n\,\kl(\widehat\theta_n,\theta)&=s_n\log\tfrac{\widehat\theta_n}{\theta}+(n-s_n)\log\tfrac{1-\widehat\theta_n}{1-\theta}
&&\why{definition of $\kl$}\\
\log M_n&=n\,\kl(\widehat\theta_n,\theta)-\mathfrak h(s_n,n)
&&\why{the two lines above}\\
\big\{n\,\kl(\widehat\theta_n,\theta)>\log\tfrac1\alpha+\mathfrak h(s_n,n)\big\}&\subseteq\{M_n>1/\alpha\}
&&\why{rearrange}
\end{align*}
$\mathfrak h(s,n)=\log\big(\widehat\theta^{s}(1-\widehat\theta)^{n-s}\big/P_{\mathrm{KT}}(x_1,\dots,x_n)\big)$ with
$P_{\mathrm{KT}}$ the Krichevsky--Trofimov (Jeffreys-mixture) probability \citep{kt1981}, so $\mathfrak h\ge0$ (a mixture is at most
the maximum likelihood) and $\mathfrak h\le\tfrac12\log n+\log2$ \citep[Lemma~11]{gk2016}.
\end{proof}
Numerically $\mathfrak h(s,n)-\tfrac12\log n$ is about $0.23$ for central $s$, and larger
near $s\in\{0,n\}$, up to $\log2$. Over $10{,}000$
simulated sequences of $500$ trials at each of six rates in $[0.02,0.90]$, the
interval at $\alpha=\delta/K=0.0143$ ($K=7$, $\delta=0.1$) excluded the true rate at some trial in $0.5$--$0.9\%$ of sequences.

\paragraph{The box.} With levels $\alpha_a$ fixed before the task's outcomes,
$\sum_a\alpha_a\le\delta$, let $[L_a,U_a]=\{x\mid n_a\kl(\widehat\theta_a,x)\le\beta_a\}$,
\begin{equation}
\beta_a=\log\frac1{\alpha_a}+\mathfrak h(s_a,n_a),\qquad\text{and at uniform levels }\alpha_a=\frac\delta K,\ \
\beta(s,n,\delta)=\log\frac{K}{\delta}+\mathfrak h(s,n).
\label{eq:betamix}
\end{equation}

\Needspace{5\baselineskip}
\begin{lemma}[Box coverage and radius]
\label{lem:box}
$\Pr(\theta_a\notin[L_a,U_a]\text{ for some }t,a)\le\delta$, and the box
$\cC^{\Box}_t=\prod_a[L_a,U_a]$ has
\begin{equation}
\rhoD(\cC^{\Box}_t)=\min_{a}\ \max\Big(0,\ \max_{b\neq a}U_b-L_a\Big).
\label{eq:boxrho}
\end{equation}
\end{lemma}

\begin{proof}
\begin{align*}
\Pr(\theta_a\notin[L_a,U_a]\text{ for some }t,a)&\le\textstyle\sum_a\Pr(\theta_a\notin[L_a,U_a]\text{ for some }t)
&&\why{union bound}\\
&\le\textstyle\sum_a\alpha_a\le\delta
&&\why{Lemma~\ref{lem:mixture}}\\
\sup_{\theta'\in\cC^{\Box}_t}r_{\theta'}(a)&=\sup_{\theta'\in\cC^{\Box}_t}\max\big(0,\max_{b\neq a}\theta'_b-\theta'_a\big)
&&\why{definition of regret}\\
&=\max\big(0,\max_{b\neq a}U_b-L_a\big)
&&\why{independent coordinates, $\theta'_a=L_a$ and $\theta'_b=U_b$}
\end{align*}
Minimizing over $a$ gives \eqref{eq:boxrho}.
\end{proof}
At $K=7$, $\delta=0.1$, $n=30$ and $0<s<30$, $\beta\approx6.2$, against $\log(K/\delta)=4.25$
and $17.1$ for a closed-form approximation of the threshold of \citet{kk2021},
which exceeds their proven single-arm bound of $15.0$. The \emph{designed
error budget} sets each $\alpha_b$, a share of $\delta$ for policy $b$, before any trial of the
task, from a surrogate fitted on the other tasks, so Lemma~\ref{lem:box}
applies unchanged.

\paragraph{Pooled pairs.} For $a\neq b$ and threshold $\beta$ let
$S_{ab}(\beta)=\{(x_a,x_b)\mid n_a\kl(\widehat\theta_a,x_a)+n_b\kl(\widehat\theta_b,x_b)\le\beta\}$,
the pairs of rates that the two policies' data jointly allow at threshold $\beta$.
Let $L_a(\beta')=\min\{x\mid n_a\kl(\widehat\theta_a,x)\le\beta'\}$ and
$U_b(\beta')=\max\{x\mid n_b\kl(\widehat\theta_b,x)\le\beta'\}$ be the ends of $a$'s and $b$'s
intervals at threshold $\beta'$, and let
$\beta_{ab}=\log\frac{K-1}{\delta}+\mathfrak h(s_a,n_a)+\mathfrak h(s_b,n_b)$. The set $S_{ab}$ is the
likelihood-ratio confidence region of the pair, the inversion of the pairwise
statistic on which $\varepsilon$-best-arm rules stop \citep{gk2021}. These sets hold the
plausible pairs of the main text, and each test $(x_a,x_b)\in S_{ab}(\beta_{ab})$ is one of the main text's pair checks.

\Needspace{5\baselineskip}
\begin{lemma}[Pair coverage]
\label{lem:pair}
For any pair and $\alpha\in(0,1)$,
$\Pr\big((\theta_a,\theta_b)\notin S_{ab}(\log\tfrac1\alpha+\mathfrak h(s_a,n_a)+\mathfrak h(s_b,n_b))\text{ for some }t\big)\le\alpha$.
\end{lemma}

\begin{proof}
If $\theta_a\in\{0,1\}$, then $n_a\kl(\widehat\theta_a,\theta_a)=0$ almost surely and
$\mathfrak h(s_a,n_a)\ge0$. Leaving $S_{ab}$ then implies $b$'s event of
Lemma~\ref{lem:mixture} at level $\alpha$, and likewise with $a$ and $b$ swapped.
Let $\theta_a,\theta_b\in(0,1)$, let $M^a,M^b$ be the martingales of Lemma~\ref{lem:mixture} and $\mathcal G_t$
the outcomes through trial $t$.
\begin{align*}
Z_t&=M^a_{n_a(t)}\,M^b_{n_b(t)}
&&\why{definition}\\
\mathbb E[Z_t\mid\mathcal G_{t-1}]&=Z_{t-1},\quad Z_0=1
&&\why{one factor changes per trial, by a mean-one step}\\
\Pr(Z_t\ge1/\alpha\text{ for some }t)&\le\alpha
&&\why{Ville's inequality}\\
\log Z_t&=n_a\kl(\widehat\theta_a,\theta_a)+n_b\kl(\widehat\theta_b,\theta_b)-\mathfrak h_a-\mathfrak h_b
&&\why{Lemma~\ref{lem:mixture}, $\mathfrak h_\pi=\mathfrak h(s_\pi,n_\pi)$}
\end{align*}
Leaving $S_{ab}$ at the stated threshold implies $Z_t>1/\alpha$.
\end{proof}

\Needspace{5\baselineskip}
\begin{lemma}[Graded outcomes]
\label{lem:graded}
Let each policy's outcomes be i.i.d.\ scores in $[0,1]$ with mean $\theta_\pi$,
fixed in advance as in the outcome model. Let $s_n$ be the sum of the first $n$
scores and $\widehat\theta_n=s_n/n$. Then the coverage statement of
Lemma~\ref{lem:mixture} and Lemmas~\ref{lem:box} and~\ref{lem:pair} hold
unchanged. Hence Theorems~\ref{thm:kminus1} and~\ref{thm:anytime} apply to
graded scores.
\end{lemma}

\begin{proof}
If $\theta\in\{0,1\}$, a score in $[0,1]$ with mean $\theta$ equals $\theta$
almost surely. The scores are then $\mathrm{Bernoulli}(\theta)$, and
Lemma~\ref{lem:mixture} applies as stated. Let $\theta\in(0,1)$ and
$p\in(0,1)$, and let $X$ be one score.
\begin{align*}
g_p(x)&=\Big(\frac p\theta\Big)^{x}\Big(\frac{1-p}{1-\theta}\Big)^{1-x}
&&\why{the factor of Lemma~\ref{lem:mixture} at $x\in[0,1]$}\\
&=\frac{1-p}{1-\theta}\,e^{\lambda_px},\quad
\lambda_p=\log\frac{p(1-\theta)}{\theta(1-p)}
&&\why{rewrite}\\
g_p(x)&\le(1-x)\,g_p(0)+x\,g_p(1)
&&\why{$e^{\lambda_px}$ is convex in $x$ and $x\in[0,1]$}\\
\mathbb E_\theta[g_p(X)]&\le(1-\theta)\,g_p(0)+\theta\,g_p(1)
&&\why{take expectations with $\mathbb E_\theta X=\theta$}\\
&=(1-\theta)\,\frac{1-p}{1-\theta}+\theta\,\frac p\theta=1
&&\why{evaluate}\\
\mathbb E_\theta[M_n\mid x_1,\dots,x_{n-1}]&\le M_{n-1},\quad M_0=1
&&\why{each factor has mean at most $1$, Fubini}\\
\Pr_\theta(M_n\ge1/\alpha\text{ for some }n)&\le\alpha
&&\why{Ville's inequality for nonnegative supermartingales}\\
\prod_{\ell\le n}g_p(x_\ell)&=\frac{p^{s_n}(1-p)^{n-s_n}}{\theta^{s_n}(1-\theta)^{n-s_n}}
&&\why{$s_n=\textstyle\sum_{\ell\le n}x_\ell$}\\
\log M_n&=n\,\kl(\widehat\theta_n,\theta)-\mathfrak h(s_n,n)
&&\why{Beta integral and definition of $\kl$, for real $s_n\in[0,n]$}
\end{align*}
The last three lines give the coverage of Lemma~\ref{lem:mixture} as before.
In Lemma~\ref{lem:pair} the product $Z_t$ is now a nonnegative supermartingale.
One factor changes per trial, by a step of conditional mean at most one. The
policy run at trial $t$ depends only on outcomes already seen. Under the
outcome model its next score is independent of them. Ville's inequality again
gives the bound. Lemma~\ref{lem:box} follows from Lemma~\ref{lem:mixture} by the
same union bound.
\end{proof}
The sets keep their Bernoulli form. They are therefore conservative when scores
vary less than outcomes in $\{0,1\}$ with the same mean. The convexity step is
the one KL-UCB uses for bounded rewards \citep{klucb}. Theorem~\ref{thm:opt}
and the closed form of the rate use Bernoulli outcomes and are not extended.

\Needspace{5\baselineskip}
\begin{lemma}[Largest gap in a pair set]
\label{lem:gap}
Let $S=S_{ab}(\beta)$ and $\phi(\lambda)=U_b((1-\lambda)\beta)-L_a(\lambda\beta)$,
$\lambda\in[0,1]$, the largest gap $x_b-x_a$ when a share $\lambda$ of the threshold goes to $a$. (i) $\sup_{S}(x_b-x_a)=\max_{\lambda}\phi(\lambda)$.
(ii) $\phi$ is concave.
\end{lemma}

\begin{proof}
(i) Take $(x_a,x_b)\in S$ and $\lambda=n_a\kl(\widehat\theta_a,x_a)/\beta\in[0,1]$.
\begin{align*}
n_a\kl(\widehat\theta_a,x_a)&=\lambda\beta\ \Rightarrow\ x_a\ge L_a(\lambda\beta)
&&\why{definition of $L_a$}\\
n_b\kl(\widehat\theta_b,x_b)&\le(1-\lambda)\beta\ \Rightarrow\ x_b\le U_b((1-\lambda)\beta)
&&\why{$(x_a,x_b)\in S$, definition of $U_b$}\\
x_b-x_a&\le\phi(\lambda)\le\max_\lambda\phi
&&\why{subtract}\\
\big(L_a(\lambda\beta),U_b((1-\lambda)\beta)\big)&\in S\quad\forall\lambda
&&\why{the two divergences are $\le\lambda\beta$ and $\le(1-\lambda)\beta$}
\end{align*}
The last line gives $\sup_S(x_b-x_a)\ge\max_\lambda\phi$.

(ii) $k_b(x)=n_b\kl(\widehat\theta_b,x)$ is convex and increasing on
$[\widehat\theta_b,1]$, so $U_b=k_b^{-1}$ (capped at $1$) is concave.
Likewise $k_a(x)=n_a\kl(\widehat\theta_a,x)$ is convex and decreasing on
$[0,\widehat\theta_a]$, so $L_a=k_a^{-1}$ (floored at $0$) is convex. Hence
$\lambda\mapsto U_b((1-\lambda)\beta)$ is concave, $\lambda\mapsto L_a(\lambda\beta)$
is convex, and $\phi$ is concave.
\end{proof}

\paragraph{The radius DRIVE reports.} With the shortlist $A_t=\{$empirical leader,
policy with the smallest worst-case regret over the box$\}$ of candidates DRIVE checks,
\begin{equation}
\bar\rho_t\;=\;\min_{a\in A_t}\ \max\Big(0,\ \max_{b\neq a}\ \max_{\lambda\in[0,1]}
\Big[U_b\big((1-\lambda)\beta_{ab}\big)-L_a\big(\lambda\beta_{ab}\big)\Big]\Big),
\label{eq:pairrho}
\end{equation}
and DRIVE deploys the minimizing candidate $\widehat\pi_t$. The inner maximum of the
concave $\phi$ (Lemma~\ref{lem:gap}) is bracketed by golden-section search, which
keeps a maximizer in its final bracket $[l,u]$. Let $m$ be the best interior point and
$s_L=\frac{\phi(m)-\phi(l)}{m-l}$, $s_R=\frac{\phi(u)-\phi(m)}{u-m}$ the chord slopes.
DRIVE reports $\phi(m)+\max\big(s_L^+(u-m),\,s_R^-(m-l)\big)$, with the positive and negative parts $x^+=\max(x,0)$ and $x^-=\max(-x,0)$.
\begin{align*}
s_L&\ge\phi'_-(m)\ge\phi'_+(m)\ge s_R
\\
\shortintertext{\hfill\why{$\phi$ concave, so chords bound the one-sided slopes}}
\text{for }\lambda\in[m,u],\quad\phi(\lambda)&\le\phi(m)+\phi'_+(m)(\lambda-m)\le\phi(m)+s_L^+(u-m)
&&\why{supporting line at $m$, first line}\\
\text{for }\lambda\in[l,m],\quad\phi(\lambda)&\le\phi(m)-\phi'_-(m)(m-\lambda)\le\phi(m)+s_R^-(m-l)
&&\why{supporting line at $m$, first line}
\end{align*}
The report therefore bounds $\max_\lambda\phi$ from above. The theorems hold for the exact
radius $\bar\rho_t$. The implementation rounds every threshold up to the next $10^{-4}$ nat, which
only enlarges the set. It solves the KL inversions to $10^{-13}$, and the chord bound covers the
search. The main text's $\rho_t\ge\bar\rho_t$ therefore holds up to a solver error of at most
about $10^{-12}$. Over every policy and with all pair constraints
jointly, the radius is smaller than DRIVE's reported radius by under $10^{-4}$ on the recorded trials of all 12 ArmnetBench tasks.
At DRIVE's stopping times it is smaller by at most $0.012$ (more than $10^{-4}$ in $20$ of
$480$ runs). This gap comes from the shortlist of candidates and the one-pair-at-a-time checks, not from
numerical error.

DRIVE's set is
\[
\cC_t=\big\{\theta\ \big|\ \exists\,a\in\argmax\nolimits_i\theta_i\ \text{with}\ (\theta_a,\theta_j)\in S_{aj}(\beta_{aj})\ \ \forall j\neq a\big\}.
\]

\begin{proof}[Proof of Theorem~\ref{thm:kminus1}]
Let $\theta^\star$ be the success probabilities of $P^\star$, and fix a best policy $a^\star$ of $P^\star$, which does not depend on the data.
\begin{align*}
E&=\textstyle\bigcap_{j\neq a^\star}\big\{(\theta^\star_{a^\star},\theta^\star_j)\in S_{a^\star j}(\beta_{a^\star j})\ \forall t\big\}
&&\why{definition}\\
\Pr(E^c)&\le\textstyle\sum_{j\neq a^\star}\frac{\delta}{K-1}=\delta
&&\why{hypothesis, supplied by Lemma~\ref{lem:pair} at $\alpha=\delta/(K-1)$, union}\\
E&\subseteq\{\theta^\star\in\cC_t\ \forall t\}
&&\why{$a^\star$ is a best policy of $\theta^\star$}
\end{align*}
Now take $\theta\in\cC_t$ with best policy $b$ meeting its constraints, and the
deployed $\widehat\pi_t=a$.
\begin{align*}
\text{if }a=b,\quad r_\theta(a)&=0\le\bar\rho_t\\
\text{if }a\neq b,\quad r_\theta(a)&=\theta_b-\theta_a\le\sup_{S_{ab}}(x_b-x_a)
&&\why{$(\theta_a,\theta_b)\in S_{ab}$, as $\beta_{ba}=\beta_{ab}$ and the constraint is symmetric}\\
&=\max_\lambda\big[U_b((1-\lambda)\beta_{ab})-L_a(\lambda\beta_{ab})\big]
&&\why{Lemma~\ref{lem:gap}(i)}\\
&\le\bar\rho_t
&&\why{$a$'s term in \eqref{eq:pairrho}, $a$ attains the minimum}\\
\sup_{\theta\in\cC_t}r_\theta(\widehat\pi_t)&\le\bar\rho_t\le\rho_t
&&\why{every $\theta\in\cC_t$, DRIVE reports $\rho_t\ge\bar\rho_t$}
\end{align*}
Theorem~\ref{prop:ville} applied to the bound $\bar\rho_t$ gives
$\Pr\big(r_{P^\star}(\widehat\pi_t)\le\bar\rho_t\le\rho_t\ \forall t\big)\ge1-\delta$.
\end{proof}
Covering the intersection $\bigcap_{a<b}S_{ab}(\beta_{ab})$ instead would need the
$\binom K2$-pair threshold, $\log(K/2)$ larger. In $2{,}000$
synthetic near-tie runs ($K=7$, best rate drawn uniformly from $[0.3,0.8]$, two
rivals $0.05$ outside the tolerance and one inside,
$\varepsilon\in\{0.05,0.10\}$, $\delta=0.1$) every run certified and no bound
was violated.

\subsection{Designs and certificate complexity}
\label{app:design}

\paragraph{Pooled-pair design.} For the empirical leader $a$, with the pair
thresholds replaced by their mean $\bar\beta$,
\begin{equation}
\min_{n\ge0}\ \sum_i c_i n_i\quad\text{s.t.}\quad
g_b(n)=\min_{x\in[0,1-\varepsilon]}\big[n_a\kl(\widehat\theta_a,x)+n_b\kl(\widehat\theta_b,x+\varepsilon)\big]\ \ge\ \bar\beta
\quad\forall b\neq a,
\label{eq:pairdesign}
\end{equation}
where $g_b(n)$ is the information that planned counts $n$ gather against rival $b$. This is Eq.~\eqref{eq:mindesign}, which writes these counts as $m$. The mean threshold makes \eqref{eq:pairdesign} a surrogate of the program with each
rival's own $\beta_{ab}$. Every $\beta_{ab}/\log(1/\delta)\to1$ at the stopping
counts (by Lemma~\ref{lem:mixture}, $\mathfrak h(s,n)\le\frac12\log n+\log2$), so the two have the same
normalized minimizer as $\delta\to0$, which is all Theorem~\ref{thm:opt} uses.

\Needspace{5\baselineskip}
\begin{lemma}[Structure of the design]
\label{lem:design}
(i) The feasible set of \eqref{eq:pairdesign} is convex. (ii) For fixed $n_a$ the
smallest feasible $n_b$ is
$n_b(n_a)=\sup_x(\bar\beta-n_a\kl(\widehat\theta_a,x))_+/\kl(\widehat\theta_b,x+\varepsilon)$
(with $0/0=0$, $c/0=+\infty$ for $c>0$ and $c/\infty=0$),
and the problem reduces to the convex one-variable problem
$\min_{n_a}c_an_a+\sum_bc_bn_b(n_a)$. (iii) The minimizer at threshold
$\bar\beta$ is $\bar\beta$ times the minimizer at threshold $1$, so its cost
shares do not depend on $\bar\beta$.
\end{lemma}

\begin{proof}
\begin{align*}
\text{(i)}\quad g_b(n)&=\min_x\ \text{(linear in $n$)}\ \Rightarrow\ g_b\ \text{concave}\ \Rightarrow\ \{g_b\ge\bar\beta\}\ \text{convex}
&&\why{minimum of linear functions}\\
\text{(ii)}\quad g_b(n)\ge\bar\beta&\iff n_b\,\kl(\widehat\theta_b,x+\varepsilon)\ge\bar\beta-n_a\kl(\widehat\theta_a,x)\ \ \forall x
&&\why{definition of $g_b$}\\
&\iff n_b\ge n_b(n_a)
&&\why{divide where $\kl(\widehat\theta_b,x+\varepsilon)>0$}\\
n_b(n_a)&=\sup_x\ \text{(positive part of an affine function of $n_a$)}\ \Rightarrow\ \text{convex in }n_a
&&\why{supremum of convex functions}\\
\text{(iii)}\quad g_b(\gamma n)&=\gamma\,g_b(n)\quad(\gamma>0)
&&\why{positive homogeneity}\\
n\ \text{feasible at }1&\iff\bar\beta n\ \text{feasible at }\bar\beta,\quad \textstyle\sum_ic_i(\bar\beta n_i)=\bar\beta\sum_ic_in_i
&&\why{the line above, linear cost}
\end{align*}
At $x=\widehat\theta_b-\varepsilon$ the divisor in (ii) vanishes, so feasibility
also needs $n_a\ge\bar\beta/\kl(\widehat\theta_a,\widehat\theta_b-\varepsilon)$
whenever $\widehat\theta_b\ge\varepsilon$. The divisor is infinite only at an end of
$[0,1-\varepsilon]$. There the constraint holds trivially if $n_b>0$. If $n_b=0$ it
follows from nearby points by continuity of $\kl(\widehat\theta_a,\cdot)$ in $[0,\infty]$.
\end{proof}

\paragraph{Box design.} The box certifies $a$ once $U_b\le L_a+\varepsilon$ for all
$b\neq a$. For a target $z\in[0,\widehat\theta_a]$ of $a$'s lower end and $u=z+\varepsilon$,
the counts per unit threshold are, with $1/0=+\infty$,
\begin{equation*}
\nu_a(z)=\begin{cases}0,&z=0,\\ 1/\kl(\widehat\theta_a,z),&0<z\le\widehat\theta_a,\end{cases}
\qquad
\nu_b(u)=\begin{cases}1/\kl(\widehat\theta_b,u),&u<1,\ u>\widehat\theta_b,\\ +\infty,&u<1,\ u\le\widehat\theta_b,\\ 0,&u\ge1,\end{cases}
\end{equation*}
because the endpoints are clipped to $[0,1]$.
\begin{align*}
L_a\ge z&\iff n_a\ge\beta_a\nu_a(z)
&&\why{$L_a\ge0$, $\kl(\widehat\theta_a,\cdot)$ decreasing on $[0,\widehat\theta_a]$}\\
U_b\le u&\iff n_b\ge\beta_b\nu_b(u)
&&\why{$U_b\le1$, $U_b\ge\widehat\theta_b$, $\kl(\widehat\theta_b,\cdot)$ increasing on $[\widehat\theta_b,1]$}
\end{align*}
The design at a common threshold $\beta$ is therefore
\begin{equation}
\min_{z\in[0,\widehat\theta_a]}\ \beta\Big[c_a\nu_a(z)+\sum_{b\neq a}c_b\,\nu_b(z+\varepsilon)\Big],
\label{eq:design}
\end{equation}
where $\nu_b=+\infty$ excludes the targets that some $U_b$ cannot reach, and with levels $\alpha_b$ fixed in advance,
\begin{equation}
\min_{a,\ z\in[0,\widehat\theta_a]}\ \Big[\ c_a\beta_a\nu_a(z)
\;+\;\sum_{b\neq a}c_b\beta_b\,\nu_b(z+\varepsilon)\ \Big],
\qquad \frac{\beta_b}{\log(1/\delta)}\xrightarrow[\delta\downarrow0]{}1 .
\label{eq:designalpha}
\end{equation}
The objective is lower semicontinuous in $(\widehat\theta,z)$. Each case of $\nu_a$
and $\nu_b$ is continuous, the jumps go down to $0$ at $z=0$ and $u=1$, and $\nu\to\infty$
at $z\uparrow\widehat\theta_a$ and $u\downarrow\widehat\theta_b$. Over the compact
$z\in[0,\widehat\theta_a]$ its minimum is therefore lower semicontinuous in $\widehat\theta$.
The budget thus moves only the finite-$\delta$ cost. It does not apply to
DRIVE, whose radius has no per-policy levels.

\Needspace{5\baselineskip}
\begin{lemma}[The rate in closed form]
\label{lem:gammaclosed}
In the Bernoulli instantiation, let $a\in\PiPol^\varepsilon(\theta)$. Let
$A(y)=\kl(\theta_a,y)$ and $B_b(y)=\kl(\theta_b,y+\varepsilon)$ on $[0,1-\varepsilon]$ be the
information against $a$ and $b$ in a world where $a$'s rate is $y$ and $b$'s is
$y+\varepsilon$. Let $x_b(v)$ be the least weight on $b$ that brings every such world to
information $v$. Then
\begin{equation}
\GammaA{a}(\theta)=\sup_{v>0}\ \frac{v}{c_a+\sum_{b\neq a}c_b\,x_b(v)},\qquad
x_b(v)=\inf\big\{s\ge0\ \big|\ A(y)+s\,B_b(y)\ge v\ \ \forall y\in[0,1-\varepsilon]\big\},
\label{eq:gammaclosed}
\end{equation}
which equals $\sup_y(v-A(y))_+/B_b(y)$ with $0/0=0$, $c/0=+\infty$ for $c>0$ and
$c/\infty=0$. $B_b$ vanishes at $y=\theta_b-\varepsilon$ when $\theta_b\ge\varepsilon$. It is infinite only at an end
of $[0,1-\varepsilon]$, where continuity of $A$ in $[0,\infty]$ makes the two forms agree.
\end{lemma}

\begin{proof}
Write $x_q=w_q/c_q$.
\begin{align*}
\operatorname{Alt}^{a}_{\varepsilon}(\theta)&=\textstyle\bigcup_{b\neq a}\{\theta'\mid\theta'_b-\theta'_a>\varepsilon\}
&&\why{definition}\\
\inf_{\theta'\in\operatorname{Alt}}\textstyle\sum_qx_q\kl(\theta_q,\theta'_q)&=\min_{b\neq a}\inf_{\theta'_b-\theta'_a>\varepsilon}\big[x_aA(\theta'_a)+x_b\kl(\theta_b,\theta'_b)\big]
&&\why{other coordinates set to $\theta$}\\
&=\min_{b\neq a}\inf_y\big[x_aA(y)+x_bB_b(y)\big]
\\
\shortintertext{\hfill\why{infimum on $\theta'_b=\theta'_a+\varepsilon$ (monotone terms), $\theta_b\le\theta_a+\varepsilon$}}
\GammaA{a}&=\sup_{x\ge0}\frac{\min_b\inf_y[x_aA(y)+x_bB_b(y)]}{\sum_qc_qx_q}
&&\why{homogeneity, $\textstyle\sum_qc_qx_q=1$}\\
&=\sup_{x_b\ge0}\frac{\min_b\inf_y[A(y)+x_bB_b(y)]}{c_a+\sum_bc_bx_b}
&&\why{homogeneity, set $x_a=1$}\\
\inf_y[A(y)+x_bB_b(y)]\ge v&\iff x_b\ge x_b(v)
&&\why{\eqref{eq:gammaclosed}, the feasible $s$ form $[x_b(v),\infty)$}\\
\GammaA{a}&=\sup_v\frac{v}{c_a+\sum_bc_bx_b(v)}
&&\why{cheapest $x$ for each value $v$}
\end{align*}
Restricting to $x_a>0$ loses nothing, since the value at $x_a=0$ is the limit
$x_b\to\infty$.
\end{proof}

On ArmnetBench \eqref{eq:gammaclosed} agrees with a numerical solution of
\eqref{eq:pairdesign} at threshold one to within $0.1\%$. Every recorded trial
fails on one task, and we call the other eleven \emph{nondegenerate}. On every
nondegenerate task and $\varepsilon\in\{0.05,0.10,0.20,0.30\}$ the maximum in
$\GammaStar$ is at the best policy, although $m(\theta)>1$ on $2$, $6$, $8$ and $8$
of the $11$ tasks. Hence $\GammaStar=\GammaA{a^\star}$ there. With costs that differ
more across policies a runner-up can be cheaper to certify.

\paragraph{Certificate complexity.} The complexity of a certificate is the cost per
unit threshold of the cheapest counts that satisfy its constraints at the true rates. For pooled
pairs and for the box it is
\begin{equation}
\mathcal H^{\mathrm{pair}}_{\varepsilon,a}(\theta)=
\min_{n\ge0}\Big\{\sum_q c_qn_q\ \Big|\
\min_{x\in[0,1-\varepsilon]}\big[n_a\kl(\theta_a,x)+n_b\kl(\theta_b,x+\varepsilon)\big]\ge1\ \forall b\neq a\Big\},
\label{eq:cpair}
\end{equation}
\begin{equation}
\mathcal H^{\Box}_{\varepsilon}(\theta)=
\min_{a\in\PiPol^{\varepsilon}}\min_{z\in[0,\theta_a]}\Big[c_a\nu_a(z)+\sum_{b\neq a}c_b\,\nu_b(z+\varepsilon)\Big],
\qquad
\kappa_{\varepsilon}(\theta)=\GammaA{a^\star}(\theta)\,\mathcal H^{\Box}_{\varepsilon}(\theta),
\label{eq:cbox}
\end{equation}
where $\kappa_\varepsilon$ is the factor by which the box's complexity exceeds the information limit.

\Needspace{5\baselineskip}
\begin{lemma}[DRIVE's certificate attains the information limit]
\label{lem:pairdual}
$\mathcal H^{\mathrm{pair}}_{\varepsilon,a}(\theta)=1/\GammaA{a}(\theta)$ for every
$a\in\PiPol^{\varepsilon}(\theta)$.
\end{lemma}

\begin{proof}
\begin{align*}
n&=x/v,\ x\ge0,\ v>0
&&\why{change of variables}\\
\min_y\big[x_aA(y)+x_bB_b(y)\big]&\ge v\ \ \forall b,\qquad\text{cost}=\textstyle\sum_qc_qx_q/v
&&\why{the constraint and objective of \eqref{eq:cpair}}\\
\mathcal H^{\mathrm{pair}}_{\varepsilon,a}&=\inf_v\frac{c_a+\sum_bc_bx_b(v)}{v}
&&\why{set $x_a=1$ by homogeneity, cheapest $x_b$ is $x_b(v)$}\\
&=1/\GammaA{a}
&&\why{\eqref{eq:gammaclosed}}
\end{align*}
The case $n_a=0$ is the limit $v\to\infty$.
\end{proof}
This is Track-and-Stop's duality between a likelihood-ratio stop and the
characteristic time \citep{gk2016}, written for the pooled-pair sets.

\Needspace{5\baselineskip}
\begin{lemma}[The box costs at least the limit]
\label{lem:kappa}
$\mathcal H^{\Box}_{\varepsilon}\ge1/\GammaStar$, and hence $\kappa_\varepsilon\ge1$
when $\GammaA{a^\star}=\GammaStar$ is finite and positive.
\end{lemma}

\begin{proof}
If $\mathcal H^{\Box}_{\varepsilon}=\infty$ there is nothing to prove. Otherwise let
$(a,z)$ attain it, with finite counts $n_a=\nu_a(z)$ and $n_b=\nu_b(z+\varepsilon)$.
\begin{align*}
\text{for }x\le z,\ z>0,\quad n_a\kl(\theta_a,x)&\ge n_a\kl(\theta_a,z)=1
&&\why{$x\le z<\theta_a$ as $n_a<\infty$, $\kl(\theta_a,\cdot)$ decreasing there}\\
\text{for }x\ge z,\ z+\varepsilon<1,\quad n_b\kl(\theta_b,x+\varepsilon)&\ge n_b\kl(\theta_b,z+\varepsilon)=1
&&\why{$x+\varepsilon\ge z+\varepsilon>\theta_b$ as $n_b<\infty$}
\end{align*}
These two lines cover every $x\in[0,1-\varepsilon]$, because $\varepsilon<1$ rules out
$z=0$ together with $z+\varepsilon\ge1$.
\begin{align*}
\mathcal H^{\Box}_{\varepsilon}=\textstyle\sum_qc_qn_q&\ge\mathcal H^{\mathrm{pair}}_{\varepsilon,a}=1/\GammaA{a}\ge1/\GammaStar
&&\why{$n$ feasible for \eqref{eq:cpair}, Lemma~\ref{lem:pairdual}}
\end{align*}
\end{proof}
On the 11 nondegenerate tasks $\kappa_\varepsilon$ has median $1.89$ at
$\varepsilon=0.10$ (range $1.86$--$1.94$) and $1.90$, $1.91$, $1.93$ at $0.20$,
$0.05$, $0.30$. The box gives each policy its own threshold where a pair shares
one.

\subsection{Asymptotic cost optimality (Theorem~\ref{thm:opt})}
\label{app:upper}

\Needspace{5\baselineskip}
\mainthmnumber{\ref*{thm:opt}}\begin{mainthm}[Asymptotic physical-cost optimality, for both certificates]
\label{prop:ub}
Assume (A1)--(A5) and the Bernoulli instantiation. Let DRIVE stop at the first
$t=\tau_\delta$ with reported radius ($\rho_t\ge\bar\rho_t$ of \eqref{eq:pairrho}, or
\eqref{eq:boxrho} for the box) at most $\varepsilon$, tracking the cost shares of
the leader's design (\eqref{eq:pairdesign}, or \eqref{eq:design}) with forced
exploration. Then DRIVE stops almost surely and returns an $\varepsilon$-optimal
policy with probability at least $1-\delta$. With the radius computed exactly, its cost per
$\log(1/\delta)$ converges almost surely to the complexity $\mathcal H_\varepsilon$ of the certificate in use,
\[
\lim_{\delta\downarrow0}\frac{C(\tau_\delta)}{\log(1/\delta)}=\mathcal H_{\varepsilon}(\theta),
\qquad
\mathcal H_{\varepsilon}=1/\GammaA{a^\star}\ \text{(pooled pairs)},\quad
\mathcal H_{\varepsilon}=\mathcal H^{\Box}_{\varepsilon}\ \text{(box)}.
\]
The limit also holds in expectation if, for some $\delta_0>0$, $\{C(\tau_\delta)/\log(1/\delta)\}_{\delta<\delta_0}$ is uniformly
integrable. No allocation certifying through the same set with every count
diverging is asymptotically cheaper. For pooled pairs the limit is the bound of
Proposition~\ref{prop:lb}(i) for $a^\star$.
\end{mainthm}

\Needspace{5\baselineskip}
\begin{lemma}[Share tracking]
\label{lem:crude}
Under Theorem~\ref{prop:ub} with the radius computed exactly, consider the rule
$q_t\in\argmax_{q\in\cQ}\big(w^{\star}_q(\widehat\theta_t)-C_q(t)/C(t)\big)$. Here the target cost shares are
$w^\star_q=c_qn^\star_q/\sum_{q'\in\cQ}c_{q'}n^\star_{q'}$, the cost spent on $q$ is $C_q(t)=c_qn_q(t)$ and the
total is $C(t)=\sum_{q\in\cQ}C_q(t)$. Then almost surely $C_q(t)/C(t)\to w^\star_q(\theta)$ for every $q$, and
$C(\tau_\delta)\le(1+o(1))\,\mathcal H_{\varepsilon}(\theta)\log(1/\delta)$.
\end{lemma}

\begin{proof}
(a) \emph{The leader is eventually $a^\star$.}
\begin{align*}
n_q(t)&\to\infty\ \ \forall q
&&\why{forced exploration runs $\argmin_qn_q(t)$ when $\min\nolimits_qn_q(t)<t^{2/3}/K$}\\
\widehat\theta_t&\to\theta\ \ \text{a.s.}
&&\why{strong law, (A4)}\\
\|\widehat\theta_t-\theta\|_\infty&\le\varrho\ \ \forall t\ge T_0,\ \text{some }T_0<\infty
&&\why{$\varrho$ the radius of a ball inside the (A5) neighborhood, $a^\star$ unique there}\\
\text{leader}_t&=a^\star\ \ \forall t\ge T_0
&&\why{the line above}
\end{align*}
(b) \emph{Probes do not depend on $\delta$.} $w^\star(\widehat\theta)$ is free of
the threshold (Lemma~\ref{lem:design}(iii) and its box analog), and so is
forced exploration. Hence the counts $n(t)$ and $C(t)$ are functions of the outcomes only.
For the box the tracked shares are those of the design at a common threshold. Its stop uses
the per-policy thresholds $\beta_q=\log(1/\alpha_q)+\mathfrak h(s_q,n_q)$ of \eqref{eq:betamix}. Each
$\alpha_q$ is at least a fixed share of $\delta$. This holds for the levels $\delta/K$, and a designed
budget floors every share at $0.02$ before it rescales the shares to sum to $\delta$. Since $\mathfrak h=O(\log n)$, each
$\beta_q$ is $\log(1/\delta)(1+o(1))$ at the stopping counts and step (d) applies.

(c) \emph{Shares converge.} Fix $\zeta>0$ and $T\ge T_0$ with
$w^\star_q(\widehat\theta_t)\le w^\star_q+\zeta$ for $t\ge T$ (continuity, (A5)).
\begin{align*}
\textstyle\sum_q\big(w^\star_q(\widehat\theta_t)-C_q(t)/C(t)\big)&=0
&&\why{both sum to one}\\
q\text{ chosen by tracking}\ \Rightarrow\ C_q(t)&\le w^\star_q(\widehat\theta_t)\,C(t)
\\
\shortintertext{\hfill\why{its deficit is the largest, hence $\ge0$}}
q\text{ chosen by forcing}\ \Rightarrow\ n_q(t)&<t^{2/3}/K
&&\why{forcing rule}\\
C_q(t)&\le\max\big\{C_q(T),\,(w^\star_q+\zeta)C(t)+c_{\max},\,c_{\max}(t^{2/3}/K+1)\big\}
&&\why{induction over $t\ge T$}\\
\limsup_t C_q(t)/C(t)&\le w^\star_q+\zeta
&&\why{$C(t)\ge c_{\min}t$}\\
\liminf_t C_q(t)/C(t)&\ge1-\textstyle\sum_{q'\neq q}w^\star_{q'}=w^\star_q
&&\why{$\zeta\downarrow0$, shares sum to one}
\end{align*}
(d) \emph{The stop.} Let $F(x_a,x_b)=n_a\kl(\widehat\theta_a,x_a)+n_b\kl(\widehat\theta_b,x_b)$.
As $n_a,n_b>0$ it is strictly decreasing in $x_a$ below $\widehat\theta_a$ and strictly increasing in
$x_b$ above $\widehat\theta_b$. Take $b\neq a^\star$ with $\widehat\theta_b<\widehat\theta_{a^\star}+\varepsilon$ and $\min_{x\in[0,1-\varepsilon]}F(x,x+\varepsilon)\ge\beta_{a^\star b}$ (here $a=a^\star$), and suppose $(x_a,x_b)\in S_{a^\star b}(\beta_{a^\star b})$ with $x_b-x_a>\varepsilon$.
\begin{align*}
\text{if }x_a+\varepsilon\ge\widehat\theta_b,&\quad F(x_a,x_a+\varepsilon)<F(x_a,x_b)\le\beta_{a^\star b}
&&\why{$\widehat\theta_b\le x_a+\varepsilon<x_b$}\\
\text{if }x_a+\varepsilon<\widehat\theta_b,\ x_b-\varepsilon\le\widehat\theta_a,&\quad F(x_b-\varepsilon,x_b)<F(x_a,x_b)\le\beta_{a^\star b}
&&\why{$x_a<x_b-\varepsilon\le\widehat\theta_a$}\\
\text{if }x_a+\varepsilon<\widehat\theta_b,\ x_b-\varepsilon>\widehat\theta_a,&\quad F(\widehat\theta_a,\widehat\theta_a+\varepsilon)<F(x_a,x_b)\le\beta_{a^\star b}
&&\why{$x_a<\widehat\theta_a$, $\widehat\theta_b<\widehat\theta_a+\varepsilon<x_b$}
\end{align*}
Each case gives $\min_{x\in[0,1-\varepsilon]}F(x,x+\varepsilon)<\beta_{a^\star b}$, a contradiction. Meeting $a^\star$'s constraints at the threshold therefore puts every gap within $\varepsilon$, and by Lemma~\ref{lem:gap}(i) and \eqref{eq:pairrho}, $\bar\rho_t\le\varepsilon$.
The reported radius exceeds $\bar\rho_t$ by at most the threshold rounding, the
solver tolerance and the chord term of the search. The slack $\zeta$ below absorbs the
rounding, and the limit assumes the radius is computed exactly.
Let $n^\circ$ minimize the program at $\theta$, threshold
one, value $\mathcal H_\varepsilon=\sum_qc_qn^\circ_q$, so
$w^\star_q=c_qn^\circ_q/\mathcal H_\varepsilon$. There is a finite $T_1\ge T_0$,
free of $\delta$, such that the following holds for $t\ge T_1$.
\begin{align*}
n(t)&\ge(1-\zeta)\,\frac{C(t)}{\mathcal H_\varepsilon}\,n^\circ
&&\why{(c)}\\
a^\star\text{'s constraints at }\widehat\theta_t\text{ hold at }n^\circ&\text{ with threshold }1-\zeta
&&\why{continuity in $\widehat\theta$, (a)}\\
a^\star\text{'s constraints hold at }n(t)&\text{ with threshold }(1-\zeta)^2C(t)/\mathcal H_\varepsilon
&&\why{monotone and homogeneous constraints}\\
\beta_{ab},\beta_q&\le\log\tfrac{K^2}{\delta}+\log\tfrac{C(t)}{c_{\min}}+2\log2
&&\why{Lemma~\ref{lem:mixture}, $n_q(t)\le C(t)/c_{\min}$}\\
C(\tau_\delta)&\le\max\Big\{C(T_1),\ \frac{(1+o(1))\,\mathcal H_\varepsilon\log(1/\delta)}{(1-\zeta)^2}\Big\}
&&\why{the rule stops (above, Lemma~\ref{lem:box})}
\end{align*}
Let $\zeta\downarrow0$.
\end{proof}

\begin{proof}[Proof of Theorem~\ref{prop:ub}]
\emph{Correctness.} Theorem~\ref{thm:kminus1} gives the $1-\delta$ guarantee for
pooled pairs, and Lemma~\ref{lem:box} with Theorem~\ref{prop:ville} for the box.
Lemma~\ref{lem:crude} bounds $C(\tau_\delta)$, so $\tau_\delta<\infty$ almost surely.

\emph{Upper bound.}
$\limsup_\delta C(\tau_\delta)/\log(1/\delta)\le\mathcal H_\varepsilon$ a.s.\ by
Lemma~\ref{lem:crude}.

\emph{Lower bound.} Let the certificate hold at $\tau=\tau_\delta$ for a
candidate $a$, and write $\mathcal H_{\varepsilon,a}(\vartheta)$ for $a$'s program
value at threshold one and rates $\vartheta$.
\begin{align*}
\text{pooled, }\bar\rho_\tau\le\rho_\tau\le\varepsilon\ &\Rightarrow\ \widehat\theta_b\le\widehat\theta_a+\varepsilon\ \ \forall b
&&\why{$(\widehat\theta_a,\widehat\theta_b)\in S_{ab}$}\\
&\Rightarrow\ \min_{x\in[0,1-\varepsilon]}\big[N_a\kl(\widehat\theta_a,x)+N_b\kl(\widehat\theta_b,x+\varepsilon)\big]\ge\beta_{ab}\ \ \forall b
\\
\shortintertext{\hfill\why{no gap $>\varepsilon$ in $S_{ab}$, and $\kl$ is continuous where finite}}
\text{box, }U_b\le L_a+\varepsilon\ &\Rightarrow\ N_a\ge\beta_a\nu_a(L_a),\ \ N_b\ge\beta_b\nu_b(L_a+\varepsilon)\ \ \forall b
&&\why{box design with $z=L_a\in[0,\widehat\theta_a]$}\\
\beta&\ge\log(1/\delta)\ \text{for every threshold}
&&\why{$\mathfrak h\ge0$, $K-1\ge1$ and $\alpha_a\le\delta$}\\
C(\tau)&\ge\log(1/\delta)\,\mathcal H_{\varepsilon,a}(\widehat\theta_\tau)
\\
\shortintertext{\hfill\why{$N$ feasible at threshold $\log(1/\delta)$, homogeneity}}
\tau_\delta\to\infty,\ \ \widehat\theta_{\tau_\delta}&\to\theta,\ \ a\to\PiPol^\varepsilon(\theta)
&&\why{thresholds diverge, $\widehat\theta_b\le\widehat\theta_a+\varepsilon$}\\
\liminf_\delta\frac{C(\tau_\delta)}{\log(1/\delta)}&\ge\min_{a\in\PiPol^\varepsilon(\theta)}\mathcal H_{\varepsilon,a}(\theta)=\mathcal H_\varepsilon
&&\why{lower semicontinuity (box design), (A5)}
\end{align*}
For pooled pairs each constraint equals its infimum over $x\in(0,1-\varepsilon)$, because the
objective is continuous in $x$ with values in $[0,\infty]$. There both divergences are finite
and continuous in the counts and rates, which gives the semicontinuity.
The same lines bound any allocation that certifies through the same set and
whose counts all diverge, which $\widehat\theta_{\tau_\delta}\to\theta$ needs.
\emph{Expectation.} Vitali's theorem gives it under uniform integrability. By
Lemma~\ref{lem:pairdual} the pooled limit $1/\GammaA{a^\star}$ is the bound of
Proposition~\ref{prop:lb}(i).
\end{proof}
Uniform integrability is assumed, because Lemma~\ref{lem:crude} bounds
$C(\tau_\delta)/\log(1/\delta)$ almost surely but not in expectation.
Without $\GammaA{a^\star}=\GammaStar$ the same lines give
$1/\GammaStar\le\liminf\le\limsup\le1/\GammaA{a^\star}$ for pooled pairs.

\subsection{Every tolerance at once (Theorem~\ref{thm:tol})}
\label{app:anyopt}

\mainthmnumber{\ref*{thm:tol}}\begin{mainthm}[Optimal certification across tolerances]
\label{thm:steer}
We write $r$ here for the main text's tolerance $\varepsilon'$.
(a) Let the conditions of Theorem~\ref{thm:opt} hold at every tolerance
$r\in[\varepsilon,\bar\varepsilon]$, with $\Gamma^\star_{r,a^\star}$ the rate of
Eq.~\eqref{eq:gamma} at tolerance $r$ and $a^\star$ the unique cheapest policy. Let
the design $n^\circ(r)$ of Eq.~\eqref{eq:mindesign} at the rates of $P$, tolerance
$r$ and threshold one be continuous in $r$ and $P$ jointly. Let $\tau_r$ be the
first trial with $\rho_t\le r$. If tightening the tolerance lowers no policy's
design count, a property we call \emph{monotonicity}, steered DRIVE with $\rho_t$ computed exactly has
$\limsup_{\delta\to0}C(\tau_r)/\log(1/\delta)\le1/\Gamma^\star_{\max(\varepsilon,r-h),a^\star}(P)$
almost surely, for every such $r$ at once. If its step is instead $h_\delta\to0$
as $\delta\to0$, with $\rho_t$ computed to within less than $h_\delta$, then
$C(\tau_r)/\log(1/\delta)\to1/\Gamma^\star_{r,a^\star}(P)$ almost surely at every such $r$. No rule certifying
through the pooled-pair sets with every count diverging at $\tau_r$ as
$\delta\to0$ is asymptotically cheaper.
(b) Conversely, let the conditions of (a) other than monotonicity hold on a set
of tolerances, and let a rule certifying through the pooled-pair sets have all
counts diverge at $\tau_r$ as $\delta\to0$. If
$C(\tau_r)/\log(1/\delta)\to1/\Gamma^\star_{r,a^\star}(P)$ almost surely at every
$r$ in the set, the design path $r\mapsto n^\circ(r)$ is monotone there, in the
sense of (a). If the rule's trials do not depend on $\delta$, this holds at two
tolerances only if their designs spend robot time in the same shares.
\end{mainthm}
In (a) steered DRIVE runs a policy only while its count is below the design
for its current working tolerance, up to a margin logarithmic in the counts, and
by monotonicity that design lies below every tighter one. Our experiments fix
$h=0.02$. With the radius computed exactly, (a) bounds their asymptotic cost at each $r$ by the optimum at
$\max(\varepsilon,r-0.02)$. In (b) a rule that ignores $\delta$ runs the same
trials for every $\delta$, so one sample path must serve two designs.

Write $\Lambda =\log(1/\delta)$, $\mathcal H_r=1/\Gamma^\star_{r,a^\star}$ for the
pooled-pair complexity at tolerance $r$ (Lemma~\ref{lem:pairdual}) and
$w^\circ_q(r)=c_qn^\circ_q(r)/\mathcal H_r$ for its cost shares, with
$n^\circ(r)=n^\circ(r,\theta)$ as in (A6). Let $\tau_r$ be the first trial with
$\rho_t\le r$, and
$g_b(n,\vartheta,r)=\min_{x\in[0,1-r]}[n_{a^\star}\kl(\vartheta_{a^\star},x)+n_b\kl(\vartheta_b,x+r)]$.
Each policy's outcomes form a sequence fixed in advance (App.~\ref{app:sets}), so a policy's estimate
after $n$ of its trials depends on neither the rule nor $\delta$. Every
almost-sure statement below holds on the event where every such sequence obeys the
strong law, which does not depend on $r$, $h$ or $\delta$.

\Needspace{5\baselineskip}
\begin{lemma}[What a tolerance costs]
\label{lem:tolcost}
Assume (A1)--(A4), the Bernoulli instantiation and (A6) at $r$. Let a rule
certify through the pooled-pair sets with $\min_qn_q(\tau_r)\to\infty$ almost
surely as $\delta\downarrow0$. Almost surely, (i)
$\liminf_{\delta\downarrow0}C(\tau_r)/\Lambda \ge\mathcal H_r$, and (ii) if
$C(\tau_r)/\Lambda \to\mathcal H_r$, then $n(\tau_r)/\Lambda \to n^\circ(r)$.
\end{lemma}

\begin{proof}
(i) is the lower bound in the proof of Theorem~\ref{prop:ub} at tolerance
$r$. It holds for any allocation certifying through the same sets, and every
$\mathcal H_{r,a}$ is lower semicontinuous in the rates because each $g_b$ is
upper semicontinuous, so limits of feasible points are feasible. Each $g_b$ equals its
infimum over interior $x$, where both divergences are finite and continuous in $(n,\vartheta)$. For (ii), let the
certificate hold at $\tau_r$ for a candidate $a$.
\begin{align*}
C(\tau_r)&\ge \Lambda \,\mathcal H_{r,a}(\widehat\theta_{\tau_r}),\quad a\to\PiPol^{r}(\theta)
&&\why{the lower-bound lines of Theorem~\ref{prop:ub}}\\
a&=a^\star\ \text{for all small }\delta
&&\why{$\mathcal H_{r,a}(\theta)>\mathcal H_r$ for $a\neq a^\star$ by (A6), and $C(\tau_r)/\Lambda \to\mathcal H_r$}\\
g_b\big(n(\tau_r)/\Lambda ,\widehat\theta_{\tau_r},r\big)&\ge1\ \ \forall b\neq a^\star
&&\why{the constraints met at $\tau_r$, homogeneity, $\beta_{a^\star b}\ge \Lambda $}\\
\textstyle\sum_qc_qn^\infty_q=\mathcal H_r,\quad g_b(n^\infty,\theta,r)&\ge1\ \ \forall b\neq a^\star
\\
\shortintertext{\hfill\why{a limit point $n^\infty$ of $n(\tau_r)/\Lambda $, bounded as $c_q\ge c_{\min}$, continuity}}
n^\infty&=n^\circ(r)
&&\why{the unique cheapest point meeting these constraints, (A6)}
\end{align*}
Every limit point is $n^\circ(r)$, so $n(\tau_r)/\Lambda $ converges to it.
\end{proof}

\begin{proof}[Proof of Theorem~\ref{thm:steer}(a)]
Fix $r\in[\varepsilon,\bar\varepsilon]$ and $\xi>0$, and let $r_h=\max(\varepsilon,r-h)$.
Write $\beta^{\max}_t=\max_b\beta_{a^\star b}(t)$, $\varepsilon_t=\min(\bar\varepsilon,\max(\varepsilon,\rho_t-h))$ and $\widehat n^\star_t=\bar\beta_t\,n^\circ(\varepsilon_t,\widehat\theta_t)$
for the steered target. Here $\rho_t$ is the radius the rule reads. For a fixed
step $h$ it is computed exactly. For a step $h_\delta$ it is within a numerical
precision below $h_\delta$ of the exact $\bar\rho_t$. Forced exploration gives every
policy at least $t^{2/3}/K-2$ trials, a floor that does not depend on $\delta$
although the steering does. Under this outcome model there is therefore a $T_\xi<\infty$,
free of $\delta$ and uniform over $r'\in[\varepsilon,\bar\varepsilon]$, after which the
leader is $a^\star$, so $a^\star\in A_t$, and
$n^\circ(r',\widehat\theta_t)\le n^\circ(r')+\xi$ for every such $r'$ (A6).

(1) \emph{Caps before $\tau_r$.} Let $T_\xi\le t<\tau_r$ and let policy $q$ be
run at $t$.
\begingroup\allowdisplaybreaks[4]%
\begin{align*}
\text{steering}\ \Rightarrow\ n_q(t)&<\widehat n^\star_{t,q}+(\beta^{\max}_t-\bar\beta_t)\max_{q'}n^\circ_{q'}(\varepsilon_t,\widehat\theta_t)
&&\why{($\ast$) below}\\
\varepsilon_t\ge r_h\ \ \Rightarrow\ \ n^\circ(\varepsilon_t,\widehat\theta_t)&\le n^\circ(r_h)+\xi
&&\why{$\rho_t>r$, monotone path}\\
\text{share tracking}\ \Rightarrow\ c_qn_q(t)&\le w^\star_q(\widehat\theta_t)\,C(t)=\frac{c_qn^\circ_q(\varepsilon,\widehat\theta_t)}{\mathcal H_\varepsilon(\widehat\theta_t)}\,C(t)
&&\text{\begin{tabular}[t]{@{}l@{}}[the tracked deficit is $\ge0$,\\ as in step (c) of Lemma~\ref{lem:crude}]\end{tabular}}\\
\text{forcing}\ \Rightarrow\ n_q(t)&<t^{2/3}/K
&&\why{forcing rule}\\
\beta^{\max}_t-\bar\beta_t&\le\tfrac12\log\big(C(t)/c_{\min}\big)+\log2
&&\why{Lemma~\ref{lem:mixture}, each policy's $\mathfrak h\le\tfrac12\log n+\log2$}
\end{align*}
\endgroup
($\ast$) If some count is below $\widehat n^\star_t$, the policy run has a
positive deficit. Otherwise some $q'$ has
$n_{q'}(t)<\beta^{\max}_tn^\circ_{q'}(\varepsilon_t,\widehat\theta_t)$. If none
had, every pair statistic at $\varepsilon_t$ would reach $\beta^{\max}_t$ by
homogeneity, and step (d) of Lemma~\ref{lem:crude} would put the exact radius at most at
$\varepsilon_t\le\rho_t-h$, below $\rho_t$ by more than the precision.
The policy run has the largest deficit, which is at least $q'$'s and so exceeds
$-(\beta^{\max}_t-\bar\beta_t)n^\circ_{q'}(\varepsilon_t,\widehat\theta_t)$.
Since $\varepsilon_t\ge\varepsilon$ always, (1) also holds up to
$\tau_\varepsilon$ with $r_h$ replaced by $\varepsilon$.

(2) \emph{Case $r-h>\varepsilon$.} Before $\tau_r$, $\rho_t-h>r-h>\varepsilon$, so steered DRIVE only steers or forces exploration and never tracks shares.
\begin{align*}
n_q(t)&\le\big(n^\circ_q(r_h)+\xi\big)\max_{t'<t}\beta^{\max}_{t'}+E(t)
&&\why{(1), $t\le\tau_r$, $E(t)=O(\log C(t)+t^{2/3})+n_q(T_\xi)$}\\
C(t)&\le(\mathcal H_{r_h}+\xi c_\Sigma)\big(\Lambda +O(\log C(t))\big)+O\big(C(t)^{2/3}\big)
&&\why{sum over $q$, $c_\Sigma=\textstyle\sum_qc_q$, $t\le C(t)/c_{\min}$}\\
C(\tau_r)&=O(\Lambda ),\quad\tau_r<\infty
&&\why{each trial adds cost, the line above}\\
\limsup_{\delta}C(\tau_r)/\Lambda &\le\mathcal H_{r_h}+\xi c_\Sigma
&&\why{the second line at $t=\tau_r$}
\end{align*}
(3) \emph{Case $r-h\le\varepsilon$.} Here $r_h=\varepsilon$ and
$\tau_r\le\tau_\varepsilon$. Fix $\zeta>0$, and let $t_\zeta$ be the first
trial with $C(t)\ge(1+\zeta)\mathcal H_\varepsilon \Lambda $. For every policy $q$,
\begin{align*}
n_q(t)&\le(1+\zeta)\big(n^\circ_q(\varepsilon)+\xi\big)\Lambda \,(1+o(1))
&&\why{(1) up to $\tau_\varepsilon$, both branches, $t\le\min(t_\zeta,\tau_\varepsilon)$}\\
n_q(t_\zeta)&\ge(1+\zeta)\,n^\circ_q(\varepsilon)\Lambda -O(\xi \Lambda )
&&\why{if $t_\zeta<\tau_\varepsilon$, the cost at $t_\zeta$, the other caps}\\
g_b\big(n(t_\zeta),\widehat\theta_{t_\zeta},\varepsilon\big)&\ge\big(1+\zeta-O(\xi)\big)\Lambda >\beta^{\max}_{t_\zeta}
&&\why{$g_b(n^\circ(\varepsilon),\theta,\varepsilon)\ge1$, continuity, $\xi\ll\zeta$}\\
C(\tau_r)\le C(\tau_\varepsilon)&\le(1+\zeta)\mathcal H_\varepsilon \Lambda +c_{\max}
&&\why{the certificate holds by $t_\zeta$, step (d) of Lemma~\ref{lem:crude}}
\end{align*}
For a step $h_\delta$ the rule reads the radius only to a precision below $h_\delta$. The
strict margin in the third line, homogeneity and continuity of $g_b$ in the tolerance keep
every pair constraint at $\varepsilon$ minus that precision for all small $\delta$. Step (d) of
Lemma~\ref{lem:crude} then bounds the radius the rule reads by $\varepsilon$ at $t_\zeta$.
Letting $\xi,\zeta\downarrow0$ gives the bound in both cases. This upper bound
does not use that $a^\star$ is the unique cheapest policy, which the matching
lower bound and (b) need. With a step $h_\delta\to0$ and the radius read to a
precision below $h_\delta$, continuity gives
$\mathcal H_{\max(\varepsilon,r-h_\delta)}\to\mathcal H_r$, and
Lemma~\ref{lem:tolcost}(i) gives the matching lower bound.
\end{proof}

\begin{proof}[Proof of Theorem~\ref{thm:steer}(b)]
Lemma~\ref{lem:tolcost} applies at every tolerance of the set, since all counts
diverge by assumption. \emph{Monotone counts.} Let $r'<r$ be two tolerances in
the set.
\begin{align*}
\tau_{r'}&\ge\tau_r
&&\why{$\rho_t\le r'$ implies $\rho_t\le r$}\\
n(\tau_{r'})&\ge n(\tau_r)
&&\why{counts never fall}\\
n^\circ(r')&\ge n^\circ(r)
&&\why{divide by $\Lambda $, Lemma~\ref{lem:tolcost}(ii) at $r'$ and at $r$}
\end{align*}
\emph{Rules that ignore $\delta$.} Let the trials be functions of past outcomes
only. Take two tolerances $r_1,r_2$ of the set, write $\mathcal H_j=\mathcal H_{r_j}$ and let $x(t)=(C_q(t)/C(t))_q$ be the
cost shares. The trials and outcomes, and so $x(t)$, are then the same for
every $\delta$, and only the stopping times move.
\begin{align*}
\delta_2&=\delta^{\mathcal H_1/\mathcal H_2}
&&\why{so that $\log(1/\delta_2)=\Lambda \mathcal H_1/\mathcal H_2$}\\
C\big(\tau_{r_1}(\delta)\big)&=(1+o(1))\,\mathcal H_1\Lambda =C\big(\tau_{r_2}(\delta_2)\big)
&&\why{optimality at $r_1$ and at $r_2$}\\
\|x(t')-x(t)\|_1&\le2\big(C(t')-C(t)\big)/C(t')\quad(t\le t')
&&\why{the cost added in $(t,t']$ is that fraction of $C(t')$}\\
x\big(\tau_{r_1}(\delta)\big)-x\big(\tau_{r_2}(\delta_2)\big)&\to0
&&\why{the two lines above}\\
w^\circ(r_1)&=w^\circ(r_2)
&&\why{Lemma~\ref{lem:tolcost}(ii) at $r_1$ and at $r_2$}
\end{align*}
\end{proof}
The bound in (a) is first order in $h$, since counts may reach the design for
$r-h$ before the radius reaches $r$. For a rule whose cost shares converge to
some $w$ with every $w_q>0$, the radius eventually checks only the candidate $a^\star$.
The lines of step (d) of Lemma~\ref{lem:crude} and of Lemma~\ref{lem:tolcost}(i) then give
the cost $(1+o(1))\Lambda/\Gamma_{r,a^\star}(w)$ at $r$, with $\Gamma_{r,a^\star}(w)$
the inner value of Eq.~\eqref{eq:gamma} at $w$ for $a^\star$. By (A6) it is below
$\Gamma^\star_{r,a^\star}$ unless $w=w^\circ(r)$. Median Elimination \citep{evendar2006} shrinks the tolerance geometrically in
phases. EB-TC$\varepsilon$ \citep{ebtc} picks an empirical-best (EB) leader and a transportation-cost (TC) challenger. It also
bounds the error of its recommendation at every time and tolerance. It reports no regret bound and has no cost limit.

\subsection{Session drift (Theorems~\ref{thm:nodrift} and~\ref{thm:drift})}
\label{app:driftproofs}

The pooled-pair set assumes that each policy's success probability stays fixed
while evidence is collected. Trials, however, run in \emph{sessions}, stretches
of robot time with one setup of robot, operator and scene, and a session can
shift every policy at once.

\paragraph{Session model.} Session $s\in\{1,2,\dots\}$ gives policy $i$ success
probability $\theta_i(s)=\mu_i+d_s+e_i(s)\in[0,1]$, where the argument counts
sessions, not trials. The shift $d_s$ is shared by the session's policies, and
$e_i(s)$ is a policy-specific part with $|e_i(s)|\le\eta$. The remaining term
$\mu_i$ is policy $i$'s \emph{long-run rate}, its success probability when both
are zero. The shifts $d_s$ and $e(s)$
may depend on everything observed before the session, and outcomes within a session
are independent given these probabilities. Regret is on the long-run rates,
$r(a)=\max_j\mu_j-\mu_a$, and in a session
\begin{align*}
\max_j\theta_j(s)-\theta_a(s)=\max_j\big(\mu_j-\mu_a+e_j(s)-e_a(s)\big)&\le r(a)+2\eta
&&\why{$|e_j-e_a|\le2\eta$, $d_s$ cancels}
\end{align*}

\paragraph{Blocked mode.}
When a session runs one policy, its shift cannot be told apart from that
policy's rate. DRIVE's \emph{blocked mode} therefore runs each session as a
\emph{block}, in which the current leader and every rival that may still
beat it by more than $\varepsilon$ run once each in random order. In a block,
let $Y_a,Y_b\in\{0,1\}$ be the outcomes of policies $a$ and $b$. Their
\emph{contrast} $(Y_a-Y_b+1)/2$ is $1$ when $a$ succeeds and $b$ fails, $0$ in
the reverse case and $\nicefrac12$ on a tie. In place of the pooled-pair set, a
betting confidence sequence \citep{wsr2024}, an interval valid at every trial,
bounds the mean of each pair's contrasts from below by $\ell_{ab}(t)$ at level
$\delta/(K-1)$. It uses the blocks completed by trial $t$. The policy-specific
parts move each contrast's mean by at most $\eta$, so $1-2\ell_{ab}(t)+2\eta$
bounds how far $b$ can lead $a$ in long-run rate. The mode reports
$\rho_t=\min_a\big(\max_{b\neq a}(1-2\ell_{ab}(t))\big)^{+}+2\eta$, with
$x^{+}=\max(x,0)$, and deploys the policy $a$ that attains the minimum. For each choice
of $a$ this $\rho_t$ takes the largest $1-2\ell_{ab}(t)$ over the rivals $b$. It keeps the
smallest such value, counts a negative value as zero and adds $2\eta$.

Two results concern this session model. The first shows why blocks are needed,
and the second shows that they suffice.
\begin{theorem}[Single-policy sessions]
\label{thm:nodrift}
Suppose each session runs one policy, shifts up to $\bar d$
are admitted, $\eta=0$, the true long-run rates lie in $[2\bar d,1-2\bar d]$ and the true
world shifts no session. Then any amount of such evidence has decision radius
at least $\max(0,2\bar d-\Delta_{\mathrm{top}})$, with $\Delta_{\mathrm{top}}$ the long-run top-two gap.
\end{theorem}
Lowering the best rate by $\bar d$ and raising another by $\bar d$, with
opposite session shifts, changes no session's outcome law, so both worlds lie in
the observational fiber. The range $[2\bar d,1-2\bar d]$ keeps every policy's
probability in $[0,1]$ in every session, including policies the session does not run.
\begin{theorem}[Drift-robust bound]
\label{thm:drift}
Suppose outcomes are independent given the sessions' success probabilities.
Then, with probability at least $1-\delta$, whatever the shared shifts, the
blocked mode's policy has, at every trial, long-run regret at most
$\rho_t$ and regret at most $\rho_t+2\eta$ against the best success probability
within every session.
\end{theorem}
The shared shift cancels from each expected contrast, which stays within $\eta$
of $(1+\mu_a-\mu_b)/2$. The capital of a bet that the mean exceeds that value
plus $\eta$ is therefore a nonnegative supermartingale, a wealth process that
does not grow on average. Ville's inequality, which bounds by $\alpha$ the chance
that such a process ever multiplies its starting wealth by $1/\alpha$, and the
union bound of Theorem~\ref{thm:kminus1} give the long-run bound. A session
adds at most $2\eta$. Fixed-budget methods, which run a set number of trials,
handle shared shifts \citep{srisawad2024,xiong2024} and identify a best policy
without bounding the deployed policy's regret.

\begin{proof}[Proof of Theorem~\ref{thm:nodrift}]\predisplaypenalty=0
The true world has $\mu\in[2\bar d,1-2\bar d]^K$ and $d_s=0$. A session of policy $i$
yields i.i.d.\ $\mathrm{Bernoulli}(\mu_i+d_s)$ outcomes. Let
$\mathcal U=\{\mu'\mid\|\mu'-\mu\|_\infty\le\bar d\}$, and let $\cF$ be the set of worlds $(\mu',d')$ that give every session its true law.
\begin{align*}
\mu'\in\mathcal U,\ d'_s=\mu_i-\mu'_i\ \text{on sessions of }i\ &\Rightarrow\ |d'_s|\le\bar d,\ \ \mu'_i+d'_s=\mu_i
&&\why{definition}\\
&\Rightarrow\ |\mu'_j+d'_s-\mu_j|\le2\bar d\ \ \forall j,s
&&\why{triangle inequality}\\
&\Rightarrow\ \mu'_j+d'_s\in[0,1]\ \ \forall j,s
&&\why{$\mu\in[2\bar d,1-2\bar d]^K$}\\
&\Rightarrow\ (\mu',d')\in\cF
&&\why{every session has the true law}\\
(\mu',d')\in\cF,\ \text{every policy run}\ &\Rightarrow\ |\mu'_i-\mu_i|=|d'_s|\le\bar d
&&\why{$\mu'_i+d'_s=\mu_i$ on a session of $i$}\\
\sup_{\mu'\in\mathcal U}r_{\mu'}(a)&=\max\big(0,\max_{b\neq a}\mu_b-\mu_a+2\bar d\big)
&&\why{$\mu'_a=\mu_a-\bar d$, $\mu'_b=\mu_b+\bar d$}\\
\text{if }a=a^\star,\quad &=\max(0,2\bar d-\Delta_{\mathrm{top}})
&&\why{$\Delta_{\mathrm{top}}=\mu_{a^\star}-\max\nolimits_{b\neq a^\star}\mu_b$}\\
\text{if }a\neq a^\star,\quad &\ge\mu_{a^\star}-\mu_a+2\bar d\ge\max(0,2\bar d-\Delta_{\mathrm{top}})
&&\why{$\mu_{a^\star}\ge\mu_a$}\\
\rhoD(\cF)&\ge\rhoD(\mathcal U)=\max(0,2\bar d-\Delta_{\mathrm{top}})
\tag*{\why{Lemma~\ref{lem:common}(ii), equality if every policy is run}}
\end{align*}
If $2\bar d-\Delta_{\mathrm{top}}>\varepsilon$ then $\rhoD(\cF)>\varepsilon$ and the decision is not
$\varepsilon$-identifiable (Theorem~\ref{thm:1}). More trials only estimate each
session's law more precisely. Every world in $\cF$ already has that law.
\end{proof}

\begin{proof}[Proof of Theorem~\ref{thm:drift}]
Fix a pair $(a,b)$, let $X_k=(Y_a-Y_b+1)/2\in[0,1]$ be its contrast in the $k$-th
block that ran both, $k=1,2,\dots$, $\mathcal G_{k-1}$ everything observed before that block,
and $m_{ab}=(1+\mu_a-\mu_b)/2$ the contrast's long-run mean.

\emph{Step 1 (contrasts).}
\begin{align*}
\mathbb E[X_k\mid\mathcal G_{k-1},d_s,e(s)]&=\tfrac12\big(1+\mu_a-\mu_b+e_a(s)-e_b(s)\big)
&&\why{both trials share $d_s$}\\
\mathbb E[X_k\mid\mathcal G_{k-1}]&\in[m_{ab}-\eta,\ m_{ab}+\eta]
&&\why{$|e_a-e_b|\le2\eta$, average over the session}
\end{align*}
\emph{Step 2 (one supermartingale).} The betting sequence of \citet{wsr2024} at a level $\alpha\in(0,1)$ uses
bet sizes $\lambda^+_k(x)=\min(\lambda_k,1/(2x))$ and $\lambda^-_k(x)=\min(\lambda_k,1/(2(1-x)))$
with $\lambda_k\ge0$ fixed by $\mathcal G_{k-1}$. Let $x^\star=m_{ab}+\eta$, and let $\mathcal K^\pm_k(x)$ be its capitals (the
bettor's wealth) after $k$ blocks.
\begin{align*}
\mathcal K^\pm_k(x)&=\textstyle\prod_{k'\le k}\big(1\pm\lambda^\pm_{k'}(x)(X_{k'}-x)\big)\ \ge0
&&\why{$X_{k'}\in[0,1]$, bet bounds}\\
\mathbb E\big[1+\lambda^+_k(x^\star)(X_k-x^\star)\mid\mathcal G_{k-1}\big]&\le1
&&\why{Step 1}\\
\Pr\big(\tfrac12\mathcal K^+_k(x^\star)\ge1/\alpha\text{ for some }k\big)&\le\alpha/2
&&\why{Ville's inequality}
\end{align*}
\emph{Step 3 (lower end).} The sequence keeps $x$ while
$\tfrac12\mathcal K^\pm_k(x)<1/\alpha$ at every trial so far, and $\ell_{ab}(t)$ is the
lower end of what $\mathcal K^+$ has kept, an upper interval at each trial.
\begin{align*}
x\mapsto1+\min\big(\lambda_{k'},\tfrac1{2x}\big)(X_{k'}-x)&\ \text{non-increasing}
&&\why{equals $1+\lambda_{k'}(X_{k'}-x)$ or $\tfrac12+X_{k'}/(2x)$}\\
\ell_{ab}(t)&=\max_k\inf\{x\mid\tfrac12\mathcal K^+_k(x)<1/\alpha\}
&&\why{$\mathcal K^+$ non-increasing in $x$}\\
\text{kept set}&\subseteq\big[\ell_{ab}(t),\ 1\big]
&&\why{$\mathcal K^-$ non-decreasing in $x$ gives the upper end}\\
\ell_{ab}(t)&\le x^\star=m_{ab}+\eta\ \ \forall t
&&\why{on the event of Step 2}\\
\mu_b-\mu_a&\le1-2\ell_{ab}(t)+2\eta
&&\why{$m_{ab}=(1+\mu_a-\mu_b)/2$}
\end{align*}
The pair in the other order has contrast $1-X_k$, so one sequence serves both.

\emph{Step 4 (union and deployment).} Take $\alpha=\delta/(K-1)$ and the pairs
$(a,a^\star)$, with $\rho_t=\min_a(\max_{b\neq a}(1-2\ell_{ab}(t)))^++2\eta$.
\begin{align*}
\Pr(\text{some }\ell_{aa^\star}\text{ fails})&\le(K-1)\tfrac{\delta}{K-1}=\delta
&&\why{union}\\
r(a)=\mu_{a^\star}-\mu_a&\le\big(1-2\ell_{aa^\star}(t)\big)^++2\eta\le\max_{b\neq a}\big(1-2\ell_{ab}(t)\big)^++2\eta
&&\why{Step 3}\\
r(\widehat\pi_t)&\le\rho_t
&&\why{$\widehat\pi_t$ attains the minimum}\\
\max_j\theta_j(s)-\theta_{\widehat\pi_t}(s)&\le r(\widehat\pi_t)+2\eta\le\rho_t+2\eta\ \ \forall s
&&\why{session model}
\end{align*}
\end{proof}
The implementation evaluates the capitals on a grid $\mathbb G$ of $801$ points. Its report
contains the exact kept set $I_t$, an interval (Step 3) that only shrinks with $t$
(running intersection).
\begin{align*}
\text{if }I_t\cap\mathbb G\neq\emptyset,\quad I_t&\subseteq[\,m_{\min}-\Delta_{\mathbb G},\ m_{\max}+\Delta_{\mathbb G}\,]
&&\why{$I_t$ an interval, its grid neighbors outside it are rejected}\\
\text{if }I_t\cap\mathbb G=\emptyset,\quad I_t&\subseteq I_{t'}\subseteq\text{report at }t'
&&\why{$t'<t$ the last trial with $I_{t'}\cap\mathbb G\neq\emptyset$, the report is kept}
\end{align*}
Here $m_{\min},m_{\max}$ are the extreme kept grid points and $\Delta_{\mathbb G}$ is the grid step.
Since $I_0=[0,1]$ meets $\mathbb G$, $t'$ exists and the report is never empty.
The radius uses the report's lower end. This end is at most $\ell_{ab}(t)$, so Step 4
still holds. If $I_t\neq\emptyset$ then $\inf I_t=\ell_{ab}(t)$, because the
$\mathcal K^-$ constraint keeps a lower interval and so cuts $I_t$ only from above.
If $I_t=\emptyset$ the report is that of $t'$. Its lower end is at most
$\ell_{ab}(t')\le\ell_{ab}(t)$, as $\ell_{ab}$ never decreases.

\section{Further results}
\label{app:moretheory}

This section gives two further results. One concerns
identification from logged data, and one concerns probes that several policies share.

\subsection{Overlap is sufficient, not necessary}
\label{app:support}

Overlap means that the data reach every history a policy can reach. It
identifies every policy's value, but the decision can be identified without it.

A world is an initial law $p_0$ and kernels $p_{t+1}(\cdot\mid h_t,u_t)$, $t\in\{0,\dots,H-1\}$, over a
horizon $H$, with the history $h_t=(s_0,u_0,\dots,s_t)$ of states $s$ and actions $u$, and $\cM$ holds every such family.
In this section $h_t$, $s$ and $u$ denote histories, states and actions. A
policy $\sigma$ is a family of known kernels $\sigma_t(\cdot\mid h_t)$, and $P^\sigma$ is the law
of $h_H$. The probes in $\cB$ run behaviors $\varpi_\ell$, $\ell\in\{1,\dots,M\}$,
and the law of the data is $\nu^{\mathrm{data}}_P=\tfrac1M\sum_\ell P^{\varpi_\ell}$. The loss is $J_P(\pi)=-\int f\,\mathrm dP^{\pi}$
for a bounded payoff $f$ of the history. Write $\mu^{\sigma,R}_t$ for the law of $h_t$ under $\sigma$ in a world $R$,
$\lambda^{\sigma,R}_t=\mu^{\sigma,R}_t\otimes\sigma_t$ for that of $(h_t,u_t)$, and
$\lambda^{\mathrm{data}}_t=\tfrac1M\sum_\ell\lambda^{\varpi_\ell,P}_t$ for the data's history-action law.

\Needspace{5\baselineskip}
\begin{proposition}[Overlap identifies every value]
\label{prop:overlap}
If the state space has two or more points, then
$J_Q(\pi)=J_P(\pi)$ for all bounded $f$ and all $Q\in\cF_{\cB}(P)$ if and only if
$P^\pi\ll\nu^{\mathrm{data}}_P$.
\end{proposition}

\begin{proof}
($\Leftarrow$) Let $Q\in\cF_{\cB}(P)$, with initial law $p^Q_0$ and kernels $p^Q_{t+1}$. We show $\mu^{\pi,Q}_t=\mu^{\pi,P}_t$ by
induction.
\begin{align*}
\mu^{\pi,Q}_0&=p^Q_0=p_0=\mu^{\pi,P}_0
&&\why{$Q^{\varpi_\ell}=P^{\varpi_\ell}$ reveals the initial law}\\
\lambda^{\varpi_\ell,P}_t\otimes p^Q_{t+1}&=\lambda^{\varpi_\ell,P}_t\otimes p_{t+1}\ \ \forall\ell
&&\why{$Q^{\varpi_\ell}=P^{\varpi_\ell}$}\\
p^Q_{t+1}(\cdot\mid h,u)&=p_{t+1}(\cdot\mid h,u)\ \ \lambda^{\mathrm{data}}_t\text{-a.e.}
&&\why{disintegration}\\
\lambda^{\pi,Q}_t=\lambda^{\pi,P}_t&\ll\lambda^{\mathrm{data}}_t
&&\why{induction, $P^\pi\ll\nu^{\mathrm{data}}_P$ passes to marginals}\\
\mu^{\pi,Q}_{t+1}=\lambda^{\pi,P}_t\otimes p^Q_{t+1}&=\lambda^{\pi,P}_t\otimes p_{t+1}=\mu^{\pi,P}_{t+1}
&&\why{the two lines above}
\end{align*}
At $t=H$, $Q^\pi=P^\pi$, so $J_Q(\pi)=J_P(\pi)$ for every $f$.

($\Rightarrow$) Suppose $P^\pi\not\ll\nu^{\mathrm{data}}_P$, and let $k\in\{1,\dots,H\}$ be the
first time with $\mu^{\pi,P}_k\not\ll\tfrac1M\sum_\ell\mu^{\varpi_\ell,P}_k$. Fix a state $s'$.
\begin{align*}
\lambda^{\pi,P}_{k-1}\ll\lambda^{\mathrm{data}}_{k-1}&\Rightarrow\mu^{\pi,P}_k=\lambda^{\pi,P}_{k-1}\otimes p_k\ll\lambda^{\mathrm{data}}_{k-1}\otimes p_k
&&\why{same kernel}\\
\lambda^{\pi,P}_{k-1}(D)&>0=\lambda^{\mathrm{data}}_{k-1}(D)\ \ \text{for some }D
&&\why{contradiction with the choice of $k$}\\
D'&=\{(h,u)\in D\ \big|\ p_k(\{s'\}\mid h,u)\le\tfrac12\},\ \ \lambda^{\pi,P}_{k-1}(D')>0
&&\why{else replace $s'$ by any other state}\\
p^Q_k(\{s'\}\mid h,u)&=1\ \text{on }D',\ Q=P\text{ elsewhere}\ \Rightarrow\ Q\in\cF_{\cB}(P)
&&\why{behaviors reach $D'$ with probability $0$}\\
f&=\mathbf 1\{(h_{k-1},u_{k-1})\in D',\,s_k=s'\}
&&\why{bounded payoff}\\
J_P(\pi)-J_Q(\pi)&=\textstyle\int_{D'}\big(1-p_k(\{s'\}\mid h,u)\big)\,\mathrm d\lambda^{\pi,P}_{k-1}\ge\tfrac12\lambda^{\pi,P}_{k-1}(D')>0
&&\why{definition of $f$ and $Q$}
\end{align*}
\end{proof}

\begin{corollary}
\label{cor:overlap}
Overlap for every policy implies $\rhoD(\cF_{\cB}(P))=0$. Yet for
$\varepsilon>0$, $\rhoD(\cF_{\cB}(P))\le\varepsilon$ can hold with $P^\pi\not\ll\nu^{\mathrm{data}}_P$
for every $\pi$.
\end{corollary}

\begin{proof}
If every $P^\pi\ll\nu^{\mathrm{data}}_P$, all losses agree on the fiber, so
$\rhoD=\min_\pi r_P(\pi)=0$. For the converse, write $\cF=\cF_{\cB}(P)$ and take $H=1$, actions $\{1,2,3\}$, outcome
$y\in\{0,1\}$ and data from a behavior that always plays $1$, whose success rate is $1$.
Policy $\pi_1$ plays $1$ with probability $1-\varepsilon$ and $3$ with probability $\varepsilon$, and $\pi_2$ plays $2$.
\begin{align*}
\Pr_Q(y=1\mid u=1)&=1\ \ \forall Q\in\cF
&&\why{identified by the data}\\
\Pr_Q(y=1\mid\pi_1)&\ge1-\varepsilon,\quad\Pr_Q(y=1\mid\pi_2)\le1
&&\why{$\pi_1$ plays $1$ with probability $1-\varepsilon$}\\
r_Q(\pi_1)&\le\varepsilon\ \ \forall Q\in\cF\ \Rightarrow\ \rhoD(\cF)\le\varepsilon
&&\why{Lemma~\ref{lem:common}(i)}
\end{align*}
Neither $\pi_1$ (action $3$) nor $\pi_2$ (action $2$) is covered.
\end{proof}

\Needspace{8\baselineskip}
\subsection{Shared probes can cost less than evaluating policies separately}
\label{app:shared}

\begin{proposition}[Separation]
\label{prop:shared}
Let $\psi\in\mathbb R^{d}$, $d\le K$, be a latent parameter of dimension $d$. Policy
$i\in\{1,\dots,K\}$ has value $\xi_i=\langle\chi_i,\psi\rangle$ with a known loading
vector $\|\chi_i\|_1\le1$. The best value $\xi_a$ is at least $\Delta>0$ above every other
($\Delta_i=\xi_a-\xi_i$). Costs are unit and the noise is Gaussian with variance $\sigma^2$. (1) An algorithm that runs only
policy probes ($\mathcal N(\xi_i,\sigma^2)$) and identifies the best policy with probability
$\ge1-\delta$ on every $K$-armed Gaussian bandit, $\delta<\nicefrac12$ (so it cannot use
the shared structure), uses in
expectation at least $\sum_{i\neq a}2\sigma^2\kl(1-\delta,\delta)/\Delta_i^2$
probes. (2) Shared probes ($\mathcal N(\psi_\ell,\sigma^2)$ for coordinate $\ell\in\{1,\dots,d\}$) identify it with probability
$\ge1-\delta$ with $d\lceil32\sigma^2\log(2d/\delta)/\Delta^2\rceil$ probes.
\end{proposition}

\begin{proof}
(1) Fix $i\neq a$ and $\gamma>0$, and let $Q_i$ equal the truth except $\xi'_i=\xi_a+\gamma$. Let $N_i$ count the
probes of policy $i$ and $\tau$ all probes.
\begin{align*}
\Pr_{Q_i}(\text{out}=a)&\le\delta,\quad\Pr(\text{out}=a)\ge1-\delta
&&\why{correctness, $i$ is best in $Q_i$}\\
\mathbb E[N_i]\,\frac{(\Delta_i+\gamma)^2}{2\sigma^2}&\ge\kl(1-\delta,\delta)
&&\why{change of measure, only probe $i$ differs}\\
\mathbb E[\tau]&\ge\textstyle\sum_{i\neq a}\frac{2\sigma^2\kl(1-\delta,\delta)}{\Delta_i^2}
&&\why{$\gamma\downarrow0$, sum over $i$}
\end{align*}
With $\kl(1-\delta,\delta)\ge\log\frac1{2.4\delta}$ \citep{kcg2016} and
$\Delta_i\le c\Delta$ for a constant $c\ge1$, this is $\Omega(K\sigma^2\log(1/\delta)/(c^2\Delta^2))$.

(2) Run each coordinate's probe $n=\lceil32\sigma^2\log(2d/\delta)/\Delta^2\rceil$ times, and let $\widehat\psi_\ell$ be its mean and $\widehat\xi_i=\langle\chi_i,\widehat\psi\rangle$.
\begin{align*}
\Pr\big(|\widehat\psi_\ell-\psi_\ell|>\Delta/4\big)&\le2e^{-n\Delta^2/(32\sigma^2)}\le\delta/d
&&\why{Gaussian tail, choice of $n$}\\
\Pr\big(\|\widehat\psi-\psi\|_\infty\le\Delta/4\big)&\ge1-\delta
&&\why{union over $d$}\\
|\widehat\xi_i-\xi_i|&\le\|\chi_i\|_1\|\widehat\psi-\psi\|_\infty\le\Delta/4
&&\why{Hölder}\\
\widehat\xi_i\le\xi_i+\tfrac\Delta4\le\xi_a-\tfrac34\Delta&<\xi_a-\tfrac\Delta4\le\widehat\xi_a\ \ \forall i\neq a
&&\why{gap $\ge\Delta$}
\end{align*}
\end{proof}
For fixed $\delta<\nicefrac12$, $\log(2d/\delta)\le(1+\log(2d)/\log2)\log(1/\delta)$.
If also $\Delta^2\le32\sigma^2\log(2d/\delta)$, the ceiling in (2) at most doubles the
count and the ratio of the two costs is $\Omega(K/(c^2d\log(2d)))$. This ratio is the cost of ignoring the
shared mechanism, since (1) binds algorithms that must be correct on every $K$-armed bandit
and (2) uses the known structure. It is not a separation between probe types for an
algorithm that knows the structure. If the $\chi_i$ include every coordinate vector, policy probes
can do what (2) does.

\section{Procedures as run}
\label{app:algo}

\paragraph{Details of Section~\ref{sec:drive}.}
The anytime threshold $\beta_{ij}(t)$ adds to $\log((K-1)/\delta)$ a
Jeffreys-mixture penalty for each of the two policies \citep{gk2016}. Each
penalty grows like half the logarithm of that policy's trial count, and the
threshold controls error uniformly over time (Lemmas~\ref{lem:mixture} and~\ref{lem:pair}). Each box
interval $[L_i(t),U_i(t)]$ holds the rates $x$ with
$n_i(t)\kl(\widehat\theta_i(t),x)\le\beta_i(t)$, for a per-policy threshold
$\beta_i(t)$ built like $\beta_{ij}(t)$ at level $\delta/K$ \eqref{eq:betamix}.
$L_i(t)$ is the lower confidence limit and $U_i(t)$ the upper limit for
policy $i$. The empirical leader $a_t$ guides testing but need not be the
deployed policy $\widehat\pi_t$. DRIVE breaks selection ties by the smallest policy index. The design's counts are real-valued, and physical trial
counts are integers. DRIVE therefore tracks the design one trial at a time. In share tracking DRIVE tests the policy whose share of the
robot time spent so far falls furthest below its target
$w_i^\star=c_in_i^\star/\sum_jc_jn_j^\star$. Scaling every count by one factor
scales each constraint of \eqref{eq:pairdesign} by that factor, so the target
shares do not depend on the threshold (Lemma~\ref{lem:design}(iii)). When some
policy has fewer than $t^{2/3}/K$ trials, DRIVE tests the least-sampled policy
instead. This \emph{forced exploration} makes the estimates converge. Steering
sets the working tolerance
$\varepsilon_t=\min(\bar\varepsilon,\max(\varepsilon,\rho_t-h))$, where $h>0$ is the step
and $\bar\varepsilon$ is the cap. It tracks target counts while $\varepsilon_t>\varepsilon$.
These counts scale with the threshold $\bar\beta_t$, so unlike the target shares
they depend on $\delta$.

\paragraph{DRIVE.} (1) Run every policy twice before the first bound, the warm-up of Algorithm~\ref{alg:drive} with $n_{\mathrm{init}}=2$. (2) Evaluate
\eqref{eq:pairrho} with every threshold rounded up. This gives the reported $\rho_t$, which is at least $\bar\rho_t$ up to the solver error of App.~\ref{app:sets}. Stop if $\rho_t\le\varepsilon$. (3) If
$\min_an_a<t^{2/3}/K$, run the least-sampled policy. (4) Else run
$\argmax_a(w^\star_a-c_an_a/\sum_bc_bn_b)$, with $w^\star$ the cost shares of
\eqref{eq:pairdesign} for the leader at the current estimates and threshold
$\bar\beta$, recomputed after every trial. Tracking counts, $\argmax_a(n^\star_a-n_a)$,
instead costs $8.9\%$ more at $\varepsilon=0.10$ and $7.2\%$ more at
$0.20$ on the 11 nondegenerate tasks ($56.5$ against $61.5$ and $21.7$ against
$23.2$ robot-hours, $p\le2\times10^{-5}$). The reason is that $n^\star$ scales with $\bar\beta$, which
grows with the data, while $w^\star$ does not (Lemma~\ref{lem:design}(iii)).

\paragraph{Steering.} Steps (1)--(3) are DRIVE's. (4) While
$\rho_t-0.02>\varepsilon$, run $\argmax_a(n^\star_a-n_a)$, with $n^\star$ the
design \eqref{eq:pairdesign} for the leader at tolerance
$\min(0.45,\rho_t-0.02)$ and threshold $\bar\beta$, recomputed after every trial.
(5) Else run DRIVE's step (4) at $\varepsilon$. Every rule in
App.~\ref{sec:anytime} stops on DRIVE's pair checks, and its cost at
a tolerance is the robot time when $\rho_t$ first reaches it.

\paragraph{Blocked mode.} The mode runs two blocks of all $K$ policies, then blocks of the
leader (highest $(s_i+\frac12)/(n_i+1)$) and every $b$ with
$1-2\ell_{\mathrm{lead}\,b}+2\eta>\varepsilon$ ($4\eta$ for the per-session bound), each run once in random order.
Every pair in a block updates its sequence. The mode stops at the first block with
$\rho_t\le\varepsilon$, using $\rho_t$ of Theorem~\ref{thm:drift} for long-run regret or
$\rho_t+2\eta$ for regret in any session. No experiment reported here runs this mode.

\paragraph{Baselines.} \emph{Uniform} runs policies in turn. \emph{LUCB} \citep{lucb}
runs the leader and the highest-upper-bound challenger in turn, stopping on the box.
It uses the box bounds at level $\delta/K$ and starts with two trials per policy.
Each change makes it stronger than LUCB as published. As published, KL-LUCB
\citep{kllucb} needs at least $272$ robot-hours at $\varepsilon=0.10$ and $117$ at
$0.20$ on the 12 tasks. LUCB1 \citep{lucb} needs at least $488$ and $274$.
\emph{Track-and-Stop} \citep{gk2016} tracks the lower-bound allocation with unit costs and
$\varepsilon=0$. \emph{System-identification (System-ID) information gain} runs the probe with the largest variance
reduction per cost. \emph{Max world-model (WM) disagreement} runs the probe with the largest world-model
ensemble spread per cost, discounted by samples taken. \emph{Active evaluation}
\citep{activeeval} is our adaptation to policy selection. It runs the probe with the most information about the policy's own rate
under a $\mathrm{Beta}(1+s,1+n-s)$ posterior and stops on the box. On DRIVE's stop it still costs $158$ and $55$ robot-hours at
$\varepsilon=0.10$ and $0.20$, summed over the 12 tasks.
\emph{Cost-blind design tracking} tracks \eqref{eq:design} with $c_q=1$.
\emph{N-SCORE as published} \citep{nscore} runs the multi-policy procedure of
the package released with N-SCORE (nscore 0.1.2), checked after every round. Each round runs
every policy once, every pair runs the package's two-sided betting test at level
$\delta/\binom K2$, and the procedure stops once the empirical leader is
significantly better than every other policy. It has no tolerance, so it
certifies the strictly best policy. Our implementation matches the package's decisions
and p-values on $200$ test sequences. \emph{Our $\varepsilon$-variant of
N-SCORE} shifts its test by $\varepsilon$. For the leader $a$ and each uncertified $b$, it
runs both and multiplies the pair's betting capital $X_{ab}$ by
$1+\lambda(y_a-y_b+\varepsilon)$. Here $y_a,y_b$ are the two outcomes and $0\le\lambda\le1/(2(1-\varepsilon))$
is the bet size, set from past outcomes. Every factor is therefore at least $\nicefrac12$. It certifies $b$ at $X_{ab}\ge K(K-1)/\delta$.
\emph{Top-Two Thompson} sampling (TTTS) \citep{russo2016} picks its posterior-sampled leader with probability $\nicefrac12$,
uses $\mathrm{Beta}(1,1)$ priors and stops on the box. \emph{Successive Elimination}
\citep{evendar2006} samples uniformly over policies the box has not eliminated.
\emph{CO} \citep{cabai} runs the uncertified policy minimizing $\sqrt{\hat c_a}n_a$, with $\hat c_a$ its estimated
cost per trial.
It certifies by the pairwise Chernoff statistic with the tolerance, at
$\log(2Kt/\delta)$, against the current leader only. \emph{CAET} \citep{caet} tracks in counts the allocation of its cost-aware lower
bound with the tolerance added, and stops on its pairwise test shifted by $\varepsilon$.
\emph{EB-TC$\varepsilon$} \citep{ebtc} runs with outcomes mapped to $2Y-1$ and with the function $C_G$ in its stopping threshold replaced by the approximation $x+\log x$ that \citet{ebtc} give. \emph{Top-two upper confidence bound (TTUCB)} \citep{ttucb} takes as leader the
policy with the largest upper confidence bound and as challenger the policy with
the smallest transportation cost to the leader. Its bonus sets both parameters $\alpha$
and $s$ of \citet{ttucb} to $1.2$, and the bonus is halved for outcomes in $[0,1]$. It runs the leader in half of
the trials in which that policy leads. TTUCB-$\varepsilon$ adds $\varepsilon$ to the
challenger's gap, as EB-TC$\varepsilon$ does. The cost-aware Track-and-Stop rule \emph{CTAS} \citep{cabai} runs with
$\varepsilon=0$. It tracks its cost-aware lower-bound allocation
with $t^{2/3}/K$ forced exploration in place of the published $\sqrt t$. It stops on its pairwise generalized likelihood ratio (GLR) test against the
leader at the Track-and-Stop threshold $\log(2t(K-1)/\delta)$ \citep{gk2016}. It therefore certifies the strictly best policy.
\emph{Variance-driven exploration (VarDE)} \citep{luong2026} runs the policy with the largest
$w_i^2\widehat\sigma_i^2/(n_i(n_i+1))$ and stops on the box. Here $w$ is the
softmax of the observed rates at temperature $0.05$, and $\widehat\sigma_i^2$ is
the sample variance floored at $0.01$. \emph{Simple Tracking} \citep{komiyama2026}
runs $\argmax_i(w^{\mathrm{ST}}_it-n_i)$ for its closed-form target allocation $w^{\mathrm{ST}}$ at the
current estimates. \emph{Almost Tracking} \citep{komiyama2026} plans the same
allocation in batches of $2K$ trials. \emph{BoxThird} \citep{hwang2026} runs Box
Thirding. These three anytime rules recommend a policy after every trial but have no
stop at a tolerance, so we stop them on the box at $\varepsilon$.
\emph{AnyRank} \citep{anyrank} ranks the policies with its graphical active sampler
at family-wise error $\delta$. It stops once the empirical leader is decided
against every other policy, so it certifies the strictly best policy. The tables
mark with $^{\ast}$ the rules we adapt to choosing among policies. These are active
evaluation, the three anytime rules and AnyRank.\looseness=-1

\section{Data, protocol and simulated worlds}
\label{app:protocol}

\paragraph{ArmnetBench.} The release (v0.1 \citep{armnetbench}, joined to the
LeRobot v3.0 \citep{lerobot} metadata) holds $3{,}718$ episodes. They are $3{,}118$
trials on SO-101 arms and $600$ teleoperated demonstrations. The trials are of
seven policies. Two are the action-chunking transformer ACT \citep{act} and
Diffusion Policy \citep{dp}. The other five are the vision-language-action models
SmolVLA \citep{smolvla}, $\pi_0$ \citep{pi0}, $\pi_{0.5}$ \citep{pi05},
GR00T~N1.7 \citep{gr00t} and MolmoAct2 \citep{molmoact2}. We
keep the $30$ most recent trials of each cell, a (task, policy) pair. The one
exception is SmolVLA on the ring-insert task, where we keep the first $15$ trials
of the earlier run and the $15$ of the later one. The kept counts match every count the benchmark
publishes, including all $84$ per-cell rates. This leaves $2{,}518$
trials, $30$ per cell ($29$ in two), $25.5$ robot-hours with the benchmark's
$\approx10$\,s reset per trial. We call these trials the \emph{corpus}. A policy's value is its recorded success rate
(\emph{successful} $=1$, \emph{suboptimal} and \emph{failure} $=0$, and scoring
suboptimal as $0.5$ changes no conclusion).

\paragraph{Replay.} A probe draws one of its cell's trials uniformly with
replacement and is charged its duration plus $10$\,s. DRIVE's design uses each cell's mean
charged time as its cost $c_q$. The world is the empirical
distribution of the recorded trials, so its rates, those of the recording days,
are known. A replay is one seeded run, and every method uses the same seeds.
Results average $100$ replays, and $p$-values are paired. On the six
(task, rule) pairs that certify before exhausting the recorded trials in $\ge90\%$ of replays at $\varepsilon=0.30$,
drawing with replacement costs $3.6\%$ more than without (standard deviation $4.7\%$ over the six pairs).\looseness=-1

\paragraph{Baselines and stopping tests.} The baselines are uniform testing
and trial selection by information gain about a system-identification
model or by the disagreement of a tabular world-model ensemble. They also
include the active evaluation of \citet{activeeval} and six published sequential
identification rules, namely LUCB, CO, CAET, EB-TC$\varepsilon$, N-SCORE as
published and Top-Two Thompson sampling \citep{russo2016}, and our
$\varepsilon$-variant of N-SCORE. Successive Elimination
\citep{evendar2006} and Track-and-Stop \citep{gk2016} also run in replay. Summed over
the 12 tasks they need $105$ and at least $148$ robot-hours at $\varepsilon=0.10$. TTUCB runs in replay only. DRIVE and TTUCB stop on DRIVE's pair checks at level
$\delta$. CO, CAET, EB-TC$\varepsilon$ and both N-SCORE rules stop on their own
tests, and every other rule stops on the box
bound at the Jeffreys-mixture threshold, at error level $\alpha_b=\delta/K$ for
each policy $b$. A designed error budget instead fixes levels
$\sum_b\alpha_b\le\delta$ before any trial, from data the replay does not use
(a leave-one-task-out surrogate), to spend $\delta$ where certification is
expensive. The replay's draws are independent of these data, so the levels are fixed in
advance as Lemma~\ref{lem:box} needs. For a rule that reports no regret bound, the certified bound at its stop is $\varepsilon$.

\paragraph{Posterior worlds.} Replay scores rules against the outcomes they
consume. Drawing each cell's rate from its posterior and answering requests with
fresh outcomes removes that link. We draw $100$ worlds per task, with rates from
$\mathrm{Beta}(1+s,1+n-s)$. Outcomes are fresh draws at these rates. Each duration
comes from the cell's recorded durations of the same outcome. With the drawn rates set to the estimates the
pipeline reproduces the replay robot-hours to within $6\%$.

\paragraph{World-model surrogate.} For each task, policy effects are regressed on
the other $11$ tasks against a difficulty covariate from the teleoperated
demonstrations (mean duration). A $24$-member bootstrap over tasks gives the
ensemble. It attains a Pearson correlation of $0.30$ and mean absolute error $0.20$ against the true
rates and picks the best policy on $6$ of $11$ tasks.

\paragraph{Compute.} Replays, certificates and designs run on CPUs. World-model
training and evaluation, the VLM judge and the LIBERO simulations ran on NVIDIA GPUs.
These were A100, H200, L40S, RTX A6000 and RTX 5090 cards. The job files in the code
give each run's hardware request.

\section{Related work}
\label{app:related}
\begin{table}[!htbp]
\centering\small
\caption{\textbf{What DRIVE inherits and what is new}, component by component.}
\label{tab:related}
\renewcommand{\arraystretch}{1.12}
\begin{tabular}{@{}p{0.12\textwidth}p{0.24\textwidth}p{0.19\textwidth}p{0.36\textwidth}@{}}
\toprule
Component & Closest precedent & Inherited & New in DRIVE \\
\midrule
Decision criterion & minimax regret over a partially identified set
\citep{savage1951,manski2000,stoye2012,yata2021,montielolea2025} & the
minimax-regret action over an identified set & evaluating it on the anytime
confidence set of a sequential experiment, which makes its minimax-regret value
a reportable bound $\rho_t$ (Thm.~\ref{thm:1} restates the minimax value for
known outcome laws) \\
Cost limit & change-of-measure lower bounds
\citep{chernoff1959,gk2016,kcg2016,dk2019}, with costs \citep{cabai,caet} & the
change-of-measure argument & a policy-specific, cost-weighted rate
$\GammaA{a}$ for \emph{certifying a fixed policy} at tolerance $\varepsilon$
(Prop.~\ref{prop:lb}(i)) \\
Anytime validity & mixture martingales and confidence sequences
\citep{ville1939,robbins1970,kk2021,hrms2021,wsr2024} & Ville's inequality, the
Jeffreys mixture, the pairwise likelihood-ratio statistic of $\varepsilon$-best-arm
rules \citep{gk2021,ebtc} and the $K-1$ union \citep{gk2016} & inverting that statistic into a bound on the deployed
policy's \emph{regret} reported after every trial, through the concave largest-gap
function (Lemma~\ref{lem:gap}) \\
Allocation & lower-bound tracking by Track-and-Stop and CTAS \citep{gk2016,cabai},
and top-two rules \citep{russo2016,ebtc,ttucb}, whose slack may shrink with time
\citep{ebtc} & share tracking with forced exploration
\citep{cabai}, and the duality between the stop and the characteristic time
(Lemma~\ref{lem:pairdual}) & steering the design by the reported bound,
asymptotically cost-optimal at every tolerance at once when designs are monotone,
where rules that ignore $\delta$ in choosing trials are not (Theorem~\ref{thm:steer}). On ArmnetBench,
allocation saves robot time mainly under the pooled stop \\
Suite certification & per-task identification & per-task bounds & a coupled
suite certificate whose minimum-cost design splits into one allocation per
policy across tasks \\
\bottomrule
\end{tabular}
\end{table}

\paragraph{Decision theory and adaptive experiments.} Prior work studies minimax regret
\citep{savage1951} over partially identified sets \citep{manski2000,stoye2012,yata2021,montielolea2025}.
It also designs adaptive experiments for low simple regret \citep{kasy2021,kato2025} or for
low regret during and after the experiment \citep{qin2024}.
\citet{adusumilli2025} studies sampling and stopping with costs for two treatments. DRIVE
bounds, after every trial and with probability $1-\delta$ over time, the regret of
the policy deployed now, for $K$ policies with heterogeneous costs.

\paragraph{Identification.} Track-and-Stop \citep{gk2016}, CTAS \citep{cabai},
CAET \citep{caet} and the cost-aware dueling rule DCTAS of \citet{gharat2026} control
the error at stopping. \citet{harding2025} trade that error against sampling cost,
and \citet{shrr} bound it under a fixed resource budget. The anytime LUCB rule
AT-LUCB \citep{jun2016} and EB-TC$\varepsilon$ \citep{ebtc} give anytime guarantees,
as do Almost Tracking \citep{komiyama2026}, Box Thirding \citep{hwang2026},
\citet{jourdan2026}, \citet{zhao2023} and \citet{molitor2026}. Their guarantees
concern the error, the simple regret or the set of optimal arms. \citet{cho2025} give
an asymptotic version, valid in the limit of a large minimum sample size. Run on anytime-valid per-policy confidence
sequences, any of these rules can report a regret bound after every trial, as the box radius
\eqref{eq:boxrho} does here. DRIVE's bound inverts the pooled pair statistic
\citep{gk2021}. It is the tighter one when the policies' trial counts are comparable and no success rate is
near $0$ or $1$.

\paragraph{The certificate decides whether allocation matters.} On the box the constraints
$U_b\le L_a+\varepsilon$ separate, so LUCB is nearly optimal and the box costs
$\kappa_\varepsilon\approx1.9$ times the limit on the 11 nondegenerate tasks. By Lemma~\ref{lem:kappa} it never costs
less than the limit. The pooled
set costs the limit (Lemma~\ref{lem:pairdual}), so on it the allocation matters
(App.~\ref{sec:anytime}).

\Sfloatbreak
\paragraph{Proxies and sequential model evaluation.} Language-model evaluation uses judges
with human audits \citep{ao2026} and borrows from earlier models \citep{hsu2026}. Tests by
betting can also choose which data source to sample \citep{sandoval2026}. On robots, SureSim \citep{suresim} and SCAPE
\citep{scape} correct simulated estimates, and \citet{activeeval} and
\citet{anwar2025} choose test configurations. STEP \citep{step} and N-SCORE
\citep{nscore} compare policies in pairs, and AnyRank \citep{anyrank} ranks them
anytime. VarDE \citep{luong2026} allocates trials by weighted variance. DRIVE's certificate uses physical outcomes
only. Table~\ref{tab:related} sets each component against its closest precedent.

\section{Additional experiments}
\label{app:extra}

\subsection{Do benchmarks identify their decisions?}
\label{app:q1full}
A benchmark that ranks policies well may already hold enough evidence to deploy
one. A team would then need no more robot time. Figure~\ref{fig:corpus}(a) shows that ArmnetBench does not, and here we give the full numbers and
a second benchmark.

\paragraph{Setup.} We compute each task's decision radius, Eq.~\eqref{eq:radius}, on all $2{,}518$ recorded ArmnetBench trials. The radius uses
the anytime pair checks at $\delta=0.1$. On these trials it matches the bound $\rho_t$ of Figure~\ref{fig:corpus}(a) to within $10^{-4}$ (App.~\ref{app:sets}). We compare it with the box and with one
guarantee for all twelve decisions at once. On RoboArena \citep{roboarena} we take
the $3{,}480$ double-blind duels in its public archive among its eight
most-evaluated policies ($791$ robot-hours) in $100$ random orders.

\textbf{The policy DRIVE would deploy has the best recorded rate on every task, but the
recorded trials certify few decisions.} The
mean radius is $\rhoD=0.31$, with range $0.09$--$0.43$. The trials certify one
decision at $\varepsilon=0.10$, three at $0.20$ and five at $0.30$.

\textbf{The box misses the one decision that pooled pairs certify at $0.10$.}
The box has a mean radius of $0.40$ and certifies none at $0.10$. Neither
does a guarantee that holds for all twelve decisions at once.

\textbf{The decisions left open are those with small margins.} The seven decisions
left open at $\varepsilon=0.30$ are exactly the nondegenerate ones whose recorded
top-two gap is below $0.2$. That is the smallest margin that $29$--$30$ trials per
policy and task resolve.

\textbf{RoboArena shows the same gap.} Its duels identify the decision at
$\varepsilon=0.20$ in $91$ of the $100$ orders and at $0.10$ in none.

\subsection{How much robot time is needed, and how much does DRIVE save?}
\label{sec:q2}
\suppressfloats[t]
When the recorded trials are not enough, a team must know how much more robot
time a decision takes. It must also know whether choosing trials well reduces
that time. The main text compares DRIVE with the strongest rules, and here we add
the reference baselines, trial counts and correct picks.

\begin{table}[!htbp]
\centering
\caption{\textbf{Robot-hours to certify every ArmnetBench decision} at
$\varepsilon=0.10$, summed over the 12 tasks, $\delta=0.1$, mean $\pm$ standard error
over 100 paired replays. ``Correct'' is the share of task-runs on the 11
nondegenerate tasks that retain the best recorded policy. Rows are reference
baselines (System-ID for system identification, WM for world model), published
rules and DRIVE (Algorithm~\ref{alg:drive} with its pair checks). $^{\dagger}$One task hits the 83 robot-hour
per-task cap in 16 (Uniform), 8 (active evaluation) or all 100 (WM disagreement,
EB-TC$\varepsilon$) replays, so the entry understates it. $^{\ddagger}$Without a
tolerance N-SCORE must prove the strictly best policy, and $352$ of its $1{,}200$
task-runs hit the cap. Our $\varepsilon$-variant shifts its test by $\varepsilon$
and tests the leader against each rival. $^{\ast}$Adapted to choosing among policies.}
\label{tab:main}
\footnotesize\renewcommand{\arraystretch}{0.92}\setlength{\tabcolsep}{3.5pt}
\begin{tabular}{lrrr}
\toprule
Method & robot-h $\downarrow$ & trials $\downarrow$ & correct $\uparrow$ \\
\midrule
Uniform              & $237\pm3^{\dagger}$ & $25{,}598$ & $98.7\%$ \\
System-ID information gain               & $174\pm2$ & $19{,}660$ & $99.5\%$ \\
Max WM disagreement                & $272\pm3^{\dagger}$ & $28{,}101$ & $98.5\%$ \\
\midrule
LUCB \citep{lucb}                    & $90\pm1$ & $10{,}038$ & $98.2\%$ \\
Top-Two Thompson \citep{russo2016}   & $90\pm1$ & $10{,}422$ & $99.4\%$ \\
EB-TC$\varepsilon$ \citep{ebtc}     & $186\pm1^{\dagger}$ & $17{,}581$ & $99.0\%$ \\
CO \citep{cabai}                     & $89\pm1$ & $9{,}852$ & $98.5\%$ \\
CAET \citep{caet}                   & $115\pm1$ & $12{,}372$ & $98.5\%$ \\
N-SCORE as published \citep{nscore} & $491\pm5^{\ddagger}$ & $51{,}703$ & $98.7\%$ \\
N-SCORE, our $\varepsilon$-variant   & $96\pm2$ & $10{,}562$ & $98.5\%$ \\
Active eval.$^{\ast}$ \citep{activeeval} & $232\pm3^{\dagger}$ & $25{,}230$ & $99.0\%$ \\
\midrule
\textbf{DRIVE} (ours)                & $\mathbf{64\pm1}$ & $7{,}178$ & $98.6\%$ \\
\bottomrule
\end{tabular}
\end{table}

\paragraph{Setup.} We \emph{replay} ArmnetBench. A requested trial reveals one
recorded outcome of that policy and costs its recorded robot time. A policy's
value is its recorded success rate, so replay certifies decisions about the
success rates on the recording days. On hardware whose success shifts between
sessions, the version to run is DRIVE's blocked mode, which tests the policies
together in each session (App.~\ref{app:driftproofs}). Every rule runs at
$\delta=0.1$ over 100 replays shared by all rules. Significance tests are paired,
over tasks or over replays, and $\pm$ in tables is the standard error over
replays. CO and CAET stop on their published tests shifted by $\varepsilon$.
N-SCORE as published and EB-TC$\varepsilon$ stop on their own tests. Our
$\varepsilon$-variant of N-SCORE stops on its test shifted by $\varepsilon$. LUCB,
Top-Two Thompson, active evaluation and the reference baselines stop on the box. App.~\ref{app:protocol} gives the policies, the replay
protocol, the baselines and their stopping tests.

\Sfloatbreak
\textbf{Choosing trials where they can change the decision cuts robot time by
almost three quarters.} Table~\ref{tab:main} shows that DRIVE needs $64$
robot-hours at $\varepsilon=0.10$, where uniform testing needs at least
$237$ ($-73\%$). DRIVE is cheaper than uniform testing on 11 of the 12 tasks (Wilcoxon
$p=0.001$). The
other reference baselines and the 2026 active evaluation of \citet{activeeval}
need $174$--$272$.

\textbf{DRIVE is also cheaper than every published identification rule, on every
nondegenerate task.} Table~\ref{tab:main} shows that its 12-task total is the
lowest of all rules. It is cheaper than each published rule on all 11
nondegenerate tasks (Wilcoxon $p=0.001$ for each). Summed over those 11 tasks it
is cheaper by $26.7\%$ than CO, $28.0\%$ than LUCB, $32\%$ than Top-Two Thompson,
$39\%$ than CAET, $45\%$ than EB-TC$\varepsilon$ and $86\%$ than N-SCORE as
published. It is $33\%$ cheaper than our $\varepsilon$-variant of N-SCORE. N-SCORE
as published has no tolerance. It must prove the strictly best policy, so on
near-tie tasks it runs to the cap.

\textbf{Every rule keeps the best recorded policy almost always.}
Table~\ref{tab:main} shows that each rule keeps it in $98.2$--$99.5\%$ of the
nondegenerate task-runs.

\textbf{The saving holds on outcomes generated for the test.} Replay reuses the
outcomes that define each task's truth, so a saving could reflect the corpus's
particular estimates. In $100$ posterior worlds per task, drawn as in
App.~\ref{app:protocol}, DRIVE costs $66.7$ robot-hours over the 12 tasks at
$\varepsilon=0.10$. That is $27.7\%$ below CO's $92.3$, $29.3\%$ below LUCB's
$94.4$, $35.2\%$ below Top-Two Thompson's $103.0$, $34.9\%$ below our N-SCORE
variant's $102.5$ and $74.7\%$ below uniform testing's $263.5$. N-SCORE as
published needs at least $487.9$, so DRIVE uses at least $86.3\%$ less. Published N-SCORE reaches the cap in $399$ of
its $1{,}200$ runs. DRIVE is cheaper in all $100$ worlds against each rule. At $0.20$ it is
$32.8$--$49.5\%$ cheaper than CO, LUCB, Top-Two Thompson and the variant. None of
the $15{,}600$ runs violates its bound.

\subsection{Can one campaign cost little at every tolerance?}
\label{sec:anytime}
\label{app:anytime}
\suppressfloats[t]
A team that stops where its budget runs out needs the robot time at which
each tolerance is reached. One campaign that costs little at every tolerance serves any
budget. We test whether steering DRIVE by its bound gives such a campaign.

\begin{table}[!htbp]
\centering
\caption{\textbf{One campaign, every tolerance.} Robot-hours until the regret
bound first reaches each tolerance, summed over the 11 nondegenerate
ArmnetBench tasks, mean over 100 paired replays (s.e.\ $\le1.0$),
$\delta=0.1$. All four rows repeat Table~\ref{tab:tol}. Every rule stops on DRIVE's pair checks, and ``for
$r$'' marks a rule designed for tolerance $r$. TTUCB is the top-two rule whose leader has the largest upper
confidence bound (UCB) \citep{ttucb}.}
\label{tab:anytime}
\footnotesize\setlength{\tabcolsep}{3.5pt}
\begin{tabular}{lrrrrr}
\toprule
rule & $0.30$ & $0.25$ & $0.20$ & $0.15$ & $0.10$ \\
\midrule
EB-TC$\varepsilon$ for $0.10$ & 14.8 & 19.6 & 25.9 & 35.4 & 57.5 \\
TTUCB & 12.4 & 16.6 & 23.5 & 35.2 & 60.1 \\
DRIVE, fixed target for $0.10$ & 16.2 & 21.4 & 29.0 & 38.6 & 56.5 \\
\textbf{DRIVE, steered} & \textbf{11.3} & \textbf{14.9} & \textbf{21.2} & \textbf{32.0} & \textbf{55.1} \\
\bottomrule
\end{tabular}
\end{table}
\begin{table}[!htbp]
\centering
\caption{\textbf{Robot-hours until the regret bound first reaches each
tolerance on LIBERO} (50 paired replays without replacement). One steered run on
LIBERO-Goal exhausts a policy's trials before $0.10$. That cell holds its cost up to
that point and is marked $\geq$ as a lower bound.}
\label{tab:anytimelibero}
\footnotesize\setlength{\tabcolsep}{5pt}
\begin{tabular}{lrrrrrr}
\toprule
 & \multicolumn{3}{c}{LIBERO-10} & \multicolumn{3}{c}{LIBERO-Goal} \\
\cmidrule(lr){2-4}\cmidrule(lr){5-7}
rule & $0.30$ & $0.20$ & $0.10$ & $0.30$ & $0.20$ & $0.10$ \\
\midrule
EB-TC$\varepsilon$ for $0.10$ & 2.95 & 5.01 & 11.56 & 2.27 & 4.10 & 12.00 \\
TTUCB & 3.24 & 5.60 & 13.13 & 2.55 & 4.81 & 14.04 \\
\textbf{DRIVE, steered} & 2.12 & 4.05 & 10.27 & 1.50 & 2.97 & $\geq$9.66 \\
\bottomrule
\end{tabular}
\end{table}
\begin{table}[!htbp]
\centering
\caption{\textbf{Asymptotic cost of a fixed allocation against the optimum at
each tolerance}, $\log(1/\delta)/\Gamma_{r,a^\star}(w)$ over $\log(1/\delta)/\Gamma^\star_{r,a^\star}$
as $\delta\to0$, summed over the 11 nondegenerate tasks at their recorded rates.}
\label{tab:excess}
\footnotesize\setlength{\tabcolsep}{5pt}
\begin{tabular}{lrrrrr}
\toprule
allocation & $0.30$ & $0.25$ & $0.20$ & $0.15$ & $0.10$ \\
\midrule
design for $0.10$ & 1.86 & 1.74 & 1.56 & 1.32 & 1.00 \\
design for $0.20$ & 1.23 & 1.13 & 1.00 & 1.05 & 1.11 \\
limit of TTUCB-$\varepsilon$ for $0.10$ & 1.73 & 1.66 & 1.52 & 1.32 & 1.09 \\
limit of TTUCB & 6.69 & 7.11 & 6.80 & 5.99 & 4.73 \\
design for exact identification & 8.44 & 8.49 & 7.92 & 6.82 & 5.26 \\
\bottomrule
\end{tabular}
\end{table}

\paragraph{Setup.} Every rule stops on DRIVE's pair checks at $\delta=0.1$, so
only the choice of trials differs. We record when the regret bound first reaches
each tolerance in one campaign. ArmnetBench uses its 11 nondegenerate tasks and
100 paired replays. LIBERO uses 50 paired replays without replacement. These replays
measure cost. On LIBERO each cell's inventory of recorded trials is an independent sample
from the simulator. Drawn in an order fixed before the campaign, it gives independent trials
at the simulator's rates until it runs out. The rules also read each cell's mean trial time
over its inventory.
App.~\ref{app:libero} checks coverage on such inventories against held-out
truth sets. We set the
step $h=0.02$, the cap $\bar\varepsilon=0.45$ and the switch from counts to shares
on ArmnetBench replay, so LIBERO is a held-out check. A fixed allocation $w$ costs
$\log(1/\delta)/\Gamma_{r,a^\star}(w)$ at tolerance $r$ in the limit (App.~\ref{app:anyopt}).
We compare that cost with the optimum at the recorded rates.

\Sfloatbreak
\textbf{One steered campaign has the lowest mean cost at every tolerance of
Table~\ref{tab:anytime}.} Table~\ref{tab:anytime} shows that at $0.10$ steered DRIVE matches or beats the two rules
built for that tolerance. It is cheaper at
every other tolerance, by up to $30\%$. It reaches a bound of $0.30$ after $11.3$
robot-hours, $30\%$ below fixed-target DRIVE. At $0.10$ it has the lowest mean of the
four rules, $55.1$ robot-hours. On DRIVE's pair checks EB-TC$\varepsilon$'s
choice of trials costs within $2\%$ of fixed-target DRIVE's at $\varepsilon=0.10$.
DRIVE's margin over EB-TC$\varepsilon$ in Table~\ref{tab:main} therefore comes from
EB-TC$\varepsilon$'s stopping test.

\textbf{The saving over TTUCB holds across tasks.} Against TTUCB steered DRIVE
saves $9.1\%$, $9.8\%$ and $8.3\%$ at $0.30$, $0.20$ and $0.10$. Resampling the 11
tasks gives $95\%$ intervals of $[5.1,12.4]$, $[5.4,13.6]$ and $[5.8,9.9]$. Against
fixed-target DRIVE it ties at $0.10$ ($2.5\%$, $[-1.0,4.7]$). On all 12 tasks it
saves $10$--$13\%$ against TTUCB at every tolerance.

\Sfloatbreak
\textbf{The steering settings carry over to LIBERO.} Table~\ref{tab:anytimelibero}
shows that steered DRIVE is $11$--$41\%$ cheaper than EB-TC$\varepsilon$ and TTUCB at
every tolerance on LIBERO-10 and at $0.30$ and $0.20$ on LIBERO-Goal. At $\varepsilon=0.10$ on
LIBERO-Goal one of steered DRIVE's $50$ runs exhausts a policy's recorded trials. There DRIVE's mean is at least $9.66$ robot-hours,
against $12.00$ and $14.04$. On LIBERO most leaders succeed almost always, and the designs barely
move with the tolerance.

\Sfloatbreak
\textbf{A fixed allocation costs more when the target tolerance differs from the one used to design it.} Table~\ref{tab:excess} shows that a design for $0.10$ costs $1.86$
times the optimum at $0.30$. A design for $0.20$ costs $1.11$ times it at $0.10$.
In the limit $\delta\to0$, the best single allocation for a task costs $3$--$21\%$
more than the optimum
somewhere in $[0.10,0.30]$ (median $9\%$). TTUCB's limit, built for exact
identification and blind to cost, costs $4.7$--$7.1$ times the optimum. At
$\delta=0.1$ its campaigns are far from that limit.

\textbf{The measurements are consistent with Theorem~\ref{thm:steer}.} EB-TC$\varepsilon$ and
TTUCB choose trials without $\delta$. Each rule designed for one tolerance is among
the cheapest there and costs more elsewhere. This is consistent with the theorem's converse part.
The design path is monotone on a grid of step $0.005$ over $[0.10,0.45]$ on all 11 ArmnetBench and 15 LIBERO
tasks, to within $10^{-7}$ of a task's cost. Of these 26 tasks, 24 have the unique
best policy the theorem assumes. A grid check cannot establish the monotonicity in (A6) between grid points.

\textbf{First correcting count deficits and then tracking cost shares is the cheapest of the three variants.} On ArmnetBench, steering by count deficits and then tracking shares at
$\varepsilon$ is cheaper at every tolerance, by $1$--$4\%$, than steering by shares
toward the design for $0.8\rho_t$. Tracking count deficits down to $\varepsilon$ costs
$10.5\%$ more at $0.10$ ($20$ replays), the price of count tracking at a fixed
tolerance (App.~\ref{app:algo}).

\subsection{The corpus radius under other confidence sets}
\label{app:sens}
\suppressfloats[t]
The corpus result of the main text depends on the confidence set. A wider valid
set certifies less. A set that ignores adaptive collection can certify more than
adaptively collected evidence supports.

\begin{table}[!htbp]
\centering\small
\caption{\textbf{Decision radius} of the benchmark's \emph{entire} corpus under
different confidence constructions, $\delta=0.1$. Only the first seven rows are
valid for adaptively collected data. The last is the clipped Wald interval
$\hat p\pm1.645\sqrt{\hat p(1-\hat p)/n}$, with $\hat p$ a cell's success rate over its $n$ trials.
The seventh row differs from the per-policy box only in its closed-form threshold.}
\label{tab:sens}
\resizebox{\linewidth}{!}{%
\begin{tabular}{lccc}
\toprule
Confidence construction & mean $\rhoD$ & min $\rhoD$ & certified at $\varepsilon=.05/.10/.20/.30$ \\
\midrule
Pooled-pair mixture, union over the $K-1$ pairs of the best policy (DRIVE, main text) & $0.309$ & $0.088$ & $0/1/3/5$ \\
Pooled-pair mixture, union over all $\binom72$ pairs & $0.344$ & $0.127$ & $0/0/2/4$ \\
Pooled-pair mixture ($K-1$ pairs), union over all $12$ tasks (simultaneous) & $0.375$ & $0.162$ & $0/0/2/3$ \\
Per-policy box (mixture KL), union $K=7$  & $0.399$ & $0.195$ & $0/0/1/4$ \\
Mixture KL, union all $84$ cells                & $0.489$ & $0.259$ & $0/0/0/1$ \\
Betting confidence sequence \citep{wsr2024}, union $K=7$ & $0.351$ & $0.090$ & $0/1/2/4$ \\
KL box, approximate threshold \citep{kk2021}, union $K=7$ & $0.685$ & $0.434$ & $0/0/0/0$ \\
\midrule
Fixed-sample KL, union over $K=7$        & $0.309$ & $0.102$ & $0/0/4/4$ \\
Fixed-sample KL, no union                & $0.192$ & $0.000$ & $2/4/5/10$ \\
Fixed-sample KL, $\delta=0.32$           & $0.114$ & $0.000$ & $4/5/10/12$ \\
Normal approximation, $90\%$, no union   & $0.126$ & $0.000$ & $4/5/9/12$ \\
\bottomrule
\end{tabular}}
\end{table}

\paragraph{Setup.} We recompute each task's decision radius on all recorded
ArmnetBench trials under eleven confidence sets. Ten use $\delta=0.1$ and one uses $\delta=0.32$. The first seven
are valid for adaptively collected data. The last four are fixed-sample intervals
and a normal approximation. We also predict the robot time each set needs to
certify all twelve decisions, summed over tasks. For DRIVE's set the prediction is
$\bar\beta_t/\GammaA{a^\star}$ at the recorded rates, with $\bar\beta_t$ taken where
every policy has $40$ trials.

\Sfloatbreak
\textbf{No valid set certifies more than one decision at $\varepsilon=0.10$.}
Table~\ref{tab:sens} shows that no anytime-valid set certifies more decisions than
DRIVE's at any tolerance. On this dataset, DRIVE's anytime-valid bound has the same average radius as the fixed-sample KL bound. Its
mean of $0.309$ equals that of the fixed-sample KL interval with a union over $K=7$, which is valid only for a
corpus of fixed size. The box and the betting sequence \citep{wsr2024} are within
$30\%$ of it. The closed-form approximation of the threshold of \citet{kk2021} raises
the threshold from $6.2$ to $17.1$ at $n=30$ and the box's mean radius from $0.399$ to $0.685$. The betting sequence's
interval depends on outcome order, and the policy its radius picks differs from the empirical
best on two tasks (true regrets $0.10$ and $0.03$, both within its radius). We
therefore use the mixture.

\textbf{Under each valid set with a prediction, certifying all twelve decisions at
$\varepsilon\le0.10$ needs at least twice the corpus.} Under DRIVE's set, which Figure~\ref{fig:corpus}(b) plots, the prediction is $111.1$, $56.3$ and $25.5$ robot-hours at
$\varepsilon=0.05$, $0.10$ and $0.20$. That is $4.35$, $2.20$ and $1.00$ times the
corpus. The box needs $148$/$75$/$34$, the approximate threshold of \citet{kk2021}
$405$/$206$/$93$ and the fixed-sample interval $100$/$51$/$23$. The recorded time
suffices only at $\varepsilon\ge0.20$, and only if spent as designed.

\subsection{Decision uncertainty falls before world uncertainty}
\label{app:dvw}
A decision can be settled while the success rates stay uncertain, because every
plausible world may share one best policy. A rule that stops once the decision is
settled saves the trials that would estimate the rates precisely. We test whether DRIVE
stops this way.

\paragraph{Setup.} Along DRIVE's runs on the 12 tasks, over $20$ replays, we track
the decision radius $\rhoD$ and the total width $\sum_a(U_a-L_a)$ of the per-policy
intervals.

\textbf{DRIVE settles the decision long before it estimates the success rates precisely.}
Between $0.09$ and $16.7$ robot-hours per task the radius falls to $3\%$ of its start. Over
the same span the total width falls only to $22\%$. On the box the two fall to $4\%$
and $24\%$.

\subsection{The cost of certainty, and theory against replay}
\label{app:regret}
\suppressfloats[t]
\begin{figure}[!htbp]
\centering
\includegraphics[width=0.625\textwidth]{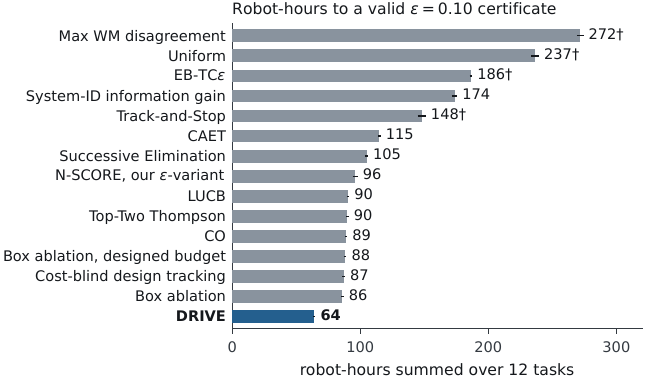}
\caption{\textbf{Robot time by rule.} Robot-hours to a
valid $\varepsilon=0.10$ certificate summed over the 12 tasks. Bars are means over
100 replays and whiskers are standard errors. $\dagger$ marks a total with at least
one task at the $83$ robot-hour per-task cap, so it understates the cost.}
\label{fig:budget}
\end{figure}
\begin{figure}[!htbp]
\centering
\includegraphics[width=0.68\textwidth]{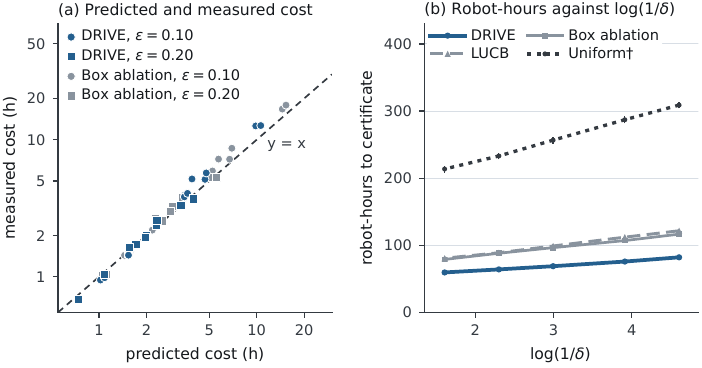}
\caption{\textbf{Theory against replay.} The box ablation tracks the design on the
per-policy box. (a) Predicted against measured robot-hours for DRIVE and the box
ablation, one point per nondegenerate task in each series. DRIVE's prediction is the cost of its pair design
\eqref{eq:pairdesign} at the threshold $\bar\beta$ of 40 trials per policy. The
ablation's is $\beta\Cbox$ \eqref{eq:design}, with $\beta$ also at 40 trials per policy. Measured cost is the mean over 100
replays. (b) Robot-hours to an $\varepsilon=0.10$ certificate summed over the 12
tasks against $\log(1/\delta)$. Points are means over 20 replays with standard-error
bars. $\dagger$ marks totals that include capped runs, which understate the cost.}
\label{fig:theory}
\end{figure}

A team that deploys a policy must judge how much robot time a guarantee is worth.
We price each
tolerance in robot time and test the cost theory task by task.

\paragraph{Setup.} Steered DRIVE runs one campaign toward $0.10$ on all 12 tasks
over 100 replays, and we record when its bound first reaches each tolerance. The theory predicts DRIVE's cost on each task as the cost
of its pair design \eqref{eq:pairdesign} at the threshold of $40$ trials per
policy. The box ablation tracks the same kind of design on the per-policy box.

\Sfloatbreak
\textbf{DRIVE needs less robot time than the variants that track a design on the
box.} Figure~\ref{fig:budget} shows that DRIVE needs $64$ robot-hours to certify all
12 decisions at $\varepsilon=0.10$. The three box variants need $86$ to $88$, and CO
needs $89$. DRIVE is the lowest of the fifteen rules the figure plots.

\textbf{On average, steered DRIVE certifies all twelve decisions at
$\varepsilon=0.20$ with less robot time than ArmnetBench recorded.} Steered DRIVE's bound reaches $0.30$ on all 12 tasks after
$13.4$ robot-hours on average, $0.20$ after $24.6$ and $0.10$ after $62.8$. The
benchmark recorded $25.5$ robot-hours, and the recorded trials certify three of its twelve
decisions at $0.20$. Fixed-target DRIVE at $0.10$ reaches the same bounds after
$18.3$, $32.4$ and $64.2$ robot-hours. No steered run ends on a policy more than
$0.10$ below the best.

\Sfloatbreak
\textbf{The cost theory predicts DRIVE's robot time task by task.}
Figure~\ref{fig:theory}(a) shows that predicted and measured cost agree task by
task. For DRIVE the Spearman correlations over the 11 nondegenerate tasks are
$0.99$ and $1.00$, and the median overshoots are $1.12\times$ and $1.00\times$ at
$\varepsilon=0.10$ and $0.20$. Figure~\ref{fig:theory}(b) shows that cost grows
linearly in $\log(1/\delta)$, the rate both Proposition~\ref{prop:lb} and
Theorem~\ref{prop:ub} predict.

\subsection{Do the regret bounds hold?}
\label{app:calib}
We next check whether DRIVE's regret bounds hold in practice. Testing may stop after any trial, so
the bound must hold after every trial at once. We count violations after every
trial and at every certified stop.

\paragraph{Setup.} The anytime check of Table~\ref{tab:cov} runs
each sequence for $4{,}000$ trials and checks the reported bound after every
trial. The ArmnetBench worlds draw each policy's outcomes independently at its
recorded success rate, which is therefore the exact truth. The six synthetic
worlds have $K=7$ policies and unit costs. Their success rates are all equal
($0.50$ each), crowded ($0.60, 0.57, 0.55, 0.55, 0.52, 0.50, 0.50$), a gap of
exactly $\varepsilon$ ($0.60$ and six at $0.50$), high ($0.95, 0.92, 0.90, 0.85,
0.80, 0.50, 0.10$), low ($0.10, 0.08, 0.05, 0.03, 0.02, 0.01, 0$) and a near tie
($0.60, 0.58, 0.40, 0.35, 0.30, 0.20, 0.10$). DRIVE, uniform testing, LUCB and
Top-Two Thompson each run $600$ sequences on the ArmnetBench worlds and $600$ on
the synthetic ones. CO's sampler adds $120$ ArmnetBench sequences. A sequence has
a violation if the selected policy's true regret exceeds $\rho_t$ at any trial.
The stop check counts violations among the certified stops of all per-task
replays, with each rule on its own stop. That stop is DRIVE's pair checks, a published test or the box.

\textbf{The bounds hold far more often than the error level requires.}
Table~\ref{tab:cov} shows violations in $12$ of the $4{,}920$
sequences, against a cap of $\delta=0.1$ per sequence. Of these sequences $4{,}082$
reach $\rho_t\le0.10$ within the $4{,}000$ trials. Two of them stop with a violated
bound, one under DRIVE's choice of trials and one under Top-Two Thompson's. Theorem~\ref{thm:anytime} caps at $\delta$ the chance that a sequence has a violation. It does not cap
at $\delta$ the share among the sequences that certify. In a
separate check the per-task replays had $2$
violations in $63{,}118$ certified stops, one by LUCB and one by LUCB with the
designed budget. Neither was by DRIVE.

\textbf{A valid but loose threshold more than doubles the cost.} At the approximate
threshold of \citet{kk2021} ($\beta\approx17$) LUCB and the box ablation cost
$2.6$--$2.9$ times as much.

\subsection{The suite certificate}
\label{app:portfolio}
\suppressfloats[t]
Some deployments need one policy for a whole suite of tasks. The suite certificate
bounds the regret of the policy's average success over the tasks. Its constraints
average per-task bounds, so they couple the tasks, and allocation should matter
most there.

\paragraph{Setup.} One policy must serve all 12 ArmnetBench tasks. Each (task, policy)
cell has the Jeffreys-mixture interval of Lemma~\ref{lem:mixture} at level $\delta/(12K)$. A
policy's suite bounds are the means of its twelve cell bounds. The radius is
\eqref{eq:boxrho} applied to these means. All $12K$ cells cover at once with probability at
least $1-\delta$ by a union bound, and then each mean bound covers the policy's mean
rate. Theorem~\ref{prop:ville} then gives the suite certificate. A probe is a
(task, policy) cell with cost $21.5$--$63.5$\,s. DRIVE, LUCB and CO stop on the same
coupled certificate at $\varepsilon=0.30$ and $\delta=0.1$, so only their
allocations differ. Each menu size $K=2,\dots,7$ runs $24$ paired replays. DRIVE's
design fixes a level $l$ for the retained policy's average lower bound. For the retained
policy it finds the cheapest per-task counts that raise this average to $l$. For each rival
it finds the cheapest counts that lower its average upper bound to $l+\varepsilon$. DRIVE tracks
the cheapest such design over a grid of $48$ values of $l$. A greedy comparator runs the cell whose count
would most shrink the suite radius per unit cost if doubled at its current estimate.

\begin{figure}[!htbp]
\centering
\includegraphics[width=0.46\textwidth]{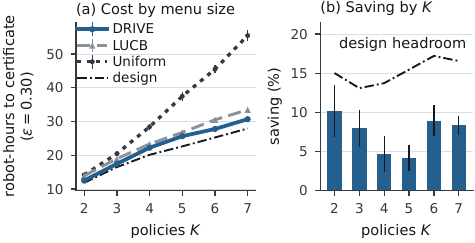}
\caption{\textbf{Certifying one policy for a whole ArmnetBench suite, where the
certificate couples the tasks.} (a) Robot-hours against the number $K$ of
policies ($\varepsilon=0.30$, 24 paired replays, 12 for Uniform).
The dash-dotted line is the design at the true rates. (b) DRIVE's saving
over LUCB by $K$ (24 replays), against the headroom of that design. Whiskers are
standard errors.}
\label{fig:portfolio}
\end{figure}
\begin{table}[!htbp]
\centering\small
\caption{\textbf{Suite certification} at $\varepsilon=0.30$, $\delta=0.1$. Entries are
robot-hours to a valid certificate over $24$ paired replays. $\Delta$ compares DRIVE against LUCB \citep{lucb} and against CO \citep{cabai}, the cheapest published rule at $\varepsilon=0.10$
in Table~\ref{tab:main}. The value $p$ is from a paired $t$-test, and ``wins'' counts the
replays in which DRIVE is cheaper than CO. All three stop on the same coupled certificate, so this is a
comparison of allocation alone.}
\label{tab:portfolio}
\begin{tabular}{crrrrrrr}
\toprule
$K$ & LUCB & CO & DRIVE & $\Delta$ vs LUCB & $\Delta$ vs CO & $p$ vs CO & wins \\
\midrule
2 & $13.9$ & $13.9$ & $\mathbf{12.5}$ & $-10.2\%$ & $-10.1\%$ & $6\times10^{-3}$ & $16/24$ \\
3 & $19.0$ & $19.7$ & $\mathbf{17.5}$ & $-7.9\%$  & $-11.1\%$ & $1\times10^{-4}$ & $21/24$ \\
4 & $23.3$ & $25.7$ & $\mathbf{22.2}$ & $-4.7\%$  & $-13.5\%$ & $3\times10^{-5}$ & $21/24$ \\
5 & $26.8$ & $29.5$ & $\mathbf{25.7}$ & $-4.2\%$  & $-13.0\%$ & $9\times10^{-6}$ & $21/24$ \\
6 & $30.5$ & $34.4$ & $\mathbf{27.8}$ & $-8.9\%$  & $-19.2\%$ & $2\times10^{-11}$ & $24/24$ \\
7 & $33.5$ & $38.3$ & $\mathbf{30.7}$ & $-8.3\%$  & $-20.0\%$ & $9\times10^{-9}$ & $23/24$ \\
\bottomrule
\end{tabular}
\end{table}

\Sfloatbreak
\textbf{When the tasks are coupled, DRIVE costs less on average than LUCB and CO at every menu size.}
Table~\ref{tab:portfolio} shows that at $\varepsilon=0.30$ DRIVE is the cheapest of
the three for every $K$. Every run of all three methods certified and retained the
best recorded policy. Every run also incurred zero certificate violations. Pooled over $K=2,\dots,7$ DRIVE costs $22.7$ robot-hours
against $26.9$ for CO ($-15.6\%$, $p=10^{-26}$) and is $7.2\%$ below LUCB
($p=7\times10^{-15}$). Figure~\ref{fig:portfolio}(a) shows that DRIVE stays below LUCB and
uniform testing at every $K$. The margin over CO is $10\%$ at $K=2$ and $19$--$20\%$
at $K=6,7$. Figure~\ref{fig:portfolio}(b) compares DRIVE's savings over LUCB with the $13$--$17\%$ savings suggested by the design at the true rates.

\textbf{The saving over CO holds at tighter tolerances.} At $K=7$ over $12$
paired replays the saving over CO is $14.7\%$ and $17.0\%$ at $\varepsilon=0.20$
and $0.15$.

\textbf{The greedy gain rule did not certify in any of the four runs.} At $K=7$ and $\varepsilon=0.30$ it
hits the $250$-hour cap in all four runs. Its one-step gain is largest on one cell, so it samples that cell again and
again.

\subsection{RoboArena}
\label{app:roboarena}
RoboArena \citep{roboarena} records preferences between two policies run on the
same instruction on another robot. It tests whether the corpus result and DRIVE's
design carry over to pairwise preferences.

\paragraph{Setup.} We take the eight most-evaluated policies in its public archive
($3{,}480$ duels, $28$ pairs, $791$ robot-hours counting both episodes and $60$\,s
per duel). The decision is an $\varepsilon$-Condorcet policy, with regret
$r(a)=\max_b(\nicefrac12-p_{ab})_+$ for $p_{ab}$ the probability that $a$ is
preferred to $b$. Betting sequences \citep{wsr2024} bound it at $\delta/28$ per
pair. In the duel replays DRIVE instead splits $\delta$ over the pairs by a
designed error budget. The budget uses the duels before 1~November~2025. Let $a^\star$ be the empirical
leader of these duels. Each pair $(a^\star,b)$ gets $g_{a^\star b}=c_{a^\star b}/\kl(p_{a^\star b},\nicefrac12-\varepsilon)$,
its mean duel time per nat at those duels' rates. When $p_{a^\star b}\le\nicefrac12-\varepsilon$ the
divergence is replaced by $10^{-3}$. These pairs split $0.72$ in proportion to $g$,
and the other pairs get $0$. Each pair's share is then raised to at least $0.01$, which gives its weight
$w_{ab}$. The level of a pair is $\alpha_{ab}=\delta\,w_{ab}/\sum w$, so the levels sum to $\delta$. The replay uses only later duels, so the levels are fixed before
any replayed duel. Replay runs three rules on the $1{,}032$ duels after 1~November~2025 in $60$
orders at $\varepsilon\in\{0.10,0.15,0.20\}$, once without replacement and once with
replacement up to $417$ robot-hours. Each run starts its own certificate. Draws with
replacement are independent at the rates of these duels, so the coverage guarantee applies
to them against those rates. Draws without replacement show what these duels alone can
certify. The three rules are uniform testing over pairs, an LUCB-style rule and DRIVE. The LUCB-style rule duels the empirical leader against the rival that most limits its bound, and DRIVE does the same with its designed budget. Pair probes return both policies'
success labels from one session, at $K\in\{4,6\}$ and $\varepsilon\in\{0.15,0.20\}$
over $100$ replays. They draw without replacement from every recorded session of these
policies, and violations are scored against the archive's success rates.

\textbf{The recorded trials identify the decision only at larger tolerances.} The
$3{,}480$ duels bound the decision's regret only at two to four times its margin in the
full archive, $0.052$. Over $100$ orders $\rhoD=0.11$--$0.22$. The decision is identified at
$\varepsilon=0.20$ in $91$ orders, at $0.15$ in $24$ and at $0.10$ in none.

\textbf{Rules that choose duels from past outcomes certify more often than uniform testing once duels
can be reused.} Without replacement every rule exhausts the $1{,}032$ duels
uncertified in all $540$ runs ($\rhoD=0.21$--$0.30$). With replacement,
these rules certify in $32$--$88\%$ of runs, against $0$--$37\%$ for uniform testing.

\textbf{On pair probes DRIVE costs the least on average at all four operating points.}
It ties the rule that tracks the box design \eqref{eq:design} at $K=4$ and
$\varepsilon=0.20$. It is $10$--$25\%$ below that rule at the other three points,
$8$--$16\%$ below uniform testing over pairs and $9$--$17\%$ below LUCB, with zero
violations. It is also $12$--$17\%$ below the
cheaper of two completed versions of the dueling rule DCTAS \citep{gharat2026}. Its
own stopping test never triggers here.

\subsection{Fresh simulated trials in LIBERO}
\label{app:libero}
\suppressfloats[t]
\begin{table}[!htbp]
\centering
\caption{\textbf{Fresh simulated trials (LIBERO).} Robot-hours summed over the tasks ($8$ in
LIBERO-10, $7$ in LIBERO-Goal), mean over $100$ paired replays (s.e.\ $\le0.29$ for every
rule with a tolerance), $\delta=0.1$, each
rule on its own stop. The last row sets DRIVE against the cheapest other rule, with the number of replays in which DRIVE
is cheaper. $^{\ddagger}$N-SCORE as published has no tolerance, so one campaign serves
every tolerance. It certifies $65\%$ of LIBERO-10 runs and $18\%$ of LIBERO-Goal
runs before a policy's recorded trials run out, so its entries understate its
cost. $\geq$ marks these lower bounds. N-SCORE's standard errors are $0.49$ on LIBERO-10
and $0.46$ on LIBERO-Goal. At $\varepsilon=0.10$ a policy's trials also run out in
at most $2.7\%$ of the runs of uniform testing, the $\varepsilon$-variant, the box
ablation and DRIVE.}
\label{tab:libero}
\footnotesize\setlength{\tabcolsep}{4pt}
\begin{tabular}{lrrrrrr}
\toprule
 & \multicolumn{3}{c}{LIBERO-10} & \multicolumn{3}{c}{LIBERO-Goal} \\
\cmidrule(lr){2-4}\cmidrule(lr){5-7}
rule & $\varepsilon=0.10$ & $0.15$ & $0.20$ & $0.10$ & $0.15$ & $0.20$ \\
\midrule
Uniform & 20.04 & 12.12 & 8.06 & 18.29 & 9.41 & 5.71 \\
CO & 17.60 & 11.00 & 7.75 & 18.35 & 10.00 & 6.45 \\
Top-Two Thompson & 14.99 & 9.13 & 6.21 & 14.32 & 7.27 & 4.45 \\
LUCB & 14.35 & 8.64 & 5.79 & 13.65 & 6.89 & 4.16 \\
N-SCORE as published$^{\ddagger}$ & $\geq$35.00 & $\geq$35.00 & $\geq$35.00 & $\geq$40.69 & $\geq$40.69 & $\geq$40.69 \\
N-SCORE, our $\varepsilon$-variant & 13.55 & 9.70 & 7.44 & 15.17 & 9.51 & 6.69 \\
Box ablation & 13.22 & 7.63 & 4.88 & 11.79 & 5.72 & 3.31 \\
DRIVE & \textbf{10.04} & \textbf{5.92} & \textbf{3.98} & \textbf{9.33} & \textbf{4.82} & \textbf{2.95} \\
\midrule
DRIVE vs cheapest other & $-24.1\%$ (99) & $-22.5\%$ (100) & $-18.4\%$ (99) & $-20.8\%$ (98) & $-15.7\%$ (89) & $-10.8\%$ (77) \\
\bottomrule
\end{tabular}
\end{table}
\begin{table}[!htbp]
\centering
\caption{\textbf{On-request runs on LIBERO-10} ($8$ tasks, $\varepsilon=0.10$,
$\delta=0.1$). Every trial is simulated after the rule requests it.
Entries are robot-hours summed over the tasks, mean $\pm$ s.e.\ over five replicates with
independent trials. The saving is $1-$DRIVE$/$rule with a bootstrap interval over
replicates, and replay is the same rule on the campaign inventory (mean over $100$
replays).}
\label{tab:livefull}
\footnotesize\setlength{\tabcolsep}{4pt}
\begin{tabular}{lrrrrrr}
\toprule
rule & certified & violations & robot-h & trials per replicate & DRIVE's saving [$95\%$] & replay robot-h \\
\midrule
DRIVE & $40/40$ & $0$ & $\mathbf{10.26\pm0.63}$ & $1{,}059$ & --- & $10.04$ \\
LUCB & $40/40$ & $0$ & $16.13\pm1.02$ & $1{,}647$ & $36.4\%$ $[25.6, 45.3]$ & $14.35$ \\
Uniform & $40/40$ & $0$ & $19.69\pm1.58$ & $1{,}977$ & $47.9\%$ $[38.1, 56.5]$ & $20.04$ \\
\bottomrule
\end{tabular}
\end{table}

Replay scores a rule on the same outcomes that define the truth. Fresh simulated
trials with a held-out truth set remove that link. They also let each trial run
only when a rule requests it, as on a robot.

\paragraph{Setup.} We ran $\pi_0$, $\pi_0$-FAST and $\pi_{0.5}$
\citep{pi0,pi0fast,pi05} on $8$ LIBERO-10 tasks ($15{,}165$ trials) and $7$
LIBERO-Goal tasks ($13{,}808$, six top-two gaps $\le0.027$) of LIBERO
\citep{libero}, with a $20$\,s reset per trial. Each cell has a held-out truth set
($250$--$620$ trials) and a disjoint inventory ($116$--$758$) consumed without
replacement. Each rule stops on its own test at $\delta=0.1$ over $100$ paired
replays. Five on-request runs on LIBERO-10 at $\varepsilon=0.10$ simulate each trial
only when a rule requests it.

\Sfloatbreak
\textbf{DRIVE is the cheapest rule at every tolerance on both suites.}
Table~\ref{tab:libero} shows that DRIVE is $48$--$51\%$ below uniform testing,
$29$--$32\%$ below LUCB and $11$--$24\%$ below its box ablation ($p<10^{-5}$). It is
$11$--$56\%$ below every other rule with a tolerance. None of the $32{,}095$
certified stops is a violation.

\Sfloatbreak
\textbf{When trials are generated as needed, DRIVE still provides valid certificates and saves testing time.}
Table~\ref{tab:livefull} shows that all $120$ task-runs ($8$ tasks, $3$ rules and $5$ replicates) certify with no
violation. Per replicate DRIVE costs $10.3$ robot-hours against $16.1$ for LUCB and $19.7$ for uniform
testing. Each rule's on-request cost is within $13\%$ of its replay cost. DRIVE
ran at the $\binom K2$-pair threshold. Its sampling does not depend
on the threshold, so stopping the same streams at the $K-1$-pair threshold gives
its runs exactly.

\subsection{Live runs on the SO-101 arm}
\label{app:hardware}
\suppressfloats[t]
\begin{table}[!htbp]
\centering
\caption{\textbf{Live runs on the SO-101 arm.} Episodes and robot minutes until
each rule stopped, with one run per rule in each study and $\delta=0.1$. Robot
minutes count all of the cell's time for an episode, including loading the
policy and resetting the scene. LUCB's time in the third study also includes
$0.6$ minutes of a job that returned no episode.
$\geq$ marks a lower bound for a rule that had not stopped when its study ended.}
\label{tab:hardware}
\footnotesize
\begin{tabular}{llrr}
\toprule
study & rule & episodes & robot minutes \\
\midrule
1, $\varepsilon=0.10$ & \textbf{DRIVE} & $\mathbf{63}$ & $\mathbf{74.8}$ \\
 & LUCB & $69$ & $80.6$ \\
\midrule
2, $\varepsilon=0.20$ & \textbf{DRIVE} & $\mathbf{32}$ & $\mathbf{44.3}$ \\
 & Uniform & $46$ & $64.8$ \\
 & LUCB & $47$ & $54.3$ \\
 & N-SCORE as published & $48$ & $67.8$ \\
\midrule
3, $\varepsilon=0.10$ & \textbf{DRIVE} & $\mathbf{40}$ & $\mathbf{44.0}$ \\
 & N-SCORE as published & $78$ & $114.6$ \\
 & LUCB & $83$ & $95.3$ \\
 & Uniform & $\ge100$ & $\ge145.3$ \\
\bottomrule
\end{tabular}
\end{table}
\begin{table}[!htbp]
\centering
\caption{\textbf{Where each rule spent its SO-101 episodes.} Episodes on each
policy until the rule stopped. The first row of each study gives every policy's
successes over all of the study's episodes. SmolVLA-10k and SmolVLA-20k are SmolVLA
after $10{,}000$ and $20{,}000$ training steps. Weak counts episodes on SmolVLA-10k
and MolmoAct2, which no rule picked. Uniform testing's entries in the third study
are lower bounds. $\downarrow$ means lower is better.}
\label{tab:hwalloc}
\footnotesize
\begin{tabular}{llrrrr}
\toprule
study & rule & SmolVLA-10k & SmolVLA-20k & MolmoAct2 & weak $\downarrow$ \\
\midrule
1, $\varepsilon=0.10$ & successes & 13/58 & 39/59 & 0/15 & \\
 & \textbf{DRIVE} & 29 & 27 & 7 & $\mathbf{36}$ \\
 & LUCB & 29 & 32 & 8 & $37$ \\
\midrule
2, $\varepsilon=0.20$ & successes & 5/47 & 31/49 & 0/31 & \\
 & \textbf{DRIVE} & 14 & 10 & 8 & $\mathbf{22}$ \\
 & Uniform & 16 & 15 & 15 & $31$ \\
 & LUCB & 17 & 23 & 7 & $24$ \\
 & N-SCORE as published & 16 & 16 & 16 & $32$ \\
\midrule
3, $\varepsilon=0.10$ & successes & 29/87 & 69/93 & 0/43 & \\
 & \textbf{DRIVE} & 16 & 20 & 4 & $\mathbf{20}$ \\
 & N-SCORE as published & 26 & 26 & 26 & $52$ \\
 & LUCB & 37 & 40 & 6 & $43$ \\
 & Uniform & $\ge34$ & $\ge33$ & $\ge33$ & $\ge67$ \\
\bottomrule
\end{tabular}
\end{table}

The main text reports the live SO-101 counts. Since each rule was run once, we compare its trial count with a simulated reference distribution. Where a rule spends its
episodes also shows where its saving comes from.

\paragraph{Setup.} The three live studies ran on one SO-101 arm cell with a
BusyBox. The task is to flip the BusyBox's left toggle switch up. The three policies
are SmolVLA after $10{,}000$ and $20{,}000$ training steps, which we call
SmolVLA-10k and SmolVLA-20k, and MolmoAct2 after $20{,}000$. All three were
trained on BusyBox tasks. Each trial is one $30$-second episode. DRIVE and LUCB each chose
the policy for its next episode after the previous one had been scored, and the
BusyBox's own sensors scored success. Robot time counts everything the cell did for an
episode, including loading the policy and resetting the scene. DRIVE ran with a
fixed target and LUCB on the per-policy box. DRIVE's pair checks used the $K-1$
union, and LUCB's box used level $\delta/K$ per policy. Both used the
Jeffreys-mixture threshold with two forced episodes per policy. Uniform testing and N-SCORE as
published shared one stream of episodes, so their counts are correlated. Uniform
testing stopped on the same box as LUCB. Each
study was pre-registered before its first episode. A replay of its
logged outcomes reproduces every rule's choices and stops exactly. Of the $488$
robot jobs in the three studies, $482$ returned an episode and every returned
episode was valid. No safety stop, abort or bad reset occurred.

The cell's workspace limits changed between the first and second studies, which
changed the task. The third study was designed after the second's results were
known. Within each of the two later studies a drift check found no change in success rates across sessions ($p=0.86$ and
$0.31$). Between them SmolVLA-10k's rate rose from $0.11$ to $0.33$ (Fisher's exact
$p=0.004$), so each study is reported on its own. At each study's measured success
rates we simulated $1{,}000$ paired runs of DRIVE, LUCB and, in the two later
studies, uniform testing. We also split each rule's episodes over the three
policies at its stop.

\Sfloatbreak
\textbf{DRIVE needs the fewest episodes and the least robot time in all three
studies.} Table~\ref{tab:hardware} shows that DRIVE stops after $63$, $32$ and $40$
episodes, against $69$, $46$--$48$ and at least $78$ for the other rules. Every rule
that stopped picked SmolVLA-20k. Each rule was tested once, so we report the trial counts without error bars.

\textbf{The live trial counts agree with the paired simulation results.} DRIVE needs
fewer episodes than LUCB in $85\%$, $88\%$ and $86\%$ of the paired runs of the
three studies. Every finished live count of these rules lies between the 46th and
77th percentile of its simulated distribution.

\Sfloatbreak
\textbf{DRIVE spends the fewest episodes on the two policies that no rule picked,
in all three studies.} Table~\ref{tab:hwalloc} shows that DRIVE ran these two
policies $36$, $22$ and $20$ times. LUCB came next with $37$, $24$ and $43$.
MolmoAct2 failed all $89$ of its episodes. Each of its episodes takes about twice as long as a
SmolVLA episode. In the third study DRIVE ran it $4$ times in $40$ episodes. Uniform testing and N-SCORE each gave MolmoAct2 about one-third of their episodes. LUCB split its episodes
much like DRIVE in the first and third studies, so there DRIVE's saving comes from
its pair checks, which certify sooner than LUCB's box.

\subsection{TriFinger live studies, full per-run results}
\label{app:trifinger}
\suppressfloats[t]
The main text reports TriFinger totals over ten binary and six graded runs.
Per-run counts show whether DRIVE's lead holds in every run or only in total. We
give every run, the protocol behind it and a check at other tolerances and error
levels.

\paragraph{Setup.} The studies run on TriFingerPro robots of the Real Robot
Challenge cluster \citep{rrc2021}. TriFingerPro is a
more durable adaptation \citep{rrc2021,rrc2022} of the open-source TriFingerEdu \citep{trifinger}, with the
same software stack. Each robot has three torque-controlled fingers that move a
cube in a circular arena. Force sensors in the fingertips detect contact. Three
RGB cameras estimate the cube's pose, which scores each episode. Software limits
on joint torques and positions, a self-test after every job and an automatic
cube reset let the robots run without human supervision. The cluster has seven
identical robots, and our studies use three of them, robots 3, 4 and 6. Each job
holds nine episodes. The task is the push task of the Real Robot Challenge 2022
\citep{rrc2022}. The five policies are checkpoints at training epochs 1800,
1400, 1200, 1000 and 600 of the official expert Push training run released with
\citet{guertler2023} (CC BY 4.0, doi:10.17617/3.JA8ZW4). We call them P0 to P4 in that
order. The robots' software and
job system are described by \citet{rrc2021}.

\begin{table}[!tp]
\centering
\caption{\textbf{Binary success on two TriFinger robots, full per-run results.} Ten live
runs, $\varepsilon=\delta=0.10$. TriFinger episodes have nearly equal duration,
so these experiments do not isolate cost weighting. $\geq$ marks a rule not yet certified when its run
ends. Each $p$-value is one-sided over the 10 runs. The tests
are the sign test, the Wilcoxon signed-rank test and the paired $t$-test. Holm
adjusts the sign test over all rules. We compare four method types. $^{\mathrm{a}}$Best-arm identification. $^{\mathrm{b}}$Anytime best-arm
identification. $^{\mathrm{c}}$Robot-policy evaluation. $^{\mathrm{d}}$Uniform testing. $^{\ast}$Adapted to choosing among
policies. $^{\S}$Targets the strictly best policy. The other rules target a policy
within $\varepsilon$ of the best. Box rules use a Jeffreys-mixture threshold like DRIVE's.
Top-Two Thompson is TTTS in Table~\ref{tab:tfbin}.
Robot min includes
the rule's share of failed jobs, and its Total, Median and Saved entries use
unrounded minutes. Median is the median over runs. Saved is the rule's total minus
DRIVE's. DRIVE lower counts the runs where DRIVE uses less. Weak counts episodes on
the four weaker policies.
$\downarrow$ means lower is better. Bold is best and underline second best among
rules that certify in every run.}
\label{tab:tfbinfull}
\scriptsize\setlength{\tabcolsep}{1.8pt}
\resizebox{\textwidth}{!}{%
\begin{tabular}{@{}llrrrrrrrrrr@{\hspace{3pt}}rrrr@{\hspace{3pt}}rrrr@{}}
\toprule
 & & \multicolumn{5}{c}{Robot 3} & \multicolumn{5}{c}{Robot 4} & \multicolumn{4}{c}{All 10 runs} & \multicolumn{4}{c}{One-sided $p$} \\
\cmidrule(lr){3-7} \cmidrule(lr){8-12} \cmidrule(lr){13-16} \cmidrule(l){17-20}
Method & & 1 & 2 & 3 & 4 & 5 & 1 & 2 & 3 & 4 & 5 & Total & Median & Saved & \shortstack{DRIVE\\lower} & Sign & Wilc. & $t$ & Holm \\
\midrule
DRIVE (ours) & Episodes $\downarrow$ & \textbf{92} & \textbf{55} & \textbf{118} & \textbf{68} & \textbf{85} & \textbf{88} & \textbf{47} & \textbf{57} & \textbf{77} & \textbf{55} & \textbf{742} & \textbf{72.5} & -- & -- & -- & -- & -- & -- \\
 & Robot min $\downarrow$ & \textbf{93} & \textbf{68} & \textbf{121} & \textbf{70} & \textbf{90} & \textbf{81} & \textbf{44} & \textbf{54} & \textbf{74} & \textbf{53} & \textbf{12.5\,h} & \textbf{72.2} & -- & -- &  &  &  &  \\
 & Weak $\downarrow$ & \textbf{65} & \textbf{37} & \underline{81} & \textbf{46} & \underline{61} & \textbf{62} & \textbf{30} & \textbf{40} & \textbf{53} & \textbf{36} & \textbf{511} & \textbf{49.5} & -- & -- &  &  &  &  \\
\addlinespace[2pt]
LUCB$^{\mathrm{a}}$ & Episodes $\downarrow$ & 145 & 109 & \underline{152} & 129 & \underline{101} & 131 & 93 & 95 & 113 & 71 & 1139 & 111 & 397 & 10/10 & $<$.001 & $<$.001 & $<$.001 & .014 \\
{\scriptsize\citep{lucb}} & Robot min $\downarrow$ & 144 & 126 & \underline{147} & 132 & \underline{108} & 122 & 80 & 84 & \underline{107} & \underline{60} & 18.5\,h & 115.1 & 6.0\,h & 10/10 &  &  &  &  \\
 & Weak $\downarrow$ & \underline{75} & 58 & \textbf{78} & \underline{68} & \textbf{53} & 70 & 49 & \underline{50} & 60 & \underline{38} & \underline{599} & \underline{59} & 88 & 8/10 &  &  &  &  \\
\addlinespace[0pt]
CTAS$^{\mathrm{a}\S}$ & Episodes $\downarrow$ & 175 & 111 & 170 & 123 & 148 & 125 & 64 & 102 & 159 & \underline{70} & 1247 & 124 & 505 & 10/10 & $<$.001 & $<$.001 & $<$.001 & .014 \\
{\scriptsize\citep{cabai}} & Robot min $\downarrow$ & 170 & 126 & 164 & 123 & 153 & 114 & 58 & 92 & 148 & \underline{60} & 20.1\,h & 124.4 & 7.7\,h & 10/10 &  &  &  &  \\
 & Weak $\downarrow$ & 121 & 79 & 114 & 84 & 101 & 82 & 42 & 71 & 108 & 45 & 847 & 83 & 336 & 10/10 &  &  &  &  \\
\addlinespace[0pt]
CO$^{\mathrm{a}}$ & Episodes $\downarrow$ & 146 & \underline{79} & 161 & \underline{89} & 120 & \underline{112} & \underline{48} & \underline{81} & 118 & 83 & \underline{1037} & \underline{100.5} & 295 & 10/10 & $<$.001 & $<$.001 & $<$.001 & .014 \\
{\scriptsize\citep{cabai}} & Robot min $\downarrow$ & 144 & \underline{87} & 155 & \underline{88} & 127 & \underline{106} & \textbf{44} & \underline{69} & 115 & 75 & \underline{16.8\,h} & \underline{96.8} & 4.4\,h & 9/10 &  &  &  &  \\
 & Weak $\downarrow$ & 116 & 63 & 122 & 70 & 95 & 85 & \underline{37} & 63 & 92 & 63 & 806 & 77.5 & 295 & 10/10 &  &  &  &  \\
\addlinespace[0pt]
CAET$^{\mathrm{a}}$ & Episodes $\downarrow$ & 124 & 89 & 188 & 149 & 138 & 129 & 67 & 99 & 154 & 72 & 1209 & 126.5 & 467 & 10/10 & $<$.001 & $<$.001 & $<$.001 & .014 \\
{\scriptsize\citep{caet}} & Robot min $\downarrow$ & \underline{119} & 97 & 181 & 149 & 144 & 122 & 58 & 84 & 148 & \underline{60} & 19.4\,h & 120.2 & 6.9\,h & 10/10 &  &  &  &  \\
 & Weak $\downarrow$ & 87 & 58 & 125 & 99 & 94 & 84 & 40 & 69 & 104 & 45 & 805 & 85.5 & 294 & 10/10 &  &  &  &  \\
\addlinespace[0pt]
EB-TC$\varepsilon$$^{\mathrm{a}}$ & Episodes $\downarrow$ & $\geq$198 & $\geq$117 & 209 & $\geq$153 & 159 & 158 & $\geq$99 & $\geq$126 & $\geq$162 & 105 & $\geq$1486 & $\geq$155.5 & $\geq$744 & 10/10 & $<$.001 & $<$.001 & $<$.001 & .014 \\
{\scriptsize\citep{ebtc}} & Robot min $\downarrow$ & $\geq$186 & $\geq$126 & 206 & $\geq$150 & 166 & 149 & $\geq$80 & $\geq$109 & $\geq$149 & 92 & $\geq$23.5\,h & $\geq$148.9 & $\geq$11.1\,h & 10/10 &  &  &  &  \\
 & Weak $\downarrow$ & $\geq$104 & $\geq$64 & 112 & $\geq$82 & 85 & 85 & $\geq$55 & $\geq$68 & $\geq$86 & 58 & $\geq$799 & $\geq$83.5 & $\geq$288 & 10/10 &  &  &  &  \\
\addlinespace[0pt]
Top-Two Thompson$^{\mathrm{a}}$ & Episodes $\downarrow$ & \underline{120} & 101 & 157 & 137 & 110 & 128 & 96 & 95 & \underline{112} & 73 & 1129 & 111 & 387 & 10/10 & $<$.001 & $<$.001 & $<$.001 & .014 \\
{\scriptsize\citep{russo2016}} & Robot min $\downarrow$ & \underline{119} & 116 & 155 & 141 & 118 & 122 & 80 & 85 & \underline{107} & 68 & 18.5\,h & 116.9 & 6.1\,h & 10/10 &  &  &  &  \\
 & Weak $\downarrow$ & \textbf{65} & \underline{56} & 85 & 70 & 75 & \underline{69} & 51 & 52 & \underline{58} & 40 & 621 & 61.5 & 110 & 9/10 &  &  &  &  \\
\addlinespace[0pt]
VarDE$^{\mathrm{a}}$ & Episodes $\downarrow$ & $\geq$189 & $\geq$126 & $\geq$216 & $\geq$153 & $\geq$171 & $\geq$189 & $\geq$108 & $\geq$126 & $\geq$162 & $\geq$126 & $\geq$1566 & $\geq$157.5 & $\geq$824 & 10/10 & $<$.001 & $<$.001 & $<$.001 & .014 \\
{\scriptsize\citep{luong2026}} & Robot min $\downarrow$ & $\geq$191 & $\geq$121 & $\geq$205 & $\geq$146 & $\geq$175 & $\geq$184 & $\geq$92 & $\geq$105 & $\geq$151 & $\geq$118 & $\geq$24.8\,h & $\geq$148.2 & $\geq$12.3\,h & 10/10 &  &  &  &  \\
 & Weak $\downarrow$ & $\geq$8 & $\geq$8 & $\geq$21 & $\geq$10 & $\geq$29 & $\geq$8 & $\geq$8 & $\geq$16 & $\geq$8 & $\geq$12 & $\geq$128 & $\geq$9 & $\geq$$-$383 & 0/10 &  &  &  &  \\
\addlinespace[2pt]
Almost Tracking$^{\mathrm{b}\ast}$ & Episodes $\downarrow$ & 177 & 89 & 199 & 111 & 157 & 138 & 78 & 125 & 202 & 98 & 1374 & 131.5 & 632 & 10/10 & $<$.001 & $<$.001 & $<$.001 & .014 \\
{\scriptsize\citep{komiyama2026}} & Robot min $\downarrow$ & 170 & 97 & 198 & 114 & 163 & 130 & 66 & 108 & 190 & 83 & 22.0\,h & 122.2 & 9.5\,h & 10/10 &  &  &  &  \\
 & Weak $\downarrow$ & 140 & 69 & 156 & 87 & 123 & 108 & 59 & 97 & 158 & 76 & 1073 & 102.5 & 562 & 10/10 &  &  &  &  \\
\addlinespace[0pt]
Simple Tracking$^{\mathrm{b}\ast}$ & Episodes $\downarrow$ & 181 & 86 & 203 & 112 & 198 & 137 & 89 & 129 & 156 & 103 & 1394 & 133 & 652 & 10/10 & $<$.001 & $<$.001 & $<$.001 & .014 \\
{\scriptsize\citep{komiyama2026}} & Robot min $\downarrow$ & 178 & 97 & 198 & 114 & 199 & 130 & 73 & 115 & 148 & 90 & 22.4\,h & 122.7 & 9.9\,h & 10/10 &  &  &  &  \\
 & Weak $\downarrow$ & 142 & 68 & 160 & 89 & 155 & 106 & 71 & 101 & 124 & 80 & 1096 & 103.5 & 585 & 10/10 &  &  &  &  \\
\addlinespace[0pt]
BoxThird$^{\mathrm{b}\ast}$ & Episodes $\downarrow$ & 192 & 124 & 192 & 129 & 146 & 137 & 83 & 127 & 191 & 90 & 1411 & 133 & 669 & 10/10 & $<$.001 & $<$.001 & $<$.001 & .014 \\
{\scriptsize\citep{hwang2026}} & Robot min $\downarrow$ & 187 & 136 & 190 & 132 & 154 & 130 & 73 & 115 & 181 & 75 & 22.9\,h & 133.7 & 10.4\,h & 10/10 &  &  &  &  \\
 & Weak $\downarrow$ & 127 & 85 & 126 & 90 & 107 & 98 & 60 & 88 & 126 & 67 & 974 & 94 & 463 & 10/10 &  &  &  &  \\
\addlinespace[2pt]
N-SCORE$^{\mathrm{c}\S}$ & Episodes $\downarrow$ & 210 & 105 & 200 & 105 & 130 & 130 & 65 & 135 & 125 & 110 & 1315 & 127.5 & 573 & 10/10 & $<$.001 & $<$.001 & $<$.001 & .014 \\
{\scriptsize\citep{nscore}} & Robot min $\downarrow$ & 204 & 116 & 198 & 105 & 135 & 122 & 58 & 115 & 115 & 98 & 21.1\,h & 115.7 & 8.7\,h & 10/10 &  &  &  &  \\
 & Weak $\downarrow$ & 168 & 84 & 160 & 84 & 104 & 104 & 52 & 108 & 100 & 88 & 1052 & 102 & 541 & 10/10 &  &  &  &  \\
\addlinespace[0pt]
AnyRank$^{\mathrm{c}\ast\S}$ & Episodes $\downarrow$ & 278 & 120 & 188 & 99 & 131 & 121 & 60 & 140 & 125 & 108 & 1370 & 123 & 628 & 10/10 & $<$.001 & $<$.001 & .001 & .014 \\
{\scriptsize\citep{anyrank}} & Robot min $\downarrow$ & 263 & 136 & 181 & 97 & 135 & 114 & \underline{51} & 123 & 115 & 90 & 21.8\,h & 119.2 & 9.3\,h & 10/10 &  &  &  &  \\
 & Weak $\downarrow$ & 236 & 100 & 150 & 79 & 106 & 96 & 47 & 114 & 100 & 87 & 1115 & 100 & 604 & 10/10 &  &  &  &  \\
\addlinespace[0pt]
Active eval.$^{\mathrm{c}\ast}$ & Episodes $\downarrow$ & 189 & 88 & 204 & 111 & 189 & 145 & 89 & 122 & 161 & 106 & 1404 & 133.5 & 662 & 10/10 & $<$.001 & $<$.001 & $<$.001 & .014 \\
{\scriptsize\citep{activeeval}} & Robot min $\downarrow$ & 178 & 97 & 198 & 114 & 190 & 138 & 73 & 108 & 148 & 90 & 22.3\,h & 126.3 & 9.8\,h & 10/10 &  &  &  &  \\
 & Weak $\downarrow$ & 150 & 70 & 161 & 87 & 149 & 114 & 71 & 94 & 128 & 83 & 1107 & 104 & 596 & 10/10 &  &  &  &  \\
\addlinespace[2pt]
Uniform$^{\mathrm{d}}$ & Episodes $\downarrow$ & 192 & 90 & 214 & 115 & 196 & 151 & 88 & 137 & 163 & 111 & 1457 & 144 & 715 & 10/10 & $<$.001 & $<$.001 & $<$.001 & .014 \\
 & Robot min $\downarrow$ & 187 & 97 & 207 & 114 & 199 & 138 & 73 & 123 & 157 & 98 & 23.2\,h & 130.7 & 10.7\,h & 10/10 &  &  &  &  \\
 & Weak $\downarrow$ & 153 & 72 & 171 & 92 & 156 & 120 & 70 & 110 & 130 & 88 & 1162 & 115 & 651 & 10/10 &  &  &  &  \\
\bottomrule
\end{tabular}}
\end{table}

\begin{table}[!tp]
\centering
\caption{\textbf{Graded score on two TriFinger robots, full per-run results.} Six live
runs, $\varepsilon=\delta=0.10$. Each episode scores a number in $[0,1]$, the fraction of time steps with
the cube at the goal. $\geq$ marks a rule not yet certified when its run ends.
Each $p$-value is one-sided over the 6 runs. Letters, $^{\ast}$, $^{\S}$, columns and
tests are as in Table~\ref{tab:tfbinfull}. Robot min includes the
rule's share of failed jobs, and its Total, Median and Saved entries use unrounded
minutes. Weak counts episodes on the four weaker policies.
$\downarrow$ means lower is better. Bold is best and underline second best among
rules certified in that run.}
\label{tab:tfgrfull}
\scriptsize\setlength{\tabcolsep}{1.8pt}
\resizebox{\textwidth}{!}{%
\begin{tabular}{@{}llrrrrrr@{\hspace{5pt}}rrrr@{\hspace{5pt}}rrrr@{}}
\toprule
 & & \multicolumn{3}{c}{Robot 3} & \multicolumn{3}{c}{Robot 4} & \multicolumn{4}{c}{All 6 runs} & \multicolumn{4}{c}{One-sided $p$} \\
\cmidrule(lr){3-5} \cmidrule(lr){6-8} \cmidrule(lr){9-12} \cmidrule(l){13-16}
Method & & 1 & 2 & 3 & 1 & 2 & 3 & Total & Median & Saved & \shortstack{DRIVE\\lower} & Sign & Wilc. & $t$ & Holm \\
\midrule
DRIVE (ours) & Episodes $\downarrow$ & \textbf{191} & \textbf{165} & \textbf{152} & \textbf{70} & \textbf{70} & \textbf{87} & \textbf{735} & \textbf{119.5} & -- & -- & -- & -- & -- & -- \\
 & Robot min $\downarrow$ & \textbf{202} & \textbf{177} & \textbf{152} & \textbf{73} & \textbf{67} & \textbf{81} & \textbf{12.5\,h} & \textbf{116.5} & -- & -- &  &  &  &  \\
 & Weak $\downarrow$ & \textbf{131} & 119 & 112 & \textbf{48} & \textbf{47} & \underline{64} & \textbf{521} & \textbf{88} & -- & -- &  &  &  &  \\
\addlinespace[2pt]
LUCB$^{\mathrm{a}}$ & Episodes $\downarrow$ & $\geq$207 & \underline{194} & \underline{158} & 138 & 161 & 129 & $\geq$987 & $\geq$159.5 & $\geq$252 & 6/6 & .016 & .016 & .012 & .219 \\
{\scriptsize\citep{lucb}} & Robot min $\downarrow$ & $\geq$211 & \underline{205} & \underline{161} & 145 & 150 & 121 & $\geq$16.5\,h & $\geq$155.6 & $\geq$4.0\,h & 6/6 &  &  &  &  \\
 & Weak $\downarrow$ & $\geq$116 & \textbf{99} & \textbf{91} & \underline{72} & 84 & 67 & $\geq$529 & $\geq$87.5 & $\geq$8 & 3/6 &  &  &  &  \\
\addlinespace[0pt]
CTAS$^{\mathrm{a}\S}$ & Episodes $\downarrow$ & $\geq$207 & $\geq$207 & $\geq$207 & 169 & 159 & 175 & $\geq$1124 & $\geq$191 & $\geq$389 & 6/6 & .016 & .016 & .002 & .219 \\
{\scriptsize\citep{cabai}} & Robot min $\downarrow$ & $\geq$211 & $\geq$216 & $\geq$206 & 172 & 150 & 163 & $\geq$18.6\,h & $\geq$189.3 & $\geq$6.1\,h & 6/6 &  &  &  &  \\
 & Weak $\downarrow$ & $\geq$130 & $\geq$142 & $\geq$146 & 120 & 111 & 123 & $\geq$772 & $\geq$126.5 & $\geq$251 & 5/6 &  &  &  &  \\
\addlinespace[0pt]
CO$^{\mathrm{a}}$ & Episodes $\downarrow$ & $\geq$207 & $\geq$207 & $\geq$207 & 143 & \underline{118} & 138 & $\geq$1020 & $\geq$175 & $\geq$285 & 6/6 & .016 & .016 & $<$.001 & .219 \\
{\scriptsize\citep{cabai}} & Robot min $\downarrow$ & $\geq$211 & $\geq$214 & $\geq$206 & 145 & \underline{116} & 129 & $\geq$17.0\,h & $\geq$175.7 & $\geq$4.5\,h & 6/6 &  &  &  &  \\
 & Weak $\downarrow$ & $\geq$161 & $\geq$161 & $\geq$163 & 112 & 90 & 106 & $\geq$793 & $\geq$136.5 & $\geq$272 & 6/6 &  &  &  &  \\
\addlinespace[0pt]
CAET$^{\mathrm{a}}$ & Episodes $\downarrow$ & $\geq$207 & $\geq$207 & $\geq$207 & $\geq$162 & $\geq$126 & 155 & $\geq$1064 & $\geq$184.5 & $\geq$329 & 6/6 & .016 & .016 & .002 & .219 \\
{\scriptsize\citep{caet}} & Robot min $\downarrow$ & $\geq$211 & $\geq$214 & $\geq$206 & $\geq$163 & $\geq$116 & 145 & $\geq$17.6\,h & $\geq$184.8 & $\geq$5.1\,h & 6/6 &  &  &  &  \\
 & Weak $\downarrow$ & $\geq$128 & $\geq$150 & $\geq$149 & $\geq$112 & $\geq$83 & 111 & $\geq$733 & $\geq$120 & $\geq$212 & 5/6 &  &  &  &  \\
\addlinespace[0pt]
EB-TC$\varepsilon$$^{\mathrm{a}}$ & Episodes $\downarrow$ & $\geq$207 & $\geq$207 & $\geq$207 & $\geq$207 & $\geq$207 & $\geq$207 & $\geq$1242 & $\geq$207 & $\geq$507 & 6/6 & .016 & .016 & .006 & .219 \\
{\scriptsize\citep{ebtc}} & Robot min $\downarrow$ & $\geq$211 & $\geq$214 & $\geq$206 & $\geq$209 & $\geq$191 & $\geq$185 & $\geq$20.3\,h & $\geq$207.5 & $\geq$7.8\,h & 6/6 &  &  &  &  \\
 & Weak $\downarrow$ & $\geq$110 & $\geq$110 & $\geq$108 & $\geq$109 & $\geq$108 & $\geq$109 & $\geq$654 & $\geq$109 & $\geq$133 & 3/6 &  &  &  &  \\
\addlinespace[0pt]
Top-Two Thompson$^{\mathrm{a}}$ & Episodes $\downarrow$ & $\geq$207 & 203 & 173 & 166 & 154 & 127 & $\geq$1030 & $\geq$169.5 & $\geq$295 & 6/6 & .016 & .016 & .008 & .219 \\
{\scriptsize\citep{russo2016}} & Robot min $\downarrow$ & $\geq$211 & 214 & 179 & 172 & 150 & 121 & $\geq$17.5\,h & $\geq$175.9 & $\geq$4.9\,h & 6/6 &  &  &  &  \\
 & Weak $\downarrow$ & $\geq$114 & \underline{117} & \underline{106} & 75 & \underline{80} & \textbf{62} & $\geq$554 & $\geq$93 & $\geq$33 & 2/6 &  &  &  &  \\
\addlinespace[0pt]
VarDE$^{\mathrm{a}}$ & Episodes $\downarrow$ & $\geq$207 & $\geq$207 & $\geq$207 & $\geq$135 & $\geq$135 & $\geq$189 & $\geq$1080 & $\geq$198 & $\geq$345 & 6/6 & .016 & .016 & .002 & .219 \\
{\scriptsize\citep{luong2026}} & Robot min $\downarrow$ & $\geq$211 & $\geq$214 & $\geq$206 & $\geq$136 & $\geq$125 & $\geq$169 & $\geq$17.7\,h & $\geq$187.7 & $\geq$5.2\,h & 6/6 &  &  &  &  \\
 & Weak $\downarrow$ & $\geq$44 & $\geq$8 & $\geq$31 & $\geq$8 & $\geq$16 & $\geq$8 & $\geq$115 & $\geq$12 & $\geq$$-$406 & 0/6 &  &  &  &  \\
\addlinespace[2pt]
Almost Tracking$^{\mathrm{b}\ast}$ & Episodes $\downarrow$ & $\geq$207 & $\geq$207 & $\geq$207 & $\geq$162 & $\geq$171 & 165 & $\geq$1119 & $\geq$189 & $\geq$384 & 6/6 & .016 & .016 & .002 & .219 \\
{\scriptsize\citep{komiyama2026}} & Robot min $\downarrow$ & $\geq$211 & $\geq$214 & $\geq$206 & $\geq$163 & $\geq$158 & 153 & $\geq$18.4\,h & $\geq$184.8 & $\geq$5.9\,h & 6/6 &  &  &  &  \\
 & Weak $\downarrow$ & $\geq$153 & $\geq$161 & $\geq$161 & $\geq$125 & $\geq$133 & 129 & $\geq$862 & $\geq$143 & $\geq$341 & 6/6 &  &  &  &  \\
\addlinespace[0pt]
Simple Tracking$^{\mathrm{b}\ast}$ & Episodes $\downarrow$ & $\geq$207 & $\geq$207 & $\geq$207 & $\geq$162 & 161 & 170 & $\geq$1114 & $\geq$188.5 & $\geq$379 & 6/6 & .016 & .016 & .002 & .219 \\
{\scriptsize\citep{komiyama2026}} & Robot min $\downarrow$ & $\geq$211 & $\geq$214 & $\geq$206 & $\geq$163 & 150 & 153 & $\geq$18.3\,h & $\geq$184.8 & $\geq$5.8\,h & 6/6 &  &  &  &  \\
 & Weak $\downarrow$ & $\geq$156 & $\geq$162 & $\geq$164 & $\geq$128 & 128 & 135 & $\geq$873 & $\geq$145.5 & $\geq$352 & 6/6 &  &  &  &  \\
\addlinespace[0pt]
BoxThird$^{\mathrm{b}\ast}$ & Episodes $\downarrow$ & $\geq$207 & $\geq$207 & 207 & $\geq$153 & $\geq$162 & 131 & $\geq$1067 & $\geq$184.5 & $\geq$332 & 6/6 & .016 & .016 & .002 & .219 \\
{\scriptsize\citep{hwang2026}} & Robot min $\downarrow$ & $\geq$211 & $\geq$214 & 206 & $\geq$154 & $\geq$150 & 121 & $\geq$17.6\,h & $\geq$180.2 & $\geq$5.1\,h & 6/6 &  &  &  &  \\
 & Weak $\downarrow$ & $\geq$141 & $\geq$141 & 141 & $\geq$114 & $\geq$123 & 92 & $\geq$752 & $\geq$132 & $\geq$231 & 6/6 &  &  &  &  \\
\addlinespace[2pt]
N-SCORE$^{\mathrm{c}\S}$ & Episodes $\downarrow$ & $\geq$225 & $\geq$225 & 195 & 115 & 140 & \underline{115} & $\geq$1015 & $\geq$167.5 & $\geq$280 & 6/6 & .016 & .016 & $<$.001 & .219 \\
{\scriptsize\citep{nscore}} & Robot min $\downarrow$ & $\geq$229 & $\geq$233 & 197 & 118 & 133 & \underline{105} & $\geq$16.9\,h & $\geq$165.2 & $\geq$4.4\,h & 6/6 &  &  &  &  \\
 & Weak $\downarrow$ & $\geq$180 & $\geq$180 & 156 & 92 & 112 & 92 & $\geq$812 & $\geq$134 & $\geq$291 & 6/6 &  &  &  &  \\
\addlinespace[0pt]
AnyRank$^{\mathrm{c}\ast\S}$ & Episodes $\downarrow$ & $\geq$207 & $\geq$207 & 181 & \underline{107} & 145 & 119 & $\geq$966 & $\geq$163 & $\geq$231 & 6/6 & .016 & .016 & .003 & .219 \\
{\scriptsize\citep{anyrank}} & Robot min $\downarrow$ & $\geq$211 & $\geq$214 & 188 & \underline{109} & 141 & 113 & $\geq$16.3\,h & $\geq$164.9 & $\geq$3.8\,h & 6/6 &  &  &  &  \\
 & Weak $\downarrow$ & $\geq$165 & $\geq$166 & 144 & 85 & 119 & 97 & $\geq$776 & $\geq$131.5 & $\geq$255 & 6/6 &  &  &  &  \\
\addlinespace[0pt]
Active eval.$^{\mathrm{c}\ast}$ & Episodes $\downarrow$ & $\geq$207 & $\geq$207 & $\geq$207 & $\geq$162 & 170 & 166 & $\geq$1119 & $\geq$188.5 & $\geq$384 & 6/6 & .016 & .016 & .002 & .219 \\
{\scriptsize\citep{activeeval}} & Robot min $\downarrow$ & $\geq$211 & $\geq$214 & $\geq$206 & $\geq$163 & 158 & 153 & $\geq$18.4\,h & $\geq$184.8 & $\geq$5.9\,h & 6/6 &  &  &  &  \\
 & Weak $\downarrow$ & $\geq$164 & $\geq$163 & $\geq$164 & $\geq$129 & 135 & 130 & $\geq$885 & $\geq$149 & $\geq$364 & 6/6 &  &  &  &  \\
\addlinespace[2pt]
Uniform$^{\mathrm{d}}$ & Episodes $\downarrow$ & $\geq$225 & $\geq$225 & $\geq$225 & $\geq$162 & 165 & 173 & $\geq$1175 & $\geq$199 & $\geq$440 & 6/6 & .016 & .016 & $<$.001 & .219 \\
 & Robot min $\downarrow$ & $\geq$229 & $\geq$233 & $\geq$224 & $\geq$163 & 158 & 161 & $\geq$19.5\,h & $\geq$193.7 & $\geq$7.0\,h & 6/6 &  &  &  &  \\
 & Weak $\downarrow$ & $\geq$180 & $\geq$180 & $\geq$180 & $\geq$129 & 132 & 138 & $\geq$939 & $\geq$159 & $\geq$418 & 6/6 &  &  &  &  \\
\bottomrule
\end{tabular}}
\end{table}

\begin{table}[!htbp]
\centering
\caption{\textbf{DRIVE at other tolerances and error levels on the recorded
TriFinger episodes.} Every rule of Tables~\ref{tab:tfbinfull}
and~\ref{tab:tfgrfull} replayed on its run's recorded episodes, with the caps
lifted. Median is DRIVE's median episodes over runs, and $\geq$ marks a median
that includes a run whose episodes ran out. Fewest counts the runs in which DRIVE
needs fewer episodes than every other rule. Undecided counts the graded runs whose
episodes run out before DRIVE's order against some rule is known.}
\label{tab:tfsens}
\small
\begin{tabular}{@{}cc@{\hspace{10pt}}rr@{\hspace{14pt}}rrr@{}}
\toprule
 & & \multicolumn{2}{c}{Binary outcome} & \multicolumn{3}{c}{Graded score} \\
\cmidrule(lr){3-4} \cmidrule(l){5-7}
$\delta$ & $\varepsilon$ & median & fewest & median & fewest & undecided \\
\midrule
0.05 & 0.05 & 90.5 & 10/10 & $\geq$151.5 & 3/6 & 3 \\
0.05 & 0.10 & 78.5 & 10/10 & $\geq$140.5 & 5/6 & 1 \\
0.05 & 0.15 & 70.5 & 9/10 & 105 & 6/6 & 0 \\
0.05 & 0.20 & 61.5 & 10/10 & 84.5 & 5/6 & 0 \\
0.10 & 0.05 & 85 & 10/10 & $\geq$149.5 & 2/6 & 2 \\
0.10 & 0.10 & 72.5 & 10/10 & 119.5 & 6/6 & 0 \\
0.10 & 0.15 & 65 & 9/10 & 100 & 6/6 & 0 \\
0.10 & 0.20 & 54 & 10/10 & 76 & 6/6 & 0 \\
0.20 & 0.05 & 72 & 10/10 & $\geq$141.5 & 2/6 & 2 \\
0.20 & 0.10 & 59.5 & 10/10 & 106.5 & 6/6 & 0 \\
0.20 & 0.15 & 53.5 & 10/10 & 84 & 6/6 & 0 \\
0.20 & 0.20 & 47.5 & 10/10 & 72 & 6/6 & 0 \\
\bottomrule
\end{tabular}
\end{table}

\paragraph{Sessions and queues.} Each run is a separate session with new
episodes. Within a session each policy's valid episodes form one queue in the
order they ran. Every rule reads the same queues in the same order. The robot
runs more episodes of a policy when some rule needs them. A job is built only from episode
counts and the session seed. Neither a rule's name nor an outcome enters it. Runs on the same robot may still depend on each
other through the robot's condition.

\paragraph{Stopping and censoring.} DRIVE stops on its pair checks
at $\varepsilon$. CAET and CO stop on their pairwise tests shifted by
$\varepsilon$. CTAS stops on its pairwise GLR test with $\varepsilon=0$.
EB-TC$\varepsilon$ stops on its own Gaussian test. N-SCORE and AnyRank
stop on their own tests for the best policy with no tolerance. All other rules
stop when the per-policy box certifies a policy at $\varepsilon$, and each keeps
its own rule for choosing the next policy. Each rule is capped at $306$ episodes
in the binary study and at $207$ in the graded study. The stream that uniform
testing and N-SCORE share in the graded study is capped at $225$. A run ends once
every rule has certified or used at least $\min(200,2T)$ episodes, where $T$ is
the run's first certification. Two graded runs ended earlier, after every rule
had used more episodes than DRIVE. A rule still running at the end is
censored at its current count, which the tables mark with $\geq$. Every censored rule
has used more episodes than DRIVE, so its order against DRIVE is always known.
In the binary study every rule except EB-TC$\varepsilon$ and VarDE certifies in every run.

\paragraph{EB-TC$\varepsilon$ on the box.} EB-TC$\varepsilon$ maps each outcome $Y$ to
$2Y-1$ and $\varepsilon$ to $2\varepsilon$. It stops on the Gaussian test of
\citet{ebtc} with unit variance. Outcomes in $[0,1]$ with a mean near $0$ or $1$
vary far less, so this test is conservative. To separate its choice of trials from its
stop we replay each run. After every episode
that EB-TC$\varepsilon$ read we check the per-policy box at $\varepsilon$. The box
certifies after $1{,}196$ episodes over the 10 binary runs. Over the six graded
runs it certifies after at least $1{,}022$, because two runs do not reach it
within $207$ episodes. Every such stop picks P0.

\paragraph{Robot time.} A rule is charged for whole jobs of nine episodes, as if
it ran alone. This includes any episodes of its last job that follow its stop.
Each episode costs one ninth of a job's run time. Robot min adds the rule's share of the
time lost to failed jobs. The live studies above used $95.6$ robot-hours. This
counts every job the robots ran, valid or not. The binary and graded TriFinger
studies used $32.2$ and $33.3$ hours. The sessions that ran further episodes for
rules that needed them used $20.0$ hours. The
three SO-101 studies occupied the cell for $10.1$ hours, with the stream that
uniform testing and N-SCORE share counted once. The two studies on robot 6 in
App.~\ref{app:tftransfer} are counted separately.

\paragraph{Policy rates.} Pooled over the 10 binary runs, P0 succeeds in
$59.6\%$ of its $1{,}564$ episodes. P1 to P4 succeed in $12.7\%$, $6.0\%$, $9.9\%$
and $6.1\%$ of theirs. Pooled over the six graded runs, the mean scores of P0 to
P4 are $0.446$, $0.096$, $0.061$, $0.084$ and $0.039$. These are estimates from
the recorded episodes. The best policy leads by a wide margin in both studies.

\Sfloatbreak
\paragraph{Tests.} Tables~\ref{tab:tfbinfull} and~\ref{tab:tfgrfull} test every rule
against DRIVE on episodes over all runs. Each test is one-sided, with the
alternative that DRIVE needs fewer. The sign test drops ties. The Wilcoxon
signed-rank and paired $t$-tests enter a censored count at its lower bound, which
understates DRIVE's lead. Holm adjusts the sign test over all rules in a table.
Tests that pool runs treat them as independent, although runs on one robot can
depend on each other.

\textbf{DRIVE needs the fewest episodes in every TriFinger run, binary and
graded.} Table~\ref{tab:tfbinfull} shows that DRIVE needs the fewest episodes in
each of the ten binary runs. Its total is $742$ episodes, against $1{,}037$ for CO,
the next lowest. Table~\ref{tab:tfgrfull} shows that on the graded score DRIVE
needs the fewest episodes in each of the six runs, $735$ in total. Every other rule
is still uncertified at the end of at least one graded run. Both tables give the
per-run results behind Table~\ref{tab:tfbin}.

\paragraph{Other tolerances and error levels.} The tolerance and the error level
are fixed before testing begins. To see whether DRIVE's lead depends on
them, we replay every rule of Tables~\ref{tab:tfbinfull} and~\ref{tab:tfgrfull} at
$\delta\in\{0.05,0.10,0.20\}$ and $\varepsilon\in\{0.05,0.10,0.15,0.20\}$. Each rule
reads its run's recorded queues in the order the episodes ran. The caps are lifted, so a rule is censored only when its recorded
episodes run out. At $\varepsilon=\delta=0.10$ with the caps in place the replay
reproduces every rule's episodes in every run of both tables, $\geq$ marks included.

\Sfloatbreak
\textbf{DRIVE needs the fewest episodes in 118 of the 120 binary runs and
settings.} Table~\ref{tab:tfsens} shows that DRIVE needs the fewest in all 10
binary runs at 10 of the 12 settings.
The two exceptions are the
same run at $\varepsilon=0.15$. There CO needs $43$ episodes against DRIVE's $45$ at
$\delta=0.05$, and $32$ against $42$ at $\delta=0.10$. No binary run is undecided. On the graded score at
$\varepsilon\ge0.10$ DRIVE needs the fewest in 52 of 54 runs and settings. LUCB ties
it once, and the episodes run out once. At $\varepsilon=0.05$ the graded episodes
run out in 7 of 18 runs and settings. In 4 others N-SCORE, AnyRank or LUCB needs
fewer episodes than DRIVE. N-SCORE and AnyRank certify the best policy with no
tolerance, so their stops do not change with $\varepsilon$.

\subsection{Does the certified policy hold on a third robot?}
\label{app:tftransfer}
\suppressfloats[t]
We test whether the policy certified on robots 3 and 4 also has the best recorded rate
on a third robot of the same kind, robot 6 of the same cluster. A certificate covers only
the robots tested.

\begin{table}[!htbp]
\centering
\caption{\textbf{All fifteen rules on robot 6.} One run,
$\varepsilon=\delta=0.10$. Each rule reads robot 6's episodes in the order they
ran, with new episodes when it needs more. Letters and marks are as in
Table~\ref{tab:tfbinfull}. $\geq$ marks a rule not yet certified when the run
ends. Robot min includes the rule's share of failed jobs and excludes queue
waits during robot 6's outages. Weak counts episodes on the four weaker
policies. $\downarrow$ means lower is better. Bold is best and underline second
best among rules that certify.}
\label{tab:tfrobot6}
\small
\begin{tabular}{lrrr}
\toprule
Method & Episodes $\downarrow$ & Robot min $\downarrow$ & Weak $\downarrow$ \\
\midrule
DRIVE (ours) & \textbf{51} & \textbf{58} & \textbf{35} \\
\addlinespace[2pt]
LUCB$^{\mathrm{a}}$ \citep{lucb} & 71 & 78 & \underline{38} \\
CTAS$^{\mathrm{a}\S}$ \citep{cabai} & 66 & 78 & 46 \\
CO$^{\mathrm{a}}$ \citep{cabai} & \underline{57} & \underline{68} & 46 \\
CAET$^{\mathrm{a}}$ \citep{caet} & 69 & 78 & 44 \\
EB-TC$\varepsilon$$^{\mathrm{a}}$ \citep{ebtc} & 92 & 107 & 60 \\
Top-Two Thompson$^{\mathrm{a}}$ \citep{russo2016} & 82 & 97 & 49 \\
VarDE$^{\mathrm{a}}$ \citep{luong2026} & $\geq$117 & $\geq$124 & $\geq$15 \\
\addlinespace[2pt]
Almost Tracking$^{\mathrm{b}\ast}$ \citep{komiyama2026} & 80 & 88 & 62 \\
Simple Tracking$^{\mathrm{b}\ast}$ \citep{komiyama2026} & 85 & 97 & 67 \\
BoxThird$^{\mathrm{b}\ast}$ \citep{hwang2026} & 69 & 78 & 47 \\
\addlinespace[2pt]
N-SCORE$^{\mathrm{c}\S}$ \citep{nscore} & 95 & 107 & 76 \\
AnyRank$^{\mathrm{c}\ast\S}$ \citep{anyrank} & 79 & 88 & 63 \\
Active eval.$^{\mathrm{c}\ast}$ \citep{activeeval} & 87 & 97 & 69 \\
\addlinespace[2pt]
Uniform$^{\mathrm{d}}$ & 90 & 97 & 72 \\
\bottomrule
\end{tabular}
\end{table}
\begin{table}[!htbp]
\centering
\caption{\textbf{Policy success rates on three TriFinger robots.} Entries are rates with
successes over episodes. Robot 6 runs a fixed rotation. Robots 3 and 4 pool every
episode of that robot's five binary runs, including the episodes run because a
rule needed more.}
\label{tab:tftransfer}
\small
\begin{tabular}{lccc}
\toprule
Policy & Robot 3 & Robot 4 & Robot 6 \\
\midrule
P0 & 0.55 (474/857) & 0.65 (458/707) & 0.72 (39/54) \\
P1 & 0.13 (31/246) & 0.13 (22/170) & 0.11 (6/54) \\
P2 & 0.07 (18/247) & 0.04 (7/173) & 0.04 (2/54) \\
P3 & 0.11 (27/244) & 0.08 (14/169) & 0.09 (5/54) \\
P4 & 0.06 (14/242) & 0.07 (11/167) & 0.06 (3/54) \\
\bottomrule
\end{tabular}
\end{table}

\paragraph{Setup.} DRIVE certified P0 on robots 3 and 4. The first study on robot 6
was pre-registered before its first episode. It runs the five policies in a fixed
rotation with 54 episodes each, so every policy is measured with the same
precision. Of the 45 submitted jobs, 30 are valid. A failed job returns no outcomes
and leaves the rotation unchanged. The 42 jobs outside robot 6's two outages took $4.6$ robot-hours from
submission to finish. This excludes three jobs that waited in the queue during an outage. We also replay eight rules on
the rotation's episodes in random orders. They are DRIVE, LUCB, CAET, BoxThird,
Almost Tracking, N-SCORE, AnyRank and uniform testing. A second study runs all fifteen rules of
Table~\ref{tab:tfbinfull} on robot 6's episodes in the order they ran. Its protocol
was fixed before its first new job. When a rule needs more episodes of a policy,
robot 6 runs them. The run ends by the rule of App.~\ref{app:trifinger}.

\textbf{Robot 6's own episodes also certify P0.} On the rotation's episodes
DRIVE's regret bound for P0 is 0 at $\varepsilon=\delta=0.10$. The per-policy box gives the same bound.

\Sfloatbreak
\textbf{DRIVE needs the fewest episodes of all fifteen rules on robot 6.}
Table~\ref{tab:tfrobot6} shows that DRIVE certifies P0 after 51 episodes and 58
robot minutes. CO comes next with 57 episodes. The other rules need 66 to 95
episodes, and VarDE has not certified after 117. Every rule that certifies picks
P0. Only VarDE needs episodes beyond the 270 recorded ones. The study ran nine new
jobs for VarDE in $0.9$ robot-hours. Six of them were valid. This single run is
excluded from the tests over the ten runs on robots 3 and 4.

\Sfloatbreak
\textbf{P0 has the highest success rate on all three robots.}
Table~\ref{tab:tftransfer} shows that on robot 6 P0 succeeds in 39 of 54 episodes
(0.72), and the other policies in 2 to 6 of 54. The rates
on robots 3 and 4 pool every episode of that robot's five binary runs, as in the
policy rates of App.~\ref{app:trifinger}. The adaptive rules tested the leading
policies far more often, so these rates are descriptive.

\textbf{In replays of the rotation's episodes DRIVE needs the fewest.} DRIVE needs a
median of 51 episodes against 82 to 104 for the other rules. It needs fewer
than each rule in at least 99.6\% of paired replays. These replays reorder the
recorded episodes and run no new robot jobs.

\FloatBarrier

\section{Can a world model supply the evidence?}
\label{app:wm}
\label{sec:q5}
\label{sec:wm}
\suppressfloats[t]
A world model could supply missing evidence without robot time. This requires a judge
that scores its video accurately. It also needs closed-loop rollouts that pick the
better real policy.

\begin{figure*}[!htbp]
\centering
\includegraphics[width=\textwidth]{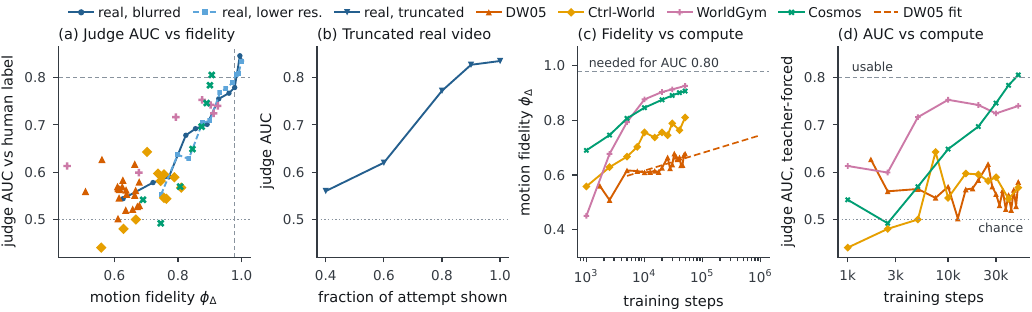}
\caption{\textbf{Judge AUC and motion fidelity for real and generated video.} Fidelity $\phi_\Delta$ is the
correlation of the generated and real maps of pixel change from the first
frame. Judge AUC is the area under the receiver-operating-characteristic curve
of a vision-language judge's success probability against the human label
(chance $0.50$). Teacher-forced video is generated from the real first frame
with the recorded actions. (a) Real video degraded by blur and resolution loss, and
teacher-forced video from fine-tuned checkpoints of four world models. Dashed lines
mark AUC $0.80$ and the fidelity $0.98$ at which degraded real video reaches it. (b) Real video
truncated to a fraction of the attempt. (c) Fidelity against training steps,
with DW05's \citep{dw05} log-compute fit from $5{,}000$ steps dashed. (d) Judge AUC at those
checkpoints.}
\label{fig:wm}
\end{figure*}
\begin{table}[!htbp]
\centering
\begin{minipage}[t]{0.48\linewidth}
\centering
\caption{\textbf{Degradation ladder.} Judge AUC against the human label on $448$
real episodes degraded to a measured fidelity (PSNR$_{\text{mov}}$ is the peak signal-to-noise ratio on
moving pixels).}
\label{tab:ladder}
\footnotesize\renewcommand{\arraystretch}{0.92}
\begin{tabular}{lrrr}
\toprule
level & $\cc$ & PSNR$_{\text{mov}}$ & judge AUC \\
\midrule
\multicolumn{4}{l}{\emph{Gaussian blur, standard deviation (pixels)}}\\
1 & 0.995 & 31.8 & 0.846 \\
2 & 0.978 & 25.4 & 0.779 \\
3 & 0.960 & 22.8 & 0.767 \\
5 & 0.928 & 20.3 & 0.755 \\
8 & 0.892 & 18.5 & 0.701 \\
12 & 0.855 & 17.3 & 0.692 \\
16 & 0.825 & 16.5 & 0.678 \\
24 & 0.771 & 15.3 & 0.590 \\
32 & 0.721 & 14.4 & 0.578 \\
48 & 0.627 & 13.1 & 0.544 \\
\midrule
\multicolumn{4}{l}{\emph{resolution reduction}}\\
$\div$2 & 0.991 & 29.4 & 0.809 \\
$\div$3 & 0.983 & 26.6 & 0.807 \\
$\div$4 & 0.971 & 24.3 & 0.789 \\
$\div$6 & 0.951 & 21.9 & 0.777 \\
$\div$8 & 0.932 & 20.5 & 0.768 \\
$\div$12 & 0.901 & 18.9 & 0.709 \\
$\div$16 & 0.877 & 18.0 & 0.704 \\
$\div$24 & 0.834 & 16.8 & 0.628 \\
$\div$32 & 0.799 & 16.0 & 0.637 \\
$\div$48 & 0.747 & 14.8 & 0.553 \\
\bottomrule
\end{tabular}
\end{minipage}\hfill
\begin{minipage}[t]{0.48\linewidth}
\centering
\caption{\textbf{Scaling study}, $20$ checkpoints of DW05 trained on the front view. Judge
AUC is the teacher-forced diagnostic ($n=45$ per checkpoint).}
\label{tab:wmscale}
\footnotesize\renewcommand{\arraystretch}{0.92}
\begin{tabular}{rrrr}
\toprule
steps & $\cc$ & PSNR$_{\text{mov}}$ & judge AUC \\
\midrule
1{,}700 & 0.561 & 10.7 & 0.627 \\
2{,}500 & 0.509 & 9.8 & 0.560 \\
5{,}000 & 0.617 & 11.3 & 0.564 \\
7{,}500 & 0.614 & 11.3 & 0.546 \\
10{,}000 & 0.610 & 11.1 & 0.569 \\
12{,}500 & 0.611 & 10.9 & 0.502 \\
15{,}000 & 0.615 & 11.2 & 0.563 \\
17{,}500 & 0.611 & 11.3 & 0.565 \\
20{,}000 & 0.627 & 11.5 & 0.583 \\
25{,}000 & 0.664 & 12.2 & 0.617 \\
27{,}500 & 0.624 & 11.2 & 0.569 \\
30{,}000 & 0.638 & 11.7 & 0.554 \\
32{,}500 & 0.678 & 12.1 & 0.530 \\
35{,}000 & 0.667 & 12.4 & 0.562 \\
37{,}500 & 0.657 & 12.1 & 0.522 \\
40{,}000 & 0.664 & 12.2 & 0.552 \\
42{,}500 & 0.635 & 11.9 & 0.520 \\
45{,}000 & 0.637 & 11.7 & 0.562 \\
47{,}500 & 0.672 & 12.4 & 0.528 \\
50{,}000 & 0.678 & 12.4 & 0.579 \\
\bottomrule
\end{tabular}
\end{minipage}
\end{table}
\begin{table}[!htbp]
\centering
\caption{\textbf{Ctrl-World, WorldGym and Cosmos-Predict2.5 at shared checkpoints.} Both
measures use teacher-forced video, generated from the real first frame with the
recorded actions and joint states. Motion fidelity $\cc$ uses $9.6$\,s clips of
$16$ episodes (two per task), and judge AUC uses clips of up to $24$\,s from $45$
labeled successes and failures. Rows are the training steps at which all three
models saved a checkpoint.}
\label{tab:wm26}
\footnotesize
\begin{tabular}{lrrrrrr}
\toprule
 & \multicolumn{2}{c}{Ctrl-World} & \multicolumn{2}{c}{WorldGym} & \multicolumn{2}{c}{Cosmos-Predict2.5} \\
\cmidrule(lr){2-3}\cmidrule(lr){4-5}\cmidrule(lr){6-7}
steps & $\cc$ & AUC & $\cc$ & AUC & $\cc$ & AUC \\
\midrule
1k & 0.558 & 0.440 & 0.451 & 0.613 & 0.690 & 0.542 \\
2.5k & 0.629 & 0.480 & 0.677 & 0.599 & 0.746 & 0.492 \\
5k & 0.667 & 0.500 & 0.793 & 0.716 & 0.807 & 0.569 \\
10k & 0.756 & 0.546 & 0.876 & 0.753 & 0.846 & 0.649 \\
20k & 0.756 & 0.595 & 0.903 & 0.742 & 0.874 & 0.696 \\
30k & 0.789 & 0.589 & 0.912 & 0.724 & 0.890 & 0.746 \\
50k & 0.810 & 0.567 & 0.925 & 0.740 & 0.906 & 0.806 \\
\bottomrule
\end{tabular}
\end{table}

\paragraph{Setup.} DW05 \citep{dw05} is a 5B Wan2.2 backbone
\citep{wan} with an action module, and we start from its RoboTwin~2.0 \citep{robotwin} checkpoint. We
map the SO-101 arm's joints and gripper into the left-arm entries of the
32-dimensional action layout of its released trainer. Ctrl-World \citep{ctrlworld}, WorldGym \citep{worldgym} and
Cosmos-Predict2.5-2B \citep{cosmos25} start from their public checkpoints. All four
are fine-tuned on the $2{,}499$ episodes of ArmnetBench's eight single-arm tasks at 10\,Hz, front
camera, $512\times288$. The other three models were trained for $50{,}000$ steps with their published
optimizer settings. Evaluation episodes come from the same release, so fidelity
and AUC are in-sample.

\paragraph{Measures.} Let $\Delta_t=V_t-V_0$ be the signed change of grayscale frame $V_t$ from the first frame $V_0$ for $t=1,2,\dots$. The motion
fidelity $\cc$ is the Pearson correlation of generated and real $\Delta_t$,
averaged over frames. A frame where either change map is constant counts as $0$. The score PSNR$_{\text{mov}}$ is the peak signal-to-noise ratio on pixels
whose real change $|\Delta_t^{\text{real}}|$ exceeds $25$ gray levels. Frames with fewer than $50$ such
pixels are skipped for generated video and scored $99$\,dB on the degradation ladder. Plain PSNR rewards the static background (a frozen
first frame scores $16.2$, at least as much as each of the three untuned models). No conclusion here uses
PSNR$_{\text{mov}}$. The judge
is Qwen2.5-VL-7B \citep{qwen25vl}, asked whether the task was completed in the final frame. We score it by the area under its receiver-operating-characteristic curve
(AUC) against the human label. On $448$ real ArmnetBench episodes its AUC is $0.834$.
We use AUC $0.80$ as the working threshold for a usable judge. The fidelity and judge tests use
\emph{teacher-forced} video, driven by the recorded actions of labeled training
episodes.

\paragraph{Tests.} Real video degraded by blur and resolution loss gives the judge's
AUC at each fidelity without a world model. This degradation ladder uses $448$
episodes, eight per cell, with Gaussian blur of standard deviation $1$--$48$ pixels
and down-sampling by factors $2$--$48$. We also show the judge only the first
$90\%$, $80\%$, $60\%$ or $40\%$ of each attempt. Teacher-forced video of real
successes and failures separates rendering from the policy's reaction. Twenty
checkpoints of DW05 test whether training closes its gap. For closed-loop
selection a public policy acts on DW05's generated frames. The model renders
$1.6$\,s per step for $24$\,s, and a pairwise judge ranks policies by Borda score
(pairwise wins summed). We pre-registered a test with $720$ rollouts and $8$--$15$ scenes per cell. A world model can
enter only as a prior, through the error budget. The true rates bound the value of
such a prior.\looseness=-1

\Sfloatbreak
\textbf{On degraded real video the judge is usable only at high motion fidelity.}
Table~\ref{tab:ladder} shows that judge AUC falls nearly monotonically with fidelity
and reaches $0.80$ only near $\cc\approx0.979$. Interpolation over both degradations
gives this value and $\cc\approx0.89$ for AUC $0.70$. Undegraded video gives $0.834$.
Figure~\ref{fig:wm}(b) shows that truncated video lowers it to $0.827$, $0.772$,
$0.620$ and $0.560$ at $90\%$, $80\%$, $60\%$ and $40\%$ of the attempt. One generated
checkpoint reaches it at lower fidelity. Cosmos at $50{,}000$ steps reaches AUC $0.806$ at $\cc=0.906$
(Table~\ref{tab:wm26}).

\Sfloatbreak
\textbf{At similar motion fidelity, the judge performs about equally well on generated and real videos.} Figure~\ref{fig:wm}(a) shows that generated video lies on the curve
of degraded real video. Table~\ref{tab:wmscale} lists every DW05 checkpoint.
Table~\ref{tab:wm26} lists the steps at which Ctrl-World, WorldGym and Cosmos all
saved one. Figure~\ref{fig:wm} also plots five checkpoints that are not in
Table~\ref{tab:wm26}, four of Ctrl-World and one of Cosmos. Over the $34$ of $46$
plotted checkpoints inside the ladder's range the mean absolute deviation from
the curve is $0.023$ for DW05, $0.046$ for Ctrl-World, $0.037$ for WorldGym and
$0.049$ for Cosmos, and $0.038$ over all $34$. With two more Ctrl-World seeds, over
$50$ checkpoints, it is $0.044$ on average with $94\%$ within $0.10$. Other sampling
seeds move $\cc$ by at most $0.034$.

\textbf{Judge AUC is highest for the two models whose fidelity passes $0.9$.}
Figures~\ref{fig:wm}(c) and~\ref{fig:wm}(d) show that training raises every model's
fidelity. Judge AUC rises with it for Ctrl-World, WorldGym and Cosmos, but not for DW05. Table~\ref{tab:wm26} shows that WorldGym
and Cosmos reach $\cc=0.93$ and $0.91$ and AUCs of $0.74$ and $0.81$. DW05's AUC
stays near $0.56$.

\textbf{DW05's video is judged at chance even with the recorded actions.} Its teacher-forced AUC is
$0.468$ ($n=75$, all three camera views) and $0.564$ (front view, $n=45$), neither distinguishable from
chance.

\textbf{More training up to $50{,}000$ steps does not close DW05's gap.} Table~\ref{tab:wmscale} shows that
$\cc$ rises by $0.061$ from $5{,}000$ to $50{,}000$ steps, against a gap of $0.30$. AUC does not improve
(Spearman $-0.29$ against steps). The fit $\cc=0.357+0.0647\log_{10}(\text{steps})$
reaches $0.979$ at about $4\times10^9$ steps, five orders of magnitude beyond the
data. The fit describes one run and gives no bound.

\textbf{Closed-loop selection through DW05 failed the pre-registered test.}
Its regret is $0.162$, against $0.160$ with the judge's answers flipped at random
($p=0.52$).\looseness=-1

\textbf{Even an oracle prior narrows the gap to DRIVE without closing it.} As an oracle prior for the error
budget, the true rates lower LUCB's cost from $78.5$ to $72.4$ robot-hours and our N-SCORE
variant's from $83.9$ to $69.2$ on the 11 nondegenerate tasks at $\varepsilon=0.10$. These remain
$28.1\%$ and $22.4\%$ above DRIVE's $56.5$ (paired $t$-test over the $100$ replays, $p<10^{-8}$).

\endgroup

\end{document}